\documentclass[10pt,twocolumn,letterpaper]{article}

\usepackage[pagenumbers]{cvpr} % To force page numbers, e.g. for an arXiv version
\usepackage{caption}
\usepackage{booktabs}
\usepackage{colortbl}
\usepackage{xcolor}
\definecolor{cvprblue}{rgb}{0.23,0.35,0.60}
\usepackage[pagebackref,breaklinks,colorlinks,allcolors=cvprblue]{hyperref}
\def\confName{CVPR}
\def\confYear{2027}
\newcommand{\paragrapht}[1]{\noindent\textbf{#1}}

\newcommand{\ours}{WAMderer\xspace} % WAMplorer? 
\usepackage[table]{xcolor}
\PassOptionsToPackage{dvipsnames}{xcolor}
\title{\ours: Spatially Grounded World-Action Model for Coherent Traversals}
\author{
    Siyoon Jin$^{1,*}$ \quad
    Dahyun Chung$^{1}$ \quad
    Deokhwa Kim$^{2}$ \\
    Kwonyoung Kim$^{2}$ \quad
    Seungryong Kim$^{1,\dagger}$ \quad
    Somi Jeong$^{2,\dagger}$ \\[0.8em]
    {$^{1}$KAIST AI \quad $^{2}$NAVER LABS} \\[0.4em]
    {\href{https://cvlab-kaist.github.io/WAMderer/}{https://cvlab-kaist.github.io/WAMderer/}}
}
\begin{document}
% \maketitle
\twocolumn[{%
\renewcommand\twocolumn[1][]{#1}%
\maketitle

\begin{center}
    \centering
    \captionsetup{type=figure}
    \vspace{-15pt}
    \includegraphics[width=\linewidth]{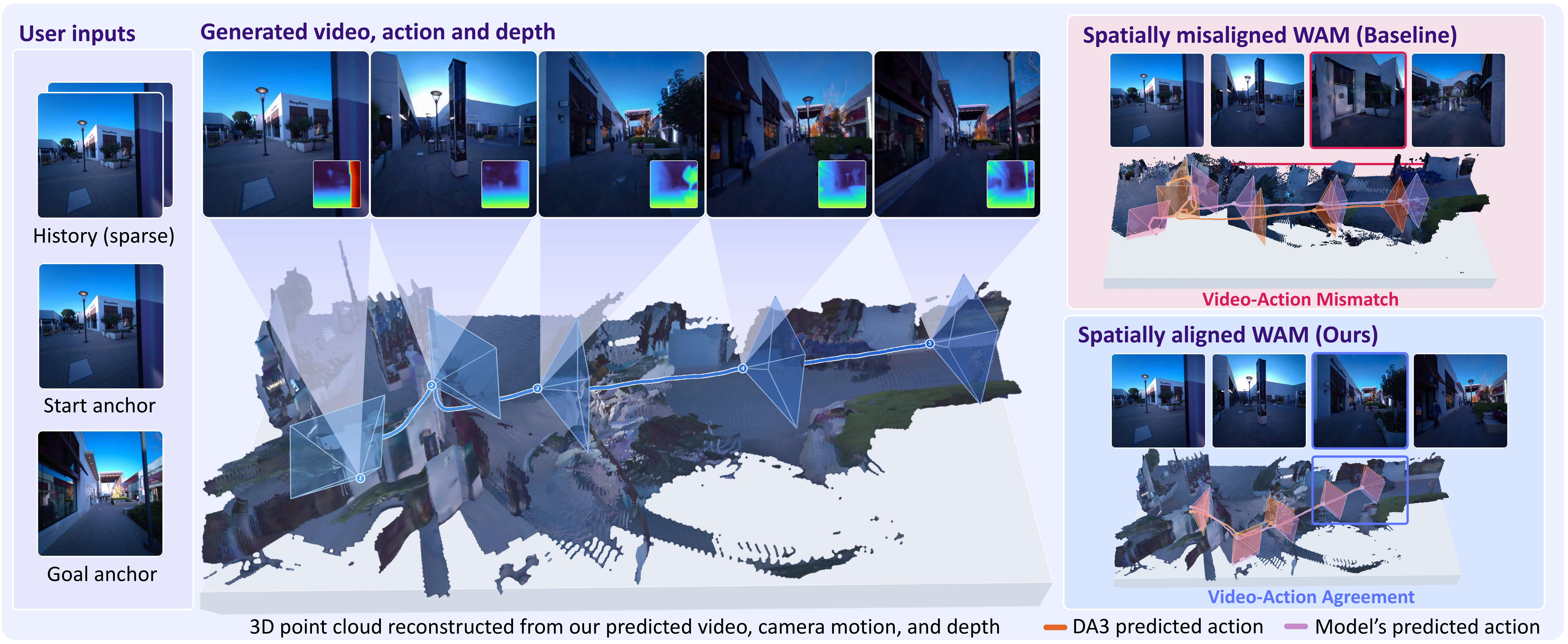}
    \vspace{-15pt}
    \captionof{figure}{Given sparse observations and a goal image, \textbf{\ours} jointly predicts \textit{where to move} (camera action) and \textit{what to see} (visual observations), while also estimating scene depth for 3D reconstruction. Unlike joint generation without spatial alignment (top right), \ours achieves better video–action agreement (bottom right).}
    \label{fig:teaser}
% \vspace{2mm}
% \vspace{-5pt}
\end{center}%
}]

\begingroup
  \renewcommand{\thefootnote}{\fnsymbol{footnote}}
  \footnotetext[1]{Work done during an internship at NAVER LABS.}
  \footnotetext[2]{Corresponding authors.}
\endgroup

\begin{abstract}
Imagining traversals from sparse egocentric observations and a goal image requires predicting \textit{where to move} and \textit{what to see}. Yet joint generation can produce camera trajectories that disagree with viewpoint changes in the video. We introduce \textbf{\ours}, a spatially grounded world-action generation framework that jointly models camera motion and visual observations using image-aligned camera-ray tokens and shared spatiotemporal positional encoding. To capture 3D scene structure, we further introduce an auxiliary depth branch predicting depth from shared features. We incorporate goal-relative supervision to encourage movement toward the destination, and develop a geometry-guided residual consistency loss to promote coherent visual predictions across viewpoints. We construct a CARLA traversal dataset with aligned RGB, depth, and camera poses, and evaluate video-action coherence by comparing predicted trajectories with motion recovered from generated videos. Experiments on synthetic and unseen real-world benchmarks demonstrate superior performance across most metrics. Our code will be publicly released.
\end{abstract}    
\section{Introduction}
\label{sec:intro}
\begin{figure*}[t]       
    \centering    
    \includegraphics[width=\textwidth]{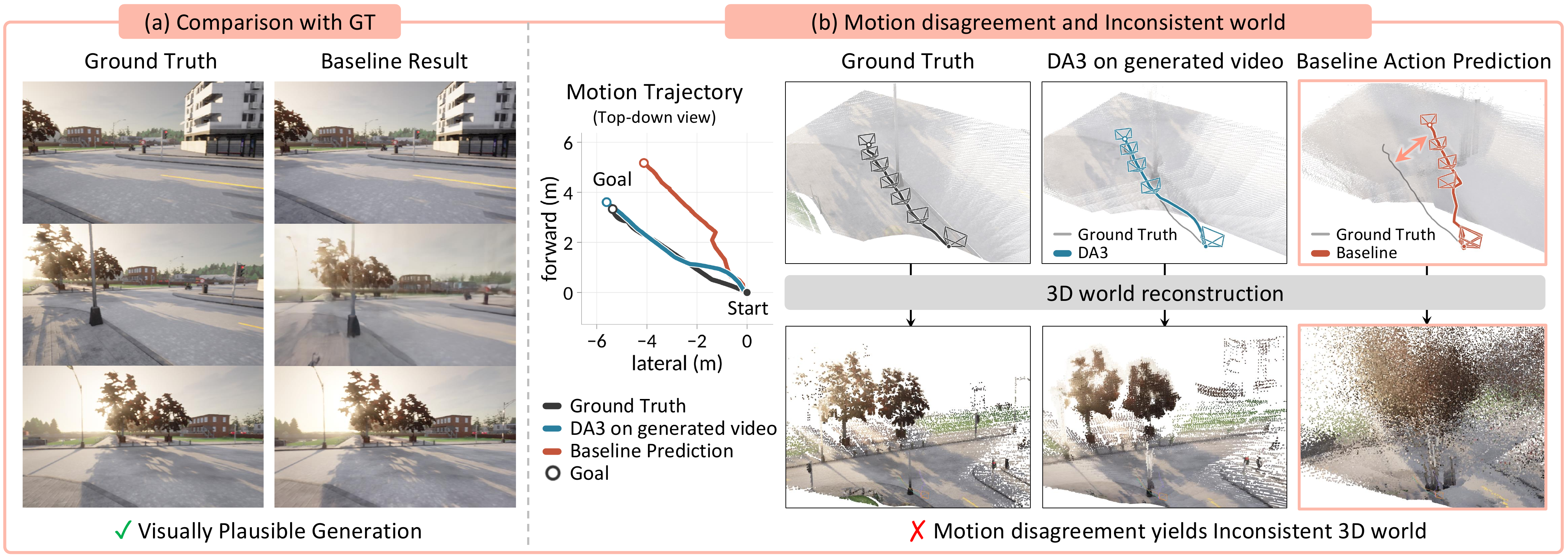}
    \vspace{-20pt}
\caption{
\textbf{Visually plausible world-action generation does not guarantee video-action coherence.} (a) A joint world–action model~\citep{aetherteam2025aethergeometricawareunifiedworld} in visual planning mode generates visually plausible observations. (b) Its predicted camera trajectory (red) disagrees with motion recovered from the generated video using DA3~\citep{lin2025depth} (blue), resulting in an inconsistent 3D reconstruction when using the predicted trajectory.
}
    \vspace{-10pt}
    \label{fig:observation}   
\end{figure*}

% What if we could imagine a journey through unseen parts of an environment using only a few images? Such a capability could enable virtual walkthroughs, goal-conditioned visual foresight, and navigation~\citep{}. However, sparse observations reveal only fragments of an environment, leaving both intermediate camera movements and visual observations unknown. Imagining a coherent traversal therefore requires reasoning about two interconnected questions, \textit{where to move} and \textit{what to see}.
What if we could imagine a journey through unseen parts of an environment using only a few egocentric images? This could enable virtual walkthroughs~\citep{yu2025wonderworld, yu2024wonderjourney, choi2026l3g, mun2026livingworld, shen2026lyra}, goal-conditioned visual foresight~\citep{koh2021pathdreamer, aetherteam2025aethergeometricawareunifiedworld}, and navigation~\citep{koh2021pathdreamer, azuma2026navwam, bar2025navigation, yang2026wam, bagchi2026walk, zhu2026uncertainty}. However, these input observations reveal only fragments of the environment, leaving intermediate camera motion and visual observations unknown. 
Since camera motion determines what becomes visible while unseen scene structure influences which movements are plausible, imagining a coherent traversal requires predicting \textit{where to move} and \textit{what to see}, namely  the intermediate camera trajectory and its corresponding visual observations, as illustrated in Fig.~\ref{fig:teaser}. 
% Crucially, both predictions must describe the same traversal, with the predicted camera trajectory agreeing with the viewpoint changes depicted in the generated video.

% Since camera movements determine what becomes visible while unseen scene structure influences which movements are plausible, imagining a coherent traversal requires answering two questions, \textit{where to move} and \textit{what to see}.

% Generating a traversal from such observations therefore requires imagining the unseen regions while maintaining consistency with the observed views. This motivates generative world models that can synthesize possible traversals grounded in sparse visual observations.

% Generating such traversals involves two closely related questions, \textit{where to move} and \textit{what to see}. 
% Existing camera-controlled video generation~\citep{motionctrl,postcam} or camera-controlled video world models~\citep{worldcam} address \textit{what to see} by synthesizing visual observations along prescribed camera trajectories~\cite{}, which specify \textit{where to move}. However, prescribing a plausible trajectory through unseen regions may require assumptions about the very scene structure we aim to imagine, undermining the premise of generating a traversal from sparse visual observations alone. 
% Moreover, camera movements determine which regions become visible, while the anticipated scene structure informs which movements are plausible.
Existing camera-controlled video generation~\citep{wang2024motionctrl, ren2025gen3c, he2024cameractrl} and world models~\citep{nam2026worldcam, choi2026l3g, wu2026video} synthesize visual observations along predefined camera trajectories.
In unseen regions, however, a plausible trajectory is itself unknown, since deciding where to move depends on scene structure, which is precisely what remains to be generated.
To address these coupled unknowns, we frame traversal imagination as a \textit{joint world-action generation} problem, in which camera motion and visual observations are modeled together so that each informs the other throughout generation.
Recent world-action models explore joint motion and visual generation using discrete commands~\citep{guo2026gamewam}, compact motion vectors~\citep{azuma2026navwam, yang2026wam}, and camera-ray representations~\citep{aetherteam2025aethergeometricawareunifiedworld}. Since camera motion induces spatially varying visual changes, coherent traversal requires relating camera geometry to visual content at corresponding image locations. We therefore adopt camera-ray representations, which provide image-aligned viewing geometry. However, as illustrated in Fig.~\ref{fig:observation}, even a geometry-aware joint model~\citep{aetherteam2025aethergeometricawareunifiedworld} can generate visually plausible observations whose viewpoint changes disagree with its predicted camera trajectory, resulting in \textit{video-action incoherence}. This can arise since joint generation alone, even with channel-wise fusion of camera-ray and visual features, leaves the relationship between camera motion and visual changes to be learned implicitly, without explicitly regularizing visual predictions across viewpoints. The key question is: \textit{how can we jointly generate camera motion and visual observations that describe the same geometrically coherent traversal?}

\begin{figure*}[t]       
    \centering    
    \includegraphics[width=\textwidth]{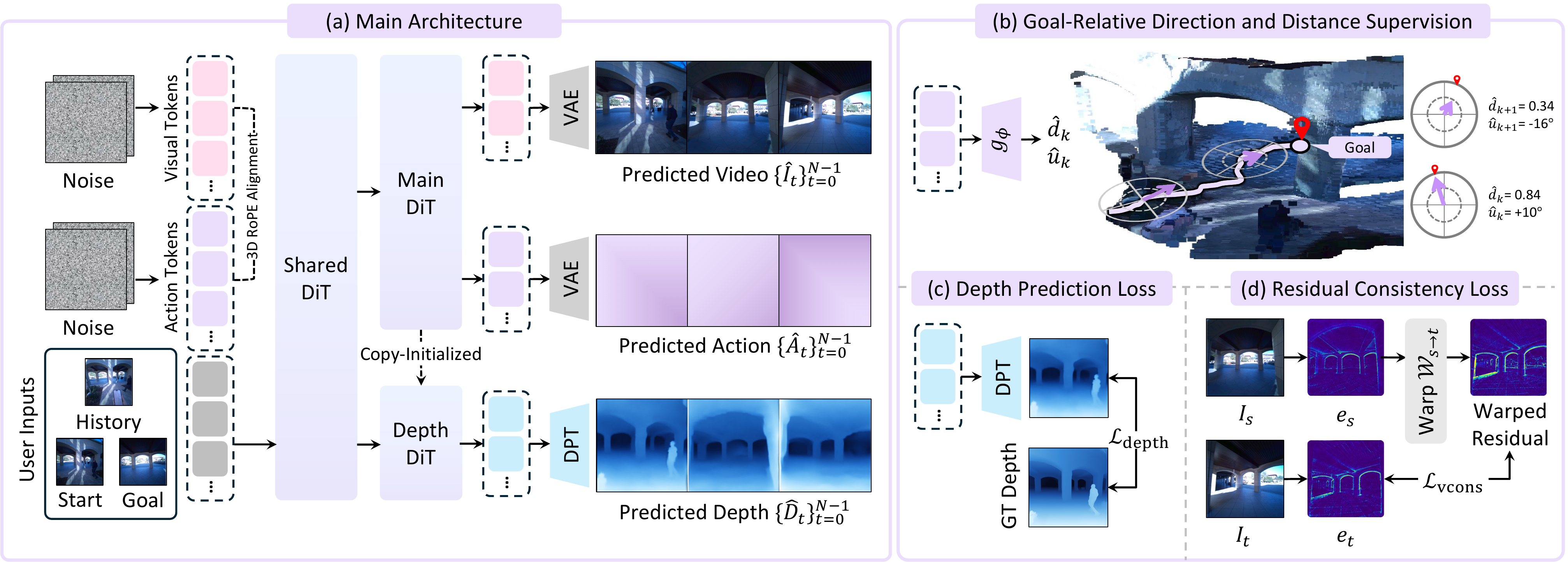}
    \vspace{-15pt}
\caption{
\textbf{Overall architecture.} (a) Joint world–action generation with auxiliary depth prediction. (b, c) Goal and depth supervision encourage goal-directed motion and scene-aware representations. (d) Cross-view consistency of visual latent residuals is enforced using ground-truth geometry during training.
}
    \vspace{-15pt}
    \label{fig:overall_architecture}   
\end{figure*}

To address these challenges, we introduce \textbf{\ours}, a spatially grounded world-action generation framework for geometrically coherent traversal. We represent camera motion as dense, image-aligned camera-ray tokens and encode them using the same pretrained video VAE as RGB observations, yielding compatible spatiotemporal latent representations for joint modeling within a pretrained video diffusion transformer~\citep{ali2025world}.  Since visual generation relies on viewing geometry to model spatially varying changes, while camera motion prediction benefits from visual scene context, each modality requires different spatial information from the other. We therefore maintain separate camera-ray and visual tokens rather than fusing them channel-wise, enabling modality-specific queries to selectively exchange spatial information through shared self-attention. This allows each modality to learn distinct spatial attention patterns while exchanging information through shared self-attention and selectively attend to spatial information relevant to its own prediction. This separation also allows camera-ray tokens to operate at a lower spatial resolution while preserving fine-grained visual details. To maintain spatial correspondence between modalities despite their different resolutions, we employ shared 3D rotary positional embeddings~\citep{su2024roformer}, providing a common spatiotemporal reference for spatially aligned visual-camera interactions.

However, spatially aligned visual-camera modeling alone does not provide explicit guidance on {how to reach} the goal. Since the goal is specified through an image rather than a predefined route, the model must learn how intermediate viewpoints relate spatially to the destination. We introduce goal-aware supervision that predicts goal-relative direction and remaining distance from camera-ray features, encouraging action representations to capture spatial progress toward the goal. We also augment goal images during training to reduce reliance on appearance similarity and encourage robust spatial and semantic grounding.
% Given this joint representation, generating a meaningful traversal also requires grounding camera movements in the intended destination to determine \textit{how to move} toward the goal. Since the goal is specified through an image rather than an explicit route, the model must reason about its spatial relationship to the destination. To ground camera movements in the goal, we introduce goal-aware supervision that predicts relative direction and distance from camera-ray features, providing explicit spatial guidance for goal-directed movement.  To further encourage robust goal grounding under appearance variations, we augment goal images during training, encouraging the model to rely on spatial and semantic cues rather than appearance similarity. 

% As the model generates movements toward the goal, visual observations should reflect the viewpoint changes induced by those movements. 
Beyond goal-directed camera motion, a coherent traversal also requires visual observations that reflect viewpoint changes along the predicted trajectory. While image-aligned representations describe viewing geometry, scene depth provides information about the underlying 3D structure. We therefore introduce an auxiliary depth prediction branch to encourage geometry-aware visual representations alongside camera-ray modeling. To ground visual generation in this scene geometry and promote consistency across viewpoints, we develop a geometry-guided residual consistency loss using correspondences derived from ground-truth depth and camera poses. We apply this regularization in the compressed visual latent space for memory efficiency, matching reconstruction residuals rather than matching visual latents to preserve valid view-dependent differences. These objectives encourage geometrically coherent visual observations throughout the generated traversal.
%complement spatially aligned camera-ray modeling to promote geometric coherence between generated camera movements and visual observations.
% As the model generates movements toward the goal, the visual observations should reflect the viewpoint changes induced by those movements. However, camera motion alone does not fully determine how visual content changes, as parallax and visibility also depend on the underlying scene geometry. We therefore introduce an auxiliary depth prediction branch to estimate scene structure, enabling cross-view correspondences to be established using the predicted camera action. These correspondences provide a geometric basis for encouraging consistency between the generated actions and visual observations. Since directly warping compressed video latents can introduce representation-dependent discrepancies, we further develop residual-aware latent consistency loss to account for such differences and encourage the generated observations to follow the viewpoint changes implied by the predicted camera action.

Real-world egocentric navigation datasets~\citep{yehia2026egotraj,pan2025lookout, waghmare2025sanpo} provide synchronized videos and trajectories, but uncontrolled head movements and limited dense geometric annotations complicate cross-view supervision. To complement this, we construct a CARLA~\citep{dosovitskiy2017carla} traversal dataset with diverse movements and aligned RGB, depth, and poses. The recorded camera poses provide a reference for evaluating how accurately the model reproduces the observed motion. We also evaluate whether the generated video depicts the camera motion predicted by the model. Prior works assessed video–action consistency through action reconstruction~\citep{alignedctrlwam,zhou2026evo} or self-consistency~\citep{jang2026rays}. For a coherent traversal, the viewpoint changes in the generated video should follow the predicted camera trajectory throughout the sequence. To test this, we introduce a trajectory-based measure of video–action coherence that compares the predicted camera trajectory with one independently recovered from the generated video. Experiments demonstrate improved coherence, with ablations validating our components.

Our main contributions are summarized as follows.
\begin{itemize}
     \item We introduce \ours, a spatially grounded world-action framework that jointly generates camera motion and visual observations through separate image-aligned camera-ray and visual tokens with shared spatiotemporal positional encoding.
    \item We develop geometry-guided residual consistency, complemented by depth prediction and goal-aware supervision, to encourage coherent, goal-directed traversals.
    \item We construct a CARLA traversal dataset and introduce a video–action coherence metric to evaluate agreement between generated video and camera motion.
\end{itemize}

\section{Related Works}
\label{sec:relworks}
\begin{figure*}[t]       
    \centering    
    \includegraphics[width=\textwidth]{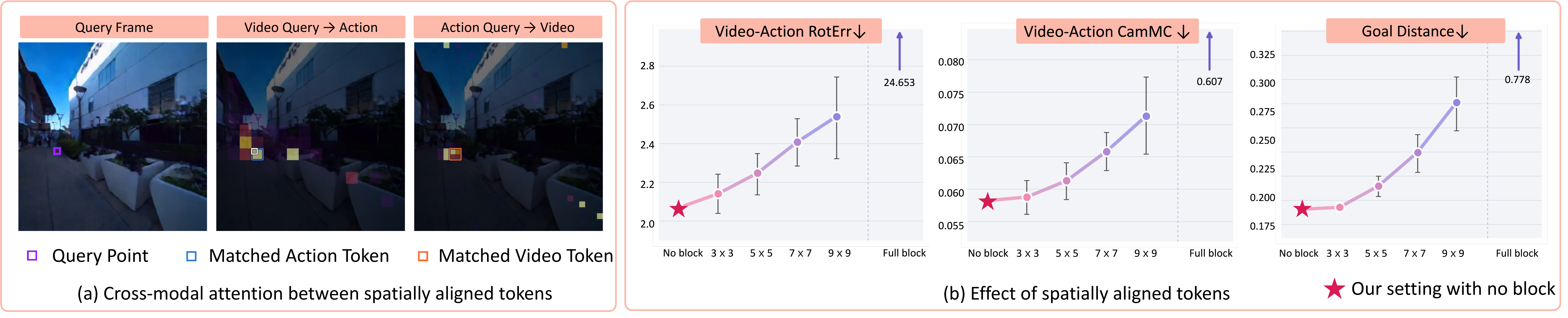}
    \vspace{-20pt}
\caption{\textbf{Importance of spatially aligned cross-modal attention.} (a) Bidirectional attention reveals spatial correspondence between visual and camera-ray tokens. (b) Progressively blocking local ray-to-video attention within ($N \times N$) neighborhoods increases video–action errors and Goal Distance (mean endpoint-to-goal distance), highlighting the importance of spatially aligned interactions.
% \textbf{Importance of spatially aligned cross-modal attention.} (a) Attention visualization shows spatial correspondence between visual and camera-ray tokens in both directions. (b) Progressively blocking local ray-to-video attention within ($N \times N$) camera-ray neighborhoods degrades performance, highlighting the importance of spatially corresponding visual information for world–action generation.
% The star indicates the original setting without attention blocking.
}
    \vspace{-15pt}
    \label{fig:attn_viz}   
\end{figure*}

\paragrapht{Camera-Conditioned World Models.}
Camera-conditioned video generation synthesizes visual observations along specified camera trajectories~\cite{wang2024motionctrl,he2024cameractrl,zheng2024cami2v, jang2026rays,xu2024camco}. They incorporate camera information through pose embeddings~\cite{wang2024motionctrl,nam2026worldcam}, Pl\"ucker raymaps~\cite{he2024cameractrl,bahmani2025vd3d}, or attention-based conditioning~\cite{chen2025postcam,zheng2024cami2v}. Recent methods leverage explicit scene geometry~\cite{hu2026geometry}, spatial memory~\cite{lee20263d}, and geometric correspondence~\cite{zhang2026worldstereo,yang2026geometry} to improve spatial consistency across camera movements. Related sparse-view synthesis methods leverage generative priors to synthesize unseen appearances from limited observations~\cite{gao2024cat3d,yu2024viewcrafter,wu2026framecrafter, zhou2025stable}. However, these approaches generally assume specified target viewpoints or camera trajectories. Given only sparse visual anchors, both the intermediate camera path and scene geometry remain unknown, motivating the joint generation of camera motion and visual observations.
% Camera-conditioned video generation enables the synthesis of visual observations along specified camera trajectories~\cite{motionctrl,cameractrl,vd3d,cameractrl2}. Existing approaches incorporate camera information through compact pose embeddings~\cite{motionctrl,worldcam}, spatially structured Pl\"ucker raymaps~\cite{cameractrl,vd3d,moca}, or attention-based conditioning mechanisms~\cite{postcam,camco,cami2v}. Recent methods further leverage explicit scene geometry~\cite{geometryascontext}, spatial memory~\cite{3dsceneprompt}, and geometric correspondence~\cite{worldstereo,geometryasaddress} to improve spatial consistency across extended camera movements. Related sparse-view synthesis approaches exploit generative priors to synthesize unseen scene appearances from limited observations~\cite{cat3d,viewcrafter,framecrafter}. Despite their advances, these methods primarily generate visual observations conditioned on specified camera viewpoints or trajectories. In sparse-anchor exploration, however, the intermediate scene geometry and camera path may both be unknown, making it difficult to prescribe a traversal compatible with the unseen environment. This motivates jointly inferring camera motion and visual observations rather than treating camera trajectories solely as external conditions.

\paragrapht{World-Action Models.}
Recent world-action models jointly predict visual observations and actions within unified frameworks~\citep{guo2024prediction,zhu2025unified,ye2026world,guo2026unified}. This paradigm extends to goal-conditioned navigation~\citep{azuma2026navwam,yang2026wam,zhou2026uninav,chen2026pondering}, where visual foresight supports action prediction. To strengthen spatial and goal grounding, prior work explores geometry-aware modeling~\citep{aetherteam2025aethergeometricawareunifiedworld,guo2026unified}, visual-guided action refinement~\citep{chen2026pondering}, and self-consistency evaluation~\citep{jang2026rays}. Building on these advances, we focus on the geometric agreement between generated camera motion and videos during goal-directed traversal.

\paragrapht{Geometric Representations for Generative Modeling.}
Pretrained video diffusion models have been adapted for geometric prediction, including depth estimation~\citep{hu2025depthcrafter,shao2025learning} and 3D tracking~\citep{nam2026trackcraft3r}. Recent approaches incorporate viewing-ray geometry~\citep{xiang2026geometry}, relative camera pose encoding~\citep{li2026rerope}, and temporally aligned geometric latents~\citep{nam2026trackcraft3r} to improve spatial reasoning. Beyond geometric representations, prior work explores depth supervision~\citep{bai2026geovideo}, geometric feature guidance~\citep{wu2026geometry}, joint geometric prediction~\citep{dai2026fantasyworld}, and geometry-guided warping~\citep{chen2025autoscape} to promote cross-view consistency.
\section{Method}
\label{sec:method}
\begin{figure*}[t]       
    \centering    
    \includegraphics[width=\textwidth]{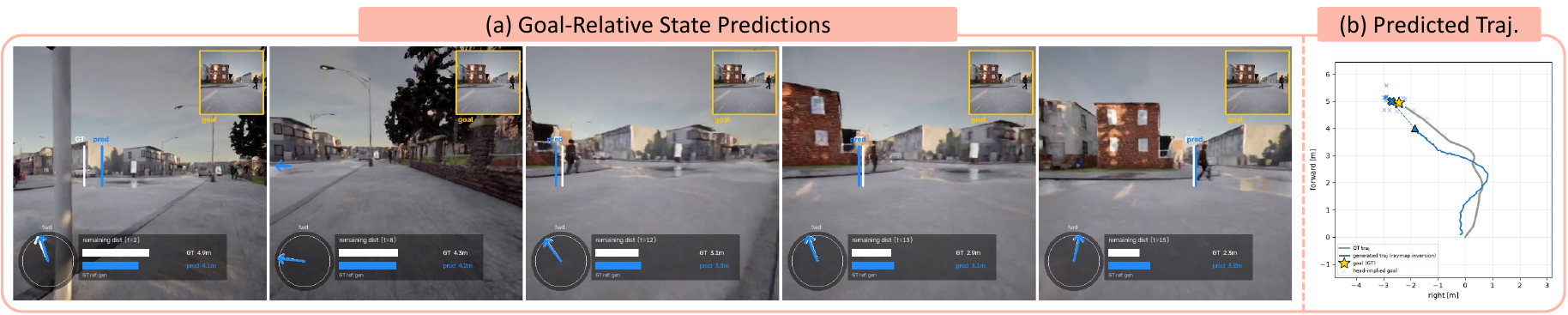}
    \vspace{-20pt}
\caption{
\textbf{Visualization of goal-aware spatial learning.} (a) Goal-relative direction and remaining distance predicted by the auxiliary head across generated frames, compared against ground truth. Blue and white indicate predicted and ground-truth goal-relative states, respectively, while the inset shows the goal image. (b) Generated trajectory recovered from predicted raymaps (blue), compared with the ground-truth trajectory (gray). Goal-relative predictions evolve alongside generated camera motion. (Best viewed when zoomed in.)
}
    \vspace{-10pt}
    \label{fig:goal_aux}   
\end{figure*}

\begin{figure*}[t]       
    \centering    
    \includegraphics[width=\textwidth]{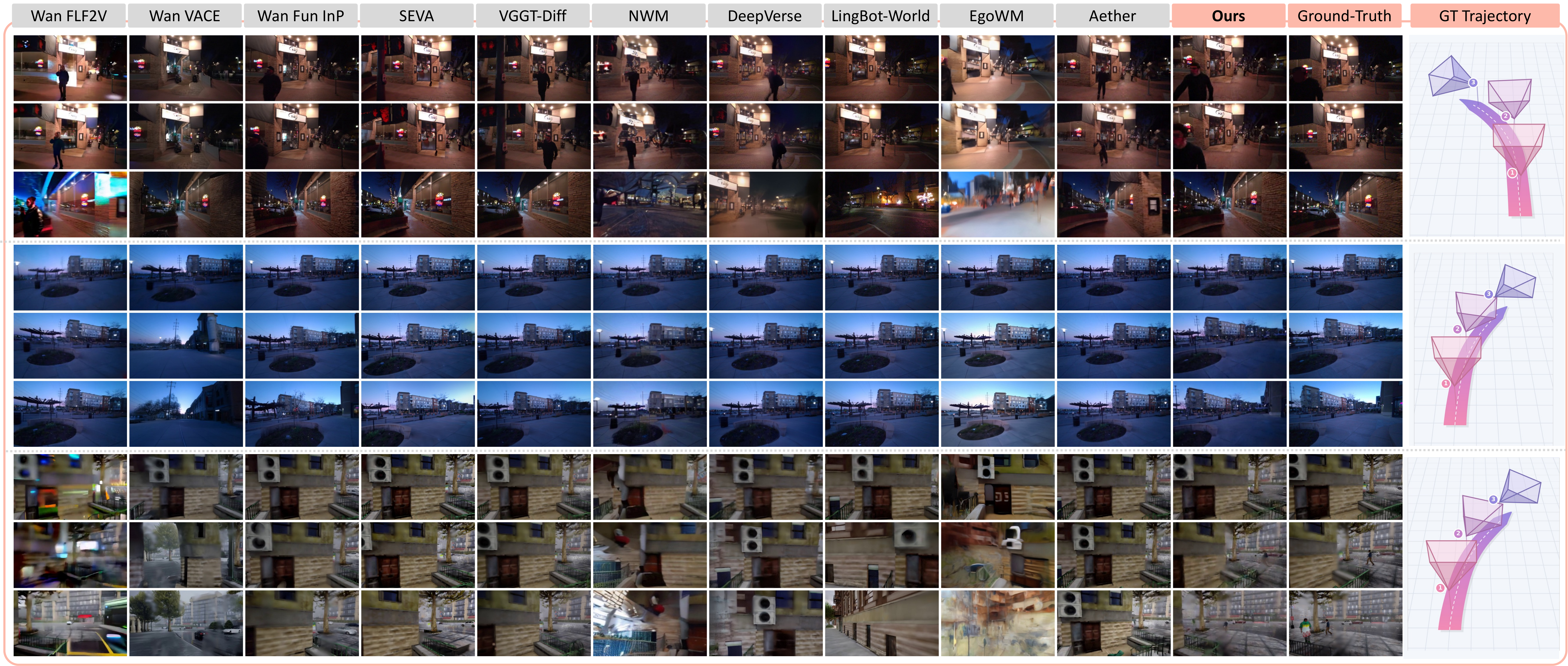}
    \vspace{-20pt}
\caption{
\textbf{Qualitative comparisons.} Best viewed when zoomed in.
}
    \vspace{-10pt}
    \label{fig:main_qual}   
\end{figure*}

% \subsection{Preliminaries: Video Diffusion Transformer}
% \label{sec:method:prelim}
% We build upon a pretrained video DiT~\citep{nvidia2026worldsimulationvideofoundation} with flow-matching objective. Given a clean video latent $\mathbf{x}_0$, Gaussian noise $\boldsymbol{\epsilon}\sim\mathcal{N}(\mathbf{0},\mathbf{I})$, and noise level $\sigma\in[0,1]$, the noisy latent and target velocity are defined as:
% \begin{equation}
%     \mathbf{x}_\sigma=(1-\sigma)\mathbf{x}_0+\sigma\boldsymbol{\epsilon},
%     \qquad
%     \mathbf{v}^*=\boldsymbol{\epsilon}-\mathbf{x}_0.
% \end{equation}
% The flow-matching objective is:
% \begin{equation}
%     \mathcal{L}_{\mathrm{FM}}
%     =
%     \mathbb{E}_{\mathbf{x}_0,\boldsymbol{\epsilon},\sigma}
%     \left[
%     \left\|
%     \mathbf{v}_\theta(\mathbf{x}_\sigma,\sigma,\mathbf{c})
%     -
%     \mathbf{v}^*
%     \right\|_2^2
%     \right],
%     \label{eq:l_fm}
% \end{equation}
% where $\mathbf{c}$ denotes the conditioning information.
% \subsection{Preliminaries: Video Diffusion Transformer}
% We build upon a pretrained video diffusion transformer trained with a flow-matching objective. Given a clean video latent $\mathbf{x}_0$, Gaussian noise $\mathbf{\epsilon}$, and noise level $\sigma$, the noisy latent is constructed as:

% \begin{equation}
%     \mathbf{x}_\sigma=(1-\sigma)\mathbf{x}_0+\sigma\boldsymbol{\epsilon},
% \end{equation}
% with the target velocity $\mathbf{v}^*=\boldsymbol{\epsilon}-\mathbf{x}_0$. The model learns to predict this velocity conditioned on the available observations.

\subsection{Problem Formulation and Overview}
Given $N_\text{hist}$ historical observations $\{I^\text{hist}_t\}_{t=0}^{N_\text{hist}-1}$, a starting anchor $I_\text{anc}^s$ and goal anchor $I_\text{anc}^g$, we aim to jointly generate $N$ RGB frames $\{\hat{I}_t\}_{t=0}^{N-1}$ and corresponding camera actions $\{\hat{A}_t\}_{t=0}^{N-1}$, without a predefined intermediate camera trajectory or scene geometry. We formulate the conditional joint distribution as: 
\begin{equation}
    p_\theta(\{\hat{I}\}_{t=0}^{N-1}, \{\hat{A}\}_{t=0}^{N-1}\mid \{I_\text{hist}\}_{t=0}^{N_\text{hist}-1}, I_\text{anc}^s, I_\text{anc}^g).
\end{equation}

Our objective is to generate goal-directed traversals in which predicted camera motion agrees with the viewpoint changes depicted in the generated observations. An overview of \ours is illustrated in Fig.~\ref{fig:overall_architecture}.
% As illustrated in Fig.~\ref{fig:overall_architecture}, \ours jointly models visual and image-aligned camera-ray latents within a pretrained video DiT, complemented by goal-aware supervision for goal-directed motion and auxiliary depth prediction for geometric understanding. We further introduce a geometry-guided residual consistency objective that regularizes visual reconstruction residuals across geometrically corresponding regions to promote cross-view visual consistency.
% Since the given observations do not uniquely determine the intermediate scene structure and camera action trajectory, multiple plausible world-action sequences may satisfy the same conditions. Specifically, the generated modalities must remain geometrically compatible, such that the predicted RGB observations, depth maps, and camera action trajectories describe a coherent traversal through a shared underlying 3D scene. We therefore aim to generate plausible, spatially coherent world-action sequences conditioned on the given visual observations.

% \subsection{Unified World-Action Generation}
\subsection{Spatially Aligned World-Action}
\paragrapht{Image-Aligned Camera-Ray Representation.}
To jointly model camera motion and visual observations, we represent camera actions as spatially structured viewing geometry rather than compact frame-level motion vectors~\citep{azuma2026navwam,yang2026wam}. While compact vectors describe global motion, they do not explicitly associate viewing geometry with individual image locations, making it less direct to model spatial relationships between camera motion and visual content. We therefore adopt dense Pl\"ucker raymaps, which associate each image location with its viewing ray and provide an image-aligned basis for visual–camera interactions. To leverage the spatiotemporal representations learned by the pretrained DiT~\citep{ali2025world}, we encode camera geometry using the same RGB video VAE, providing a compatible video-latent interface for both modalities. This allows camera-ray and visual tokens to interact through shared self-attention, enabling joint modeling of viewing geometry and visual content.

Specifically, each viewing ray at pixel $(u,v)$ and time $t$ is represented by its direction $\mathbf d_t(u,v)$ and moment $\mathbf m_t(u,v)=\mathbf o_t\times\mathbf d_t(u,v)$, where $\mathbf o_t$ denotes the camera center. We organize these per-pixel vectors into image-aligned direction and normalized moment maps, denoted by $\mathbf R_t^{\mathrm{dir}}$ and $\mathbf R_t^{\mathrm{mom}}$. To accommodate the three-channel input of the pretrained video VAE $\mathcal E$, we form their temporal sequences as $\mathbf R^{\mathrm{dir}}=\{{\mathbf R_t^{\mathrm{dir}}}\}_{t=0}^{N-1}$ and $\mathbf R^{\mathrm{mom}}=\{{{\mathbf R}_t^{\mathrm{mom}}}\}_{t=0}^{N-1}$, encode them separately, and concatenate the resulting latents along the channel dimension,
% Specifically, each viewing ray at pixel $(u,v)$ and time $t$ is represented by its direction $\mathbf{d}_{t(u,v)}$ and moment $\mathbf{m}_{t(u,v)}=\mathbf o_t\times\mathbf d_t(u,v))$, where $\mathbf{o}_t$ denotes the camera center. To accommodate the three-channel input of the pretrained video VAE $\mathcal{E}$, we decompose the six-channel raymaps into direction and moment sequences, $\mathcal{R}^\text{dir}$ and $\mathcal{R}^\text{mom}$, respectively. We encode the direction and normalized moment sequences separately and concatenate their latents,
% The direction and moment components form two three-channel sequences, $\mathcal{R}^d$ and $\mathcal{R}^m$, respectively. To leverage the pretrained video VAE without modifying its input architecture, we separately encode the direction and normalized moment maps using the same video VAE $\mathcal E$ employed for RGB observations,
% \begin{equation}
% \mathbf Z^a =
% \operatorname{Concat}_{C}
% \left(
% \mathcal E(\mathcal R^\text{dir}),
% \mathcal E(\mathcal R^\text{mom})
% \right),
% \quad
% \mathbf Z^v=\mathcal E(\{I\}_{t=0}^{N-1}).
% \end{equation}
\begin{equation}
\mathbf Z^a =
\operatorname{Concat}_{C}\left(
\mathcal E(\mathbf R^{\mathrm{dir}}),
\mathcal E(\mathbf R^{\mathrm{mom}})
\right),
\quad
\mathbf Z^v=\mathcal E(\{I_t\}_{t=0}^{N-1}).
\end{equation}
% where $\widetilde{\mathbf R}_t^{\mathrm{mom}}$ denotes the normalized moment map. 
The latents are projected through modality-specific patch embeddings and jointly processed by a shared video DiT. 
Details and analyses are provided in Appendix~\ref{app:impl} and Appendix~\ref{app:analysis}.
% allowing camera geometry and visual observations to be jointly processed in compatible video latent representations through modality-specific patch embeddings and a shared video DiT.

% To reduce the computational overhead of dense camera-ray tokens, we construct raymaps at a lower spatial resolution than RGB frames, reducing the number of camera-ray tokens while retaining their image-aligned structure. We apply modality-specific patch embeddings, concatenate the resulting visual and camera-ray tokens along the token dimension, and jointly process them through a pretrained video DiT
\paragrapht{Shared Spatiotemporal Positional Alignment.}
Our image-aligned camera-ray representation and shared VAE provide spatially corresponding latent grids for joint camera–visual modeling. To reduce computational overhead, we construct camera-ray tokens at a lower spatial resolution than visual tokens. Since camera motion induces spatially varying visual changes, visual-camera interactions should associate viewing geometry with visual features at corresponding image locations, despite their different resolutions. We therefore employ shared 3D rotary positional embeddings (RoPE)~\citep{su2024roformer}, assigning both modalities coordinates within a common spatiotemporal reference frame,
% To establish a common spatiotemporal reference for cross-modal interactions through shared self-attention, we assign both modalities 3D RoPE~\citep{su2023roformerenhancedtransformerrotary} coordinates while accounting for their different resolutions,
% While this representation enables joint modeling, maintaining spatial correspondence between the two modalities requires accounting for their different token resolutions. To reduce computational overhead, we construct camera-ray tokens at a lower spatial resolution than visual tokens. We therefore assign both modalities 3D RoPE~\citep{} coordinates within a shared spatiotemporal reference frame,
% To account for their different spatial resolutions, we assign 3D RoPE~\citep{} coordinates within a shared spatiotemporal reference frame. Specifically, the positional coordinates for visual and camera-ray tokens are defined as:
\begin{equation}
\label{eq:rope_align}
\mathbf p^v_{\tau,h,w}
=(\tau,h,w),\
\mathbf p^a_{\tau,h,w}
=\left(
\tau,
\rho h+\frac{\rho-1}{2},
\rho w+\frac{\rho-1}{2}
\right),
\end{equation}
where $\tau$ denotes the temporal token index, $(h,w)$ denotes the spatial indices, and $\rho$ is the spatial resolution ratio between visual and camera-ray token grids. By sharing the same RoPE frequencies, both modalities use a consistent positional reference that facilitates interactions between spatially corresponding tokens. Fig.~\ref{fig:attn_viz} (a) visualizes the resulting cross-modal attention between camera-ray and visual tokens, highlighting their spatial correspondence. Additional analyses are in Appendix~\ref{app:analysis:1}.
% Conditioned on $\{I_\text{hist}\}_{t=0}^{N_\text{hist}-1}, I_\text{anc}^s$ and $I_\text{anc}^g$, the shared DiT jointly predicts visual and camera-ray latents through flow matching. The predicted camera-ray latents are then split along the channel dimension and separately decoded into direction and moment maps, yielding the generated camera-ray fields.

\paragrapht{World-Action Flow Matching.} 
We train visual and camera-ray latents using flow matching. For each modality $m\in\{v,a\}$, let $\mathbf{x}_0^m=\mathbf{Z}^m$ denote its clean latent. Given Gaussian noise $\boldsymbol{\epsilon}^m\sim\mathcal{N}(\mathbf{0},\mathbf{I})$ and noise level $\sigma\in[0,1]$, we construct the noisy latent and target velocity as
\begin{equation}
\mathbf{x}_\sigma^m=(1-\sigma)\mathbf{x}_0^m+\sigma\boldsymbol{\epsilon}^m,
\qquad
\mathbf{v}^{m*}=\boldsymbol{\epsilon}^m-\mathbf{x}_0^m.
\label{eq:flow_matching}
\end{equation}

During joint generation, both modalities share the same noise level $\sigma$, and the shared DiT predicts their respective velocities conditioned on the historical observations and visual anchors. The flow-matching objectives are defined as:
% To jointly learn camera motion and visual observations, we extend the flow-matching objective in Sec.~\ref{sec:method:prelim} to both modalities. In the joint-generation mode, visual and camera-ray latents are noised at the same level $\sigma$, and the shared DiT predicts their respective velocities. The objectives are defined as:
\begin{equation}
\begin{aligned}
\label{eq:flow_matching_loss}
\mathcal{L}_{\mathrm{FM}}^v
&=
\mathbb{E}\left[
\left|
\hat{\mathbf{v}}^v-\mathbf{v}^{v*}
\right|_2^2
\right], \quad
\mathcal{L}_{\mathrm{FM}}^a
=
\mathbb{E}\left[
\left|
\hat{\mathbf{v}}^a-\mathbf{v}^{a*}
\right|_2^2
\right],
\end{aligned}
\end{equation}
where $\hat{\mathbf{v}}^m$ denotes the velocity predicted by the shared DiT for modality $m$. We additionally employ a camera-conditioned mode that provides clean camera-ray latents and disables $\mathcal{L}_{\mathrm{FM}}^a$.
% where $\mathbf{v}^{v*}$ and $\mathbf{v}^{a*}$ denote the target velocities. We additionally employ a camera-conditioned mode that provides clean camera-ray latents and optimizes only $\mathcal{L}_{\mathrm{FM}}^v$, enabling visual generation under specified camera motion.
% During inference, the generated camera-ray latents are decoded into direction and moment maps, from which camera poses are recovered to obtain the camera trajectory.
% \subsection{Spatially Aligned World-Action Representations}

\begin{table*}[t]
\centering
\caption{\textbf{Quantitative comparison.}
Results before and after the slash (/) correspond to the
CARLA~\citep{dosovitskiy2017carla}
validation benchmark (synthetic) and the unseen real-world
benchmark~\citep{pan2025lookout},
respectively. $\ast$ indicates action errors computed from
predefined trajectories obtained through VGGT-$\Omega$~
\citep{wang2026vggt} pose estimation with SLERP
interpolation or external planning~
\citep{sridhar2024nomad},
yielding identical results for methods sharing the same trajectory. For reference, ground-truth videos have MEt3R scores of 0.039 / 0.045.}
\label{tab:main}\vspace{-10pt}

\small
\setlength{\tabcolsep}{3pt}

\resizebox{\textwidth}{!}{%
\begin{tabular}{l c cc c ccc ccc c}
\toprule
& & \multicolumn{2}{c}{Video Quality}
& Goal
& \multicolumn{3}{c}{Action Faithfulness}
& \multicolumn{3}{c}{Video Motion Accuracy}
& 3D Cons. \\
\cmidrule(lr){3-4}
\cmidrule(lr){5-5}
\cmidrule(lr){6-8}
\cmidrule(lr){9-11}
\cmidrule(l){12-12}

Method & $\tau_A$
& FVD$_{16}\downarrow$
& FVD$_{\text{all}}\downarrow$
& SR$\uparrow$
& CamMC$\downarrow$
& TransErr$\downarrow$
& ATE/Len$\downarrow$
& CamMC$\downarrow$
& TransErr$\downarrow$
& ATE/Len$\downarrow$
& MEt3R$\downarrow$ \\
\midrule

\rowcolor{gray!13}
\multicolumn{12}{@{}l}{\textit{Video only}} \\

Wan2.1-FLF2V-14B~\citep{wan2025wan}
& --
& 597.7 / 565.4 & 680.6 / 807.0
& 0.183 / 0.233
& -- & -- & --
& 0.666 / 0.455 & 0.600 / 0.295 & 0.108 / 0.078
& 0.081 / 0.097 \\

Wan2.1-VACE-14B~\citep{jiang2025vace}
& --
& 562.3 / 488.9 & 761.4 / 921.8
& 0.142 / 0.183
& -- & -- & --
& 0.623 / 0.458 & 0.536 / 0.307 & 0.104 / 0.081
& 0.073 / 0.041 \\

Wan2.2-Fun-A14B-InP~\citep{wan2025wan}
& --
& 361.1 / 376.9 & 412.2 / 545.9
& 0.267 / 0.292
& -- & -- & --
& {0.493} / 0.424
& 0.399 / 0.261
& 0.073 / 0.070
& 0.038 / 0.032 \\

\midrule
\rowcolor{gray!13}
\multicolumn{12}{@{}l}{\textit{Pose-then-generate}} \\

VGGT-$\Omega$~\citep{wang2026vggt}
+ SEVA~\citep{zhou2025stable}
& Interpolation
& 511.0 / 514.8 & 499.8 / 765.2
& \underline{0.733} / 0.450
& {0.533}$^{*}$ / {0.375}$^{*}$
& 0.442$^{*}$ / {0.232}$^{*}$
& 0.078$^{*}$ / 0.060$^{*}$
& 0.543 / \underline{0.371}
& 0.456 / \underline{0.227}
& 0.080 / {0.060}
& 0.035 / 0.036 \\

VGGT-$\Omega$~\citep{wang2026vggt}
+ VGGT-Diff~\citep{chen2026vggt}
& Interpolation
& 535.7 / 591.9 & 581.9 / 1038.7
& \textbf{0.892} / \underline{0.483}
& {0.533}$^{*}$ / {0.375}$^{*}$
& 0.442$^{*}$ / 0.232$^{*}$
& 0.078$^{*}$ / 0.060$^{*}$
& 0.554 / 0.373
& 0.465 / 0.231
& 0.081 / \underline{0.060}
& {0.034} / 0.033 \\

\midrule
\rowcolor{gray!13}
\multicolumn{12}{@{}l}{\textit{Plan-then-generate}} \\

NWM~\citep{bar2025navigation}
& NoMaD~\citep{sridhar2024nomad}
& 1045.3 / 765.8 & 1120.6 / 935.4
& 0.000 / 0.017
& 0.576$^{*}$ / 0.547$^{*}$
& {0.433}$^{*}$ / 0.344$^{*}$
& 0.075$^{*}$ / 0.087$^{*}$
& 1.518 / 1.079
& 1.447 / 0.945
& 0.264 / 0.240
& \textbf{0.025} / \underline{0.024} \\

DeepVerse~\citep{chen2025deepverse}
& NoMaD~\citep{sridhar2024nomad}
& 692.5 / 785.2 & 617.5 / 1138.9
& 0.133 / 0.058
& 0.576$^{*}$ / 0.547$^{*}$
& {0.433}$^{*}$ / 0.344$^{*}$
& 0.075$^{*}$ / 0.087$^{*}$
& \underline{0.468} / 0.489
& \underline{0.360} / 0.307
& \underline{0.063} / 0.079
& 0.036 / 0.029 \\

LingBot-World~\citep{team2026advancing}
& NoMaD~\citep{sridhar2024nomad}
& 442.7 / 685.9 & 559.6 / 738.0
& 0.167 / 0.117
& 0.576$^{*}$ / 0.547$^{*}$
& {0.433}$^{*}$ / 0.344$^{*}$
& 0.075$^{*}$ / 0.087$^{*}$
& 0.636 / 0.553
& 0.490 / 0.360
& 0.085 / 0.091
& 0.062 / 0.037 \\

EgoWM~\citep{bagchi2026walk}
& NoMaD~\citep{sridhar2024nomad}
& 582.2 / 625.8 & 1091.1 / 1044.2
& 0.083 / 0.050
& 0.576$^{*}$ / 0.547$^{*}$
& {0.433}$^{*}$ / 0.344$^{*}$
& 0.075$^{*}$ / 0.087$^{*}$
& 0.760 / 0.554
& 0.645 / 0.373
& 0.071 / 0.094
& \underline{0.027} / \textbf{0.023} \\

\midrule
\rowcolor{gray!13}
\multicolumn{12}{@{}l}{\textit{Joint action-video generation}} \\

Aether~\citep{aetherteam2025aethergeometricawareunifiedworld}
& Joint
& \underline{333.9} / \underline{340.5}
& \underline{262.2} / \underline{414.6}
& 0.592 / 0.375
& 0.646 / 0.455
& 0.569 / 0.342
& 0.102 / 0.090
& 0.592 / 0.400
& 0.509 / 0.289
& 0.091 / 0.078
& 0.038 / 0.035 \\

% TEMP: CARLA uses Ablation (IV), + Depth Prediction.
% Real-world Ours uses checkpoint 7500 (120 samples).
\rowcolor{purple!8}
\ours (\textbf{Ours})
& Joint
& \textbf{261.2} / \textbf{328.0}
& \textbf{209.9} / \textbf{387.4}
& 0.708 / \textbf{0.567}
& \textbf{0.278} / \textbf{0.353}
& \textbf{0.170} / \textbf{0.145}
& \textbf{0.032} / \textbf{0.041}
& \textbf{0.331} / \textbf{0.355}
& \textbf{0.243} / \textbf{0.169}
& \textbf{0.044} / \textbf{0.041}
& 0.047 / 0.058 \\

\bottomrule
\end{tabular}%
}
\end{table*}

\subsection{Goal-Aware World-Action Learning}
\label{sec:goal-aware}
% \paragrapht{Appearance-Invariant Goal Conditioning.}
% \input{figures/goal_aux_effect}
\paragrapht{Goal-Relative Direction and Distance Supervision.}
\label{sec:goal-aware:goal_dir_dist}
The goal anchor specifies the destination but provides no explicit guidance on \textit{how to reach it}. While joint flow matching learns goal-conditioned camera-ray generation, it does not directly supervise the spatial relationship between intermediate viewpoints and the goal. We therefore introduce goal-relative supervision on the generated camera-ray representations, encouraging them to capture how each viewpoint relates spatially to the destination.
% We therefore introduce an auxiliary prediction head on the camera-ray tokens to estimate these goal-relative quantities at each latent frame. This encourages the camera-motion representation to capture its progress toward and orientation relative to the destination throughout the generated sequence.

% To define the supervision targets, we compute the displacement from each camera viewpoint to the goal using ground-truth poses. Given the camera position $\mathbf{pos}_k$ and heading $\psi_k$ at latent frame $k$, and the goal position $\mathbf{pos}_g$, we define
Using ground-truth camera poses, we compute the displacement from each intermediate viewpoint to the goal. Given the camera position $\mathbf{pos}_k$, heading $\psi_k$, and goal position $\mathbf{pos}_g$ corresponding to latent timestep $k$, we define:
% \begin{equation}
% \begin{aligned}
% \boldsymbol{\Delta}_k^g
% &= \mathbf R(-\psi_k)(\mathbf{pos}_g-\mathbf{pos}_k),\\
% d_k^*
% &= \|\boldsymbol{\Delta}_k^g\|_2/s_g,\quad
% \mathbf u_k^*
% = \frac{\boldsymbol{\Delta}_k^g}
% {\|\boldsymbol{\Delta}_k^g\|_2+\delta},
% \end{aligned}
% \end{equation}
\begin{equation}
\begin{aligned}
\label{eq:goal_dir_dist}
\boldsymbol{\Delta}_k^g
&=\operatorname{Rot}(-\psi_k)(\mathbf{pos}_g-\mathbf{pos}_k),\\
d_k^*
&=||\boldsymbol{\Delta}_k^g||_2/s_g,\quad
\mathbf u_k^*
=\frac{\boldsymbol{\Delta}_k^g}
{||\boldsymbol{\Delta}_k^g||_2+\delta}.
\end{aligned}
\end{equation}
where $\mathbf{pos}_k,\mathbf{pos}_g\in\mathbb R^2$, $\operatorname{Rot}(-\psi_k)$ transforms the displacement into the egocentric coordinate frame, $s_g>0$ is a distance scaling factor, and $\delta>0$ ensures stability.

% To supervise the representation responsible for camera-motion generation, we predict these quantities from the camera-ray features of the final DiT block. Let $\mathbf H_k^a$ denote the hidden features of camera-ray tokens at latent frame $k$. We spatially aggregate these features and apply an auxiliary prediction head $g_\phi$ as
Since camera-ray tokens represent camera motion and incorporate goal-conditioned information through shared self-attention, we apply goal-relative supervision to their final DiT features. Let $\mathbf H_k^a$ denote the camera-ray hidden features at latent frame $k$. As the supervision targets describe each camera viewpoint rather than individual rays, we spatially aggregate these features and apply an auxiliary prediction head $g_\phi$ as:
\begin{equation}
\begin{aligned}
(\hat d_k,\tilde{\mathbf u}_k)
&=g_\phi\left(
\operatorname{LN}(\operatorname{Pool}(\mathbf H_k^a))
\right),\quad
\hat{\mathbf u}_k
=\frac{\tilde{\mathbf u}_k}
{\|\tilde{\mathbf u}_k\|_2+\delta},
\end{aligned}
\end{equation}
where $\hat d_k$ and $\hat{\mathbf u}_k$ denote the predicted goal-relative distance and direction, respectively. We supervise these using:
\begin{equation}
\label{eq:goal_loss_final}
\mathcal L_{\mathrm{goal}}
= \frac{1}{N_a}\sum_{k=0}^{N_a-1}
\left[
\operatorname{SmoothL1}(\hat d_k,d_k^*)
+
\lambda_{\mathrm{dir}}
(1-\hat{\mathbf u}k^\top\mathbf u_k^*)
\right],
\end{equation}
where $N_a$ is the number of predicted camera-ray latent frames and $\lambda_{\mathrm{dir}}$ weights the direction loss. Fig.~\ref{fig:goal_aux} compares the predicted goal-relative distance and direction with their ground-truth ones across generated viewpoints, alongside the corresponding camera trajectory.

\paragrapht{Appearance-Robust Goal Conditioning.}
Goal images may vary in appearance across weather conditions, potentially encouraging reliance on visual similarity rather than spatial cues. To reduce this dependence, we randomly replace the goal image with its cross-weather counterpart while preserving the original goal pose and goal-relative supervision. We additionally provide a conditioning mode embedding to indicate whether the goal image has been replaced. This encourages goal-conditioned motion generation to remain robust to appearance variations. Details and analyses are in Appendix~\ref{app:data:2} and Appendix~\ref{app:analysis:2}.
% The visual appearance of a goal anchor may vary across environmental conditions, even when the destination remains unchanged. To encourage robustness to such variations, we randomly replace the goal image with its cross-weather sibling during training while preserving the original goal pose. This allows different visual appearances of the same destination to share identical goal-relative supervision. We additionally provide a conditioning mode embedding that indicates whether the goal image has been replaced. By exposing the model to appearance variations while maintaining consistent spatial targets, this strategy encourages goal-conditioned motion generation to be less sensitive to changes in visual appearance.

% \subsection{Geometry-Grounded Residual Consistency Learning}
% \input{figures/main_qual}
\begin{figure*}[t]       
    \centering    
    \includegraphics[width=\textwidth]{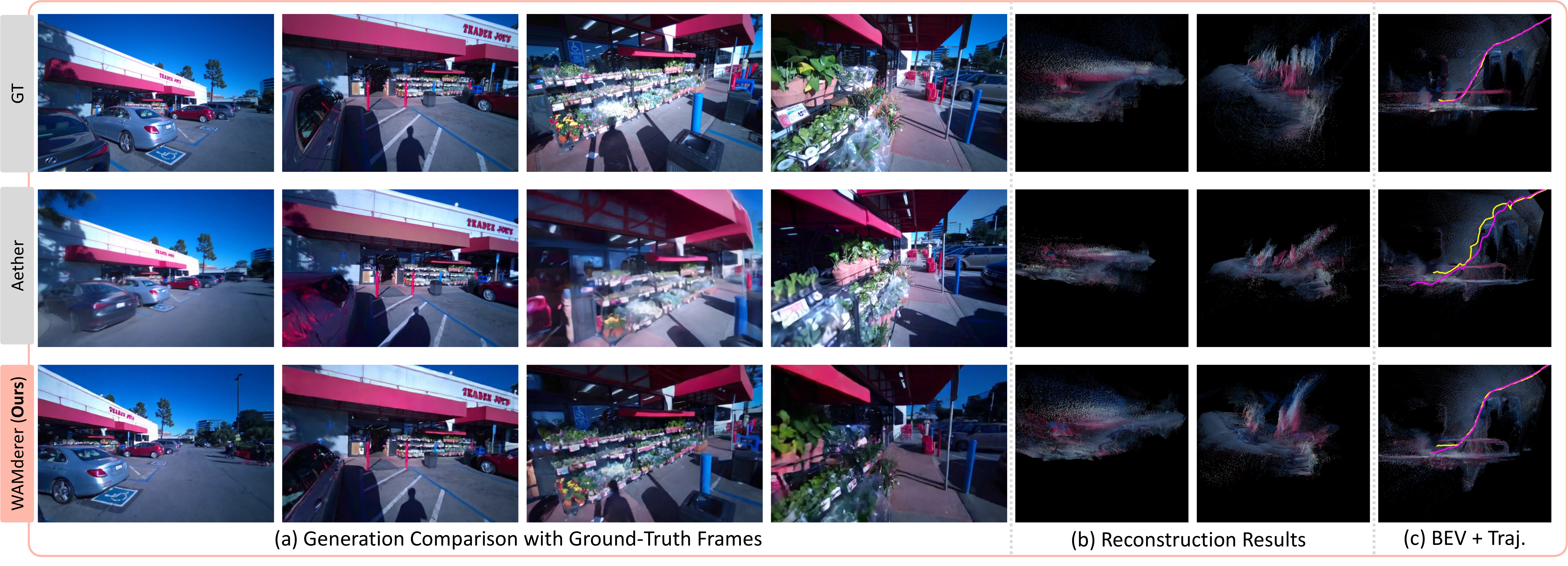}
    \vspace{-20pt}
\caption{
\textbf{3D lifting on the unseen real-world dataset~\citep{pan2025lookout}.} (a) Comparison of generated frames with ground truth. (b) 3D reconstructions using depth maps and camera trajectories, visualized from two viewpoints ($90^\circ$ and $180^\circ$). For Aether~\citep{aetherteam2025aethergeometricawareunifiedworld} and \ours, reconstruction uses the generated camera trajectory and depth. (c) Bird’s-eye views of DA3 reconstructions. \textcolor{yellow}{Yellow} indicates trajectories recovered from videos using DA3, while pink denotes ground-truth poses (GT) or predicted poses (Aether and \ours). \textcolor{magenta}{Pink} trajectories are aligned by rotation and scale while preserving the shared starting point (green). Closer overlap indicates stronger video–action coherence.
}
    \vspace{-10pt}
    \label{fig:3d_lifting}   
\end{figure*}

\subsection{Depth-Guided Geometric Supervision}
\label{sec:depth_sup}
Spatially aligned world-action representations enable joint visual–camera modeling, while goal-aware supervision encourages motion toward the destination. However, camera rays describe viewing geometry without determining the scene structure or correspondences across views. We therefore introduce auxiliary depth prediction to encourage scene-aware representations and geometry-guided residual consistency to promote cross-view coherence.

\paragrapht{Auxiliary Depth Prediction.}
\label{sec:aux_depth_pred}
% As the camera moves through an environment, changes in perspective and visibility depend on the underlying 3D scene structure. While visual flow matching learns to generate RGB observations and goal-aware supervision provides spatial guidance for camera motion, neither directly supervises the scene geometry underlying these viewpoint changes. To encourage the model to capture this spatial structure, we introduce an auxiliary depth prediction branch that provides geometric supervision to the shared DiT representation.
% To complement image-aligned viewing geometry with information about the underlying scene structure, we introduce auxiliary depth supervision on the shared DiT features. Rather than treating depth as an additional generative modality, we predict disparity maps from intermediate features using additional transformer blocks and a DPT head~\citep{Ranftl_2021_ICCV}. Following Depth Anything 3~\citep{lin2025depth3recoveringvisual}, we employ a scale-and-shift-invariant depth objective~\citep{ranftl2020robustmonoculardepthestimation},
Beyond goal-directed motion, coherent traversal generation also requires visual observations to remain consistent with the underlying scene geometry across viewpoints. Since camera rays describe viewing geometry but not the depths of observed surfaces, we introduce auxiliary depth supervision to encourage scene-aware visual representations. Rather than treating depth as an additional generative modality, we predict disparity maps from intermediate DiT features using copy-initialized transformer blocks followed by a DPT head~\citep{Ranftl_2021_ICCV}. Following Depth Anything 3~\citep{lin2025depth}, we employ a scale-and-shift-invariant depth objective~\citep{ranftl2020towards} as: $\mathcal L_{\mathrm{depth}}
=\mathcal L_{\mathrm{ssi}}
+\lambda_{\mathrm{grad}}\mathcal L_{\mathrm{grad}},$
% \begin{equation}
% \mathcal L_{\mathrm{depth}}
% =\mathcal L_{\mathrm{ssi}}
% +\lambda_{\mathrm{grad}}\mathcal L_{\mathrm{grad}},
% \end{equation}
where $\mathcal L_{\mathrm{ssi}}$ measures aligned disparity error and $\mathcal L_{\mathrm{grad}}$ penalizes spatial gradients of the disparity residual. 

\paragrapht{Geometry-Guided Residual Consistency Loss.}
% While auxiliary depth supervision encourages scene-aware representations, it does not directly regularize visual predictions across viewpoints. To establish cross-view correspondences, we use ground-truth depth and camera poses to warp visual latents in the compressed video latent space~\citep{bao2023latentwarpconsistentdiffusionlatents,wang2026latentspatialmemory}, avoiding costly RGB decoding~\citep{an2026vggrpoworldconsistentvideogeneration}. However, directly matching warped latents can penalize even perfect reconstructions, as ground-truth latents may differ due to view-dependent appearance, non-equivariant VAE encoding, and resampling errors. We therefore align reconstruction residuals rather than the latents themselves, using visibility masks to exclude invalid correspondences. This objective incurs no penalty for perfect reconstructions while encouraging prediction errors to remain consistent across viewpoints.
While auxiliary depth supervision encourages scene-aware representations, it does not directly regularize visual predictions across viewpoints. Inspired by prior work on latent-space warping~\citep{bao2023latentwarp,wang2026latent}, we use ground-truth depth and camera poses to establish cross-view correspondences directly in the compressed video latent space, avoiding costly RGB decoding~\citep{an2026vggrpo}. However, directly matching warped latents can penalize even perfect reconstructions, as ground-truth latents may differ due to view-dependent appearances, non-equivariant VAE encoding, and resampling errors. We therefore align reconstruction residuals rather than the latents themselves, using visibility masks to exclude invalid correspondences. This objective incurs no penalty for perfect reconstructions while encouraging prediction errors to remain consistent across viewpoints.
% While auxiliary depth supervision encourages the model to capture scene geometry, it does not directly constrain cross-view consistency in generated observations. Geometric warping provides a natural way to establish correspondences across viewpoints. However, even ground-truth observations exhibit discrepancies under warping due to resampling, occlusion, and imperfect correspondences. Directly matching warped observations can therefore penalize correct reconstructions. To address this, we introduce a residual consistency objective that aligns reconstruction errors rather than visual observations themselves. We apply this supervision in the latent space of the video DiT to avoid the computational overhead of decoding video frames with gradients.
Using the flow-matching, we define the visual reconstruction residual at latent timestep $k$ as $\mathbf{e}_{k}=\mathbf{x}_{\sigma,k}^{v}-\sigma\hat{\mathbf{v}}_{k}^{v}-\mathbf{x}_{0,k}^{v}$. Given a geometric warping operator $\mathcal W_{s\rightarrow t}$ derived from ground-truth depth and poses, we define the residual consistency loss as:

% Following Sec.~\ref{sec:method:prelim}, we estimate the clean visual latent and its reconstruction residual at frame $k$ as

% \begin{equation}
% \hat{\mathbf x}_{0,k}
% =\mathbf x_{\sigma,k}-\sigma\hat{\mathbf v}_k^v,
% \qquad
% \mathbf e_k=\hat{\mathbf x}_{0,k}-\mathbf x_{0,k}.
% \end{equation}
% Using geometric warping $\mathcal W_{s\rightarrow t}$ derived from ground-truth depth and camera poses, the residual consistency loss as:
\begin{equation}
\label{eq:vcons_loss}
\mathcal L_{\mathrm{vcons}}
=
\frac{
\sum_{(t,s)\in\mathcal P}
\left\|
\mathbf e_t-
\operatorname{sg}\left(\mathcal W_{s\rightarrow t}[\mathbf e_s]\right)
\right\|_{1,M_{ts}}
}{
\sum_{(t,s)\in\mathcal P}\|M_{ts}\|_1
}.
\end{equation}
where $\mathcal P$ denotes sampled frame pairs, $M_{ts}$ masks invalid correspondences, $\|\cdot\|_{1,M_{ts}}$ denotes the masked $\ell_1$ sum, and $\operatorname{sg}$ stops gradients through the warped source residual.
%Ground-truth geometry is used only during training. 
Further analyses are in Appendix~\ref{app:analysis:3}.

\section{Experiments}
\label{sec:experiments}

\begin{table}[t]
\centering
\caption{\textbf{Depth estimation and video-action coherence.} For both methods, we measure coherence between the trajectory recovered from jointly generated actions and the trajectory estimated by DA3 from the generated video. Aether~\citep{aetherteam2025aethergeometricawareunifiedworld} in goal-conditioned visual planning mode receives an additional ground-truth intermediate frame for its two-chunk rollout (Appendix~\ref{app:eval:4}).}
\label{tab:geometry_comparison}
\vspace{-10pt}
\small
\setlength{\tabcolsep}{3pt}
\renewcommand{\arraystretch}{1.1}

\resizebox{\columnwidth}{!}{%
\begin{tabular}{@{}lccccccc@{}}
\toprule
& \multicolumn{3}{c}{Depth Estimation}
& \multicolumn{4}{c}{Video--Action Coherence} \\
\cmidrule(lr){2-4}
\cmidrule(l){5-8}

Method
& AbsRel$\downarrow$
& $\delta_1$$\uparrow$
& $\delta_{1.5}$$\uparrow$
& RotErr$\downarrow$
& TransErr$\downarrow$
& CamMC$\downarrow$
& ATE/Len$\downarrow$ \\
\midrule

Aether~\citep{aetherteam2025aethergeometricawareunifiedworld}
& 0.506 / 0.502
& 0.571 / 0.582
& 0.739 / 0.816
& 4.134 / 4.054
& 0.048 / 0.049
& 0.119 / 0.118
& 0.057 / 0.052 \\

\rowcolor{purple!8}
\ours (\textbf{Ours})
& \textbf{0.175} / \textbf{0.190}
& \textbf{0.801} / \textbf{0.707}
& \textbf{0.903} / \textbf{0.847}
& \textbf{1.864} / \textbf{1.862}
& \textbf{0.018} / \textbf{0.016}
& \textbf{0.052} / \textbf{0.062}
& \textbf{0.022} / \textbf{0.023} \\

\bottomrule
\end{tabular}%
}
\end{table}

\begin{table*}[t]
\centering
\caption{\textbf{Ablation study.}}
\label{tab:ablation}
\vspace{-10pt}

\small
\setlength{\tabcolsep}{3pt}
\renewcommand{\arraystretch}{1.1}

\resizebox{\textwidth}{!}{%
\begin{tabular}{@{}c|l cc c ccc ccc ccc@{}}
\toprule
& & \multicolumn{2}{c}{Video Quality}
& Goal
& \multicolumn{3}{c}{Action Faithfulness}
& \multicolumn{3}{c}{Video--Action Coherence}
& \multicolumn{3}{c}{3D Consistency} \\
\cmidrule(lr){3-4}
\cmidrule(lr){5-5}
\cmidrule(lr){6-8}
\cmidrule(lr){9-11}
\cmidrule(l){12-14}

& Variant
& FVD$_{16}\downarrow$
& FVD$_{\text{all}}\downarrow$
& SR$\uparrow$
& RotErr$\downarrow$
& ATE/Len$\downarrow$
& CAMMC $\downarrow$
& RotErr$\downarrow$
& ATE/Len$\downarrow$
& CAMMC $\downarrow$
& MEt3R$\downarrow$
& PSNR$\uparrow$
& LPIPS$\downarrow$ \\
\midrule

(I) & Joint FM + Compact Action Token
& 329.74 & 384.11 & 0.467
& 11.59 & 0.053 & 0.432
& 3.74 & 0.029 & 0.108
& 0.096 & 15.129 & 0.495 \\

(II) & Joint FM + Spatially Aligned Action Token
& 289.62 & 253.62 & 0.542
& 10.33 & 0.038 & 0.346
& \underline{2.83} & 0.026 & 0.076
& 0.061 & 15.744 & 0.457 \\

(III) & (II) + Goal Aux.
& \textbf{246.31} & 238.73 & 0.633
& 8.73 & 0.037 & 0.309
& 3.55 & 0.029 & 0.096
& 0.067 & \underline{16.590} & 0.416 \\

(IV) & (III) + Depth Prediction
& {261.90} & \underline{225.71} & \underline{0.667}
& \underline{8.09} & \underline{0.032} & \underline{0.279}
& 2.87 & \underline{0.024} & \underline{0.075}
& \underline{0.052} & 16.585 & \underline{0.416} \\

\midrule
\rowcolor{purple!8}
(V) & (IV) + Residual Consistency. (\textbf{Ours})
& \underline{261.17} & \textbf{209.88} & \textbf{0.708}
& \textbf{7.89} & \textbf{0.032} & \textbf{0.278}
& \textbf{1.86} & \textbf{0.022} & \textbf{0.052}
& \textbf{0.047} & \textbf{16.646} & \textbf{0.401} \\

\bottomrule
\end{tabular}
}
\end{table*}

\subsection{Experimental Setup}
\paragrapht{Datasets.}
We evaluate on the validation split of synthetic~\citep{dosovitskiy2017carla} traversal dataset and on LookOut~\citep{pan2025lookout}, an unseen real-world egocentric navigation benchmark. Our CARLA~\citep{dosovitskiy2017carla} traversal dataset provides synchronized RGB frames, depth maps, and ground-truth camera poses across diverse routes and weather conditions. Additional details are provided in Appendix~\ref{app:data}.

\paragrapht{Metric.}
We evaluate video quality using FVD~\citep{unterthiner2018towards}, reporting FVD$_{16}$ and FVD$_{\text{all}}$ over 16-frame clips and full-length videos, respectively. We assess 3D consistency using MEt3R~\citep{asim2025met3r}. For goal-directed traversal, we report Goal Success Rate (Goal SR) and evaluate three trajectory agreements. \textit{Action Faithfulness} compares predicted trajectories against ground truth, while \textit{Video Motion Accuracy} compares trajectories estimated from generated videos using Depth Anything 3~\citep{lin2025depth} against ground truth. \textit{Video-Action Coherence} measures agreement between predicted and video-derived trajectories. All three use absolute translation error (TransErr), normalized trajectory error (ATE/Len), and absolute camera motion consistency (CamMC), with additional absolute rotation error (RotErr) for Video-Action Coherence. Details are in Appendix~\ref{app:eval}.
% We evaluate visual quality using FVD~\citep{unterthiner2019accurategenerativemodelsvideo}, trajectory accuracy using rotation and translation errors, and cross-view consistency using MEt3R~\citep{asim2026met3rmeasuringmultiviewconsistency}. We further assess Video–Action Coherence by comparing generated camera trajectories with motion independently recovered from generated videos.

\paragrapht{Video–Action Coherence.}
A coherent generation requires predicted camera motion to explain the viewpoint changes depicted in the generated video. However, Action Faithfulness and Video Motion Accuracy evaluate each output against ground truth separately, without directly assessing their agreement. Moreover, multiple valid paths may connect the same start and goal, limiting reference-based evaluation. We therefore introduce Video–Action Coherence, inspired by prior action-reconstruction and camera self-consistency evaluations~\citep{alignedctrlwam,zhou2026evo,jang2026rays}. Specifically, we compare generated camera trajectories with motion independently recovered from generated videos using Depth Anything 3~\citep{lin2025depth}. Details are provided in Appendix~\ref{app:eval:2}.
% Joint video and camera trajectory generation does not necessarily ensure geometric consistency between the two outputs. Inspired by prior action-reconstruction and camera self-consistency evaluations~\citep{peng2026ctrlwamcontrollableworldaction,zhou2026evowamevolvingworldaction,jang2026rayspixelslearningjoint}, we assess their agreement by comparing camera poses recovered from generated action with those independently estimated from generated videos using Depth Anything 3~\citep{lin2025depth3recoveringvisual}. We report rotation and translation direction errors between the two trajectories. Unlike ground-truth trajectory accuracy, this evaluation measures whether the generated camera motion agrees with the viewpoint changes depicted in the video.
% Video-Action Consistency
% CtrlWAM : joint video-action prediction에서 생성 영상과 action 일치 정도를 평가하고 영상으로부터 action을 복원하는 독립 inverse dynamic model을 사용함. 
% EVO-WWAM : IDM (inverse dynamic model) 기반 action reconstruction MSE를 검증 지표로 사용해서 생성된 video-action trajectory를 수용하거나 제외함. 
% Rays as Pixels : 비디오에서 카메라 예측하고 그 카메라로 영상을 재생성하는 순환 실험으로 self-consistency 평가함 -> 이거도 같이 돌려볼 수 있을 듯? 
% ReCamMaster : action 공동 생성하지는 않지만, 생성 영상에서 camera pose를 복원해서 기하학적으로 비교하는 평가의 근거가 됨. 
% 위의 내용들을 근거로 generated video (DA3) - pred action 이랑, self-consistency 평가 요소 추가. 

\paragrapht{Baseline.}
We compare against four categories of methods based on how intermediate camera action is obtained. \textit{Video-only} methods generate intermediate observations without explicit camera trajectories~\citep{wan2025wan,jiang2025vace}. \textit{Pose-then-generate} methods first estimate start and goal anchor poses using VGGT-$\Omega$~\citep{wang2026vggt}, interpolate the intermediate trajectory, and provide it to camera-conditioned models~\citep{zhou2025stable, chen2026vggt}. \textit{Plan-then-generate} methods obtain trajectories through model-based planning with a external goal-conditioned navigation policy~\citep{sridhar2024nomad}, followed by action-conditioned world model~\citep{bar2025navigation, chen2025deepverse,team2026advancing, bagchi2026walk}. We compare with Aether~\citep{aetherteam2025aethergeometricawareunifiedworld}, a unified world model for geometric reconstruction, video prediction, and goal-conditioned visual planning. Implementation details are in Appendix~\ref{app:eval:4}.
% 3d reconstruction models ?

% 1. video-first: video generation -> pose estimation models 
% 2. action-first: planning -> world model
% 3. joint generation : joint world-action model 

\subsection{Results}
\paragrapht{Qualitative Results.}
Fig.~\ref{fig:main_qual} presents qualitative comparisons across diverse traversal scenarios. Video-only methods~\citep{wan2025wan, jiang2025vace} exhibit abrupt scene changes or appearance drift when viewpoint changes reveal previously unseen regions, disrupting visual continuity. Pose-then-generate methods~\citep{wang2026vggt, zhou2025stable, chen2026vggt} interpolate camera trajectories without considering scene traversability, potentially intersecting unseen obstacles. Plan-then-generate methods~\citep{sridhar2024nomad,bar2025navigation, chen2025deepverse, team2026advancing, bagchi2026walk} incorporate goal-directed planning, but exhibit structural distortions and scene drift along the planned trajectories. Existing joint world-action models~\citep{aetherteam2025aethergeometricawareunifiedworld} struggle with substantial viewpoint changes, often preserving existing structures without progressively revealing unseen regions. This suggests that joint prediction alone does not ensure meaningful spatial progression. In contrast, our method more consistently reveals new regions while preserving recognizable structures across intermediate viewpoints. Fig.~\ref{fig:3d_lifting} illustrates 3D reconstruction on unseen real-world scenes using own generated video, depth, and camera trajectory. Compared with Aether~\citep{aetherteam2025aethergeometricawareunifiedworld}, our method better preserves scene structure while achieving closer agreement between predicted and video-derived camera trajectories.
% Fig.~\ref{fig:main_qual} presents qualitative comparisons across diverse traversal scenarios. Several video-only methods~\citep{wan2025wanopenadvancedlargescale, jiang2025vace, wan2.2_fun_inp} exhibit abrupt scene changes or appearance drift as viewpoints change and previously unseen regions become visible. Pose-then-generate methods~\citep{wang2026vggtomega, zhou2025stablevirtualcameragenerative, chen2026vggtdiffvisualgeometrymeets} rely on interpolated camera trajectories that do not account for scene traversability, potentially producing paths that intersect unseen obstacles. Plan-then-generate methods~\citep{sridhar2023nomadgoalmaskeddiffusion,bar2025navigationworldmodels, chen2025deepverse4dautoregressivevideo, robbyantteam2026advancingopensourceworldmodels, bagchi2026walkpaintingsegocentricworld} instead incorporate goal-directed planning, yet their generated observations can still exhibit structural distortions and scene drift along the planned trajectories. 
% \input{tables/depth_comparison}
% \input{tables/component_ablations}
\paragrapht{Quantitative Results.}
Tab.~\ref{tab:main} compares our framework with video-only~\citep{wan2025wan, jiang2025vace}, pose-then-generate~\citep{wang2026vggt,zhou2025stable,chen2026vggt}, plan-then-generate~\citep{sridhar2024nomad,bar2025navigation,chen2025deepverse,team2026advancing}, and joint world-action modeling~\citep{aetherteam2025aethergeometricawareunifiedworld} methods. Our method achieves strong performance across overall metrics on both synthetic and real-world benchmarks. In particular, compared with Aether~\citep{aetherteam2025aethergeometricawareunifiedworld}, our method improves both Action Faithfulness and Video Motion Accuracy, demonstrating more accurate camera trajectories and visual motion. Although some baselines achieve lower MEt3R scores than even ground-truth videos, they exhibit substantially lower goal success and motion accuracy. This observation aligns with prior findings that favorable consistency scores may accompany limited camera motion~\citep{asim2025met3r}, highlighting the importance of evaluating spatial progression alongside multi-view consistency. Further analysis is in Appendix~\ref{app:analysis}.
% Our method achieves superior performance across multiple metrics. Compared with Aether~\citep{aetherteam2025aethergeometricawareunifiedworld}, our method further improves action faithfulness and video–action coherence, suggesting that the generated camera trajectories better capture goal-directed movements while remaining consistent with the viewpoint changes depicted in the video. These improvements are consistent with our spatially aligned camera-ray representations and geometry-aware supervision, which facilitate camera-visual interactions and encourage geometrically coherent observations. Although interpolation-based methods achieve lower video–action errors, they rely on predefined trajectories rather than jointly predicting camera movements and visual content.

Tab.~\ref{tab:geometry_comparison} compares depth estimation and Video-Action Coherence against Aether~\citep{aetherteam2025aethergeometricawareunifiedworld}. \ours substantially improves depth accuracy and achieves consistently lower errors between predicted and video-derived camera trajectories. These results demonstrate more faithful and coherent goal-directed traversal, highlighting the benefits of our key components. Additional results are in Appendix~\ref{app:results}.

\subsection{Ablation Studies}
Tab.~\ref{tab:ablation} evaluates the contribution of each component. (I) establishes a joint flow matching baseline with compact 3-DoF action tokens lacking explicit spatial correspondence to visual tokens. (II) introduces spatially aligned camera-ray tokens with shared 3D RoPE, improving video quality, action faithfulness, and video–action coherence by facilitating interactions between spatially corresponding action and visual features. Fig.~\ref{fig:attn_viz} (b) shows that progressively blocking local ray-to-video attention degrades video-action coherence and goal reaching accuracy, highlighting the importance of spatially corresponding cross-modal interactions. (III) adds goal-aware supervision, improving goal success and action accuracy, but reducing video–action coherence, as it guides camera motion toward the goal without explicitly constraining visual changes. (IV) introduces auxiliary depth prediction to encourage geometry-aware visual representations, improving action faithfulness and video–action coherence. This suggests that geometric supervision complements goal-directed guidance by helping model viewpoint changes associated with camera motion. (V) introduces geometry-guided residual consistency to regularize visual prediction errors across viewpoints, improving video–action coherence while achieving the best goal success and action faithfulness. This suggests that cross-view regularization provides complementary benefits beyond (IV). Additional analyses are in Appendix~\ref{app:analysis}.
\section{Conclusion}
\label{sec:conclusion}
We introduced \ours, a spatially grounded world-action framework for imagining goal-directed traversals through unseen environments. By representing camera motion through image-aligned ray tokens, our approach jointly models where to move and what to see within a shared video DiT. Goal-aware supervision encourages movement toward the destination, while auxiliary depth prediction and geometry-guided residual consistency promote coherent visual observations across viewpoints. We also construct a CARLA traversal dataset and introduce a video–action coherence evaluation to assess agreement between generated camera trajectories and viewpoint changes in synthesized videos. Our work emphasizes the importance of spatial and geometric grounding for coherent world-action generation.
% \input{sec/2_formatting}
% \input{sec/3_finalcopy}
%\newpage
\section*{LLM Usage Statement}
% We used LLM-based tools to assist with language polishing and improving the clarity of the manuscript. All technical content and experimental results were reviewed and verified by the authors.
We used Claude (Anthropic) and ChatGPT (OpenAI) to edit and refine content produced by the authors in the text, the code and implementation, the design, execution, and analysis of the experiments.
No LLM or AI tool was used to collect citations or to generate research ideas, hypotheses, claims, or conclusions. All research decisions, technical content, experimental results, and conclusions were reviewed and verified by the authors, who take full responsibility for this submission.
{
    \small
    \bibliographystyle{ieeenat_fullname}
    \bibliography{main}
}
% Continue numbering from the main paper
\setcounter{figure}{7}
\setcounter{table}{3}

% ============================================================
% Supplementary Material
% ============================================================

\clearpage
\onecolumn
% \setcounter{page}{1}

% Appendix section numbering
\setcounter{section}{0}
\renewcommand{\thesection}{\Alph{section}}
\renewcommand{\thesubsection}{\thesection.\arabic{subsection}}

% Unique hyperlink destinations
\renewcommand{\theHsection}{supp.\Alph{section}}
\renewcommand{\theHsubsection}{supp.\Alph{section}.\arabic{subsection}}

% Clickable TOC entries with dotted leaders and page numbers
\newcommand{\suppTOCSection}[2]{%
    \noindent\hyperref[#1]{\textbf{#2}}%
    \nobreak\dotfill\nobreak\pageref{#1}\par
}

\newcommand{\suppTOCSubsection}[2]{%
    \noindent\hspace*{2em}%
    \hyperref[#1]{#2}%
    \nobreak\dotfill\nobreak\pageref{#1}\par\vspace{-5pt}
}

% ============================================================
% Appendix Table of Contents (One Column)
% ============================================================

\begin{center}
    {\Large\bfseries Supplementary Material\par}
\end{center}

%\vspace{1em}
\section*{\Large Content}

{
    \renewcommand{\baselinestretch}{1.8}\selectfont

    \suppTOCSection{app:impl}
        {A\quad Implementation Details}
    \suppTOCSubsection{app:impl:1}
        {A.1\quad Model Architecture Details}

    \suppTOCSubsection{app:impl:2}
        {A.2\quad Training Strategy and Objectives}

    \suppTOCSubsection{app:impl:3}
        {A.3\quad Inference Details}

    \suppTOCSection{app:eval}
        {B\quad Evaluation Details}

    \suppTOCSubsection{app:eval:1}
        {B.1\quad Experimental Setup}

    \suppTOCSubsection{app:eval:2}
        {B.2\quad Video-Action Coherence Metric}

    \suppTOCSubsection{app:eval:3}
        {B.3\quad Evaluation Metric Details}

    \suppTOCSubsection{app:eval:4}
        {B.4\quad Baseline Implementation Details}

    \suppTOCSection{app:data}
        {C\quad Dataset Construction}

    \suppTOCSubsection{app:data:1}
        {C.1\quad Traversal Dataset Collection}

    \suppTOCSubsection{app:data:2}
        {C.2\quad Goal Appearance Augmentation}

    \suppTOCSubsection{app:data:3}
        {C.3\quad Dataset Statistics}

    \suppTOCSection{app:results}
        {D\quad Additional Results}

    \suppTOCSubsection{app:results:1}
        {D.1\quad Additional Qualitative Comparisons}

    \suppTOCSubsection{app:results:2}
        {D.2\quad Additional Quantitative Comparisons}

    \suppTOCSubsection{app:results:3}
        {D.3\quad 3D Reconstruction and Trajectory Visualizations}

    \suppTOCSubsection{app:results:4}
        {D.4\quad Real-World Generalization}

    \suppTOCSubsection{app:results:5}
        {D.5\quad Zero-shot Navigation Results}

    \suppTOCSubsection{app:results:6}
        {D.6\quad Appearance-Robust Results}

    \suppTOCSubsection{app:results:7}
        {D.7\quad Camera-Controlled Generation}

    \suppTOCSection{app:analysis}
        {E\quad Additional Analyses}

    \suppTOCSubsection{app:analysis:1}
        {E.1\quad Spatially-Aligned Action Representations}

    \suppTOCSubsection{app:analysis:2}
        {E.2\quad Goal-Aware Supervision and Appearance Robustness}

    \suppTOCSubsection{app:analysis:3}
        {E.3\quad Geometry-Guided Residual Consistency}

    \suppTOCSubsection{app:analysis:4}
        {E.4\quad Camera-Ray VAE Reconstruction Fidelity}

    \suppTOCSubsection{app:analysis:5}
        {E.5\quad Understanding Multi-View Consistency Metrics}

    \suppTOCSection{app:limitations}
        {F\quad Limitations and Future Work}

    \vspace{10pt}
}

\vfill

% ============================================================
% Supplementary Body (Two Columns)
% ============================================================

\twocolumn

\section{Implementation Details}
\label{app:impl}

\subsection{Model Architecture Details}
\label{app:impl:1}
\ours builds on the pretrained Cosmos-Predict2.5-2B~\citep{ali2025world} video diffusion transformer (DiT), which consists of 28 transformer blocks with a hidden dimension of 2,048, 16 attention heads, and a spatial patch size of $2\times2$. We use the frozen Wan2.1 VAE~\citep{wan2025wan} to encode RGB observations into 16-channel latents, with temporal and spatial compression factors of 4 and 8, respectively. For an input video of $77$ frames at $512\times512$ resolution, producing a latent tensor of size $16\times20\times64\times64$. The first latent frame, which is a starting anchor $I_\text{anc}^s$, serves as a clean visual condition, while an additional history latent $\{I_t^\text{hist}\}_{t=0}^{N_\text{hist}-1}$ and a goal anchor $I_\text{anc}^g$ latent provide contextual observations. The history latent corresponds to the earliest frame of the 4 frame history input. We initialize the DiT from pretrained weights and fine-tune the entire backbone, while keeping the VAE and text encoder frozen. The text encoder receives a fixed caption throughout training.

To represent camera motion, we construct dense Pl\"ucker raymaps from camera poses expressed relative to the first frame. Each ray is parameterized by its unit direction $\mathbf{d}$ and moment $\mathbf{m}=\mathbf{o}\times\mathbf{d}$, where $\mathbf{o}$ denotes the camera origin in the reference coordinate system. Ray directions are normalized to unit length, while moments are scaled by a fixed factor of 8 meters and clipped to $[-1,1]$. We construct raymaps at $256\times256$ resolution with correspondingly adjusted camera intrinsics. The direction and moment components are independently encoded as three-channel videos using the same frozen VAE as RGB observations. Their normalized latents are then concatenated into a 32-channel camera-ray representation of size $32\times20\times32\times32$. This allows camera geometry and visual observations to share a common latent encoding scheme while retaining separate modality representations.

Visual and camera-ray latents are tokenized using separate patch embeddings, producing $32\times32$ visual tokens and $16\times16$ camera-ray tokens per latent frame. We concatenate the history, video, goal, and camera-ray tokens into a single sequence, allowing both modalities to interact through the shared self-attention layers of the DiT without channel-wise fusion. To maintain spatial correspondence between modalities at different resolutions, we use shared 3D rotary positional embeddings (RoPE) with a spatial resolution ratio of $\rho=2$. Following Eq.~\ref{eq:rope_align}, a camera-ray token at spatial index $j$ is assigned coordinate $2j+0.5$ in the visual-token grid, corresponding to the center of its associated $2\times2$ visual-token region. Camera-ray tokens share temporal indices $0,\ldots,19$ with the video tokens, while the history and goal tokens use indices $-1$ and $21$, respectively. After the final transformer block, camera-ray features are processed through a separate output projection from 2,048 to 128 dimensions and spatially unpatchified to predict 32-channel camera-ray velocities for flow matching.

We introduce two auxiliary branches to encourage goal-directed and geometry-aware representations. The goal progress head operates on camera-ray features from the final transformer block. Features are spatially averaged at each latent timestep and passed through a two-layer MLP to predict the goal-relative direction and remaining distance. The direction is represented by a normalized two-dimensional vector, while distance is normalized by a fixed scale of 5 meters. For geometry-aware learning, the depth branch separates from the backbone after the 18th transformer block and comprises ten additional transformer blocks initialized from the corresponding final backbone blocks. We extract features from the branch input and after its third, seventh, and tenth blocks, and feed them into a DPT-based decoder with multi-scale feature fusion. The decoder predicts a $256\times256$ disparity map at each latent timestep. These branches provide complementary supervision for goal-relative spatial progress and scene geometry during training.

\subsection{Training Strategy and Objectives}
\label{app:impl:2}
We train our framework using two complementary modes, camera-conditioned generation and joint world-action generation, sampled with equal probability. In camera-conditioned mode, ground-truth camera-ray latents are provided as clean conditions, allowing the model to generate visual observations along specified camera trajectories. In joint prediction mode, both visual and camera-ray latents are corrupted at the same sampled noise level and jointly denoised by the shared transformer. Both modes use the initial observation, history, and goal image as visual conditions. To distinguish these configurations, we introduce a learned mode embedding added to the diffusion timestep embedding. The embedding represents the camera conditioning mode and whether the goal image has been appearance-augmented, resulting in four configurations. An additional null embedding is used with a dropout probability of 0.1.

We optimize the visual and camera-ray flow-matching objectives together with auxiliary supervision for goal-relative spatial reasoning and geometric consistency. The overall training objective is defined as
\begin{equation}
\begin{aligned}
\mathcal L_{\mathrm{total}}
={}&\mathcal L_{\mathrm{FM}}^v
+\mathcal L_{\mathrm{FM}}^a\\
&+\lambda_{\mathrm{depth}}\mathcal L_{\mathrm{depth}}
+\lambda_{\mathrm{goal}}\mathcal L_{\mathrm{goal}}
+\lambda_{\mathrm{vcons}}\mathcal L_{\mathrm{vcons}},
\end{aligned}
\end{equation}
where $\mathcal L_{\mathrm{FM}}^v$ and $\mathcal L_{\mathrm{FM}}^a$ denote the visual and camera-ray flow-matching losses, respectively, as defined in Eq.~\ref{eq:flow_matching_loss}. and the remaining terms correspond to auxiliary objectives. During camera-conditioned training, camera-ray latents serve as conditioning inputs, and $\mathcal L_{\mathrm{FM}}^a$ is disabled.

To encourage goal-directed camera motion, we supervise the spatial relationship between intermediate viewpoints and the destination through goal-relative direction and remaining distance, as defined in Sec.~\ref{sec:goal-aware} in the main paper. The targets are derived from ground-truth camera and goal poses, with direction represented as a unit vector in the egocentric frame and distance normalized by $s_g=5$ meters, following Eq.~\ref{eq:goal_dir_dist}. For the goal loss $\mathcal{L}_\text{goal}$ of Eq.~\ref{eq:goal_loss_final}, we use a Smooth L1 loss for distance and a cosine loss for direction, with the directional weight $\lambda_{\mathrm{dir}}=2$. The combined goal objective is weighted by $\lambda_{\mathrm{goal}}=0.05$. We exclude the initial timestep and frames associated with inter-frame displacements exceeding 5 meters to avoid supervision from discontinuous movements. To reduce reliance on appearance similarity, we additionally augment goal images by randomly replacing them with cross-weather counterparts while preserving the original goal pose and goal-relative targets. The mode embedding indicates whether this replacement has been applied, encouraging goal-relative spatial learning despite appearance variations. More details about goal augmentation is provided in Sec.~\ref{app:data:2}.

For geometry-aware learning demonstrated in Sec.~\ref{sec:depth_sup} in the main paper, we first supervise the auxiliary depth branch using a scale- and shift-invariant L1 loss on predicted disparity maps. We estimate a single affine alignment for each temporal window rather than aligning frames independently, maintaining a common disparity alignment across the sequence. Following the depth objective in Sec.~\ref{sec:depth_sup}, we additionally apply gradient matching at four spatial scales with $\lambda_{\mathrm{grad}}=0.5$ to encourage the preservation of local geometric structures and depth boundaries. The overall depth objective is weighted by $\lambda_{\mathrm{depth}}=0.1$. This supervision encourages scene-aware visual representations alongside joint world-action generation.

While depth supervision encourages the model to capture scene geometry, it does not directly regularize visual predictions across viewpoints. We therefore employ the geometry-guided residual consistency objective in Eq.~\ref{eq:vcons_loss}, using correspondences derived from ground-truth depth and camera poses. Specifically, we construct geometric warps between sampled frame pairs in the compressed visual latent space and use visibility masks to exclude invalid correspondences. Rather than directly matching warped visual latents, we compare their reconstruction residuals, as defined in Sec.~\ref{sec:depth_sup} in the main paper. We stop gradients through the warped source residual and normalize the loss by the number of valid correspondences. This formulation avoids penalizing differences between geometrically corresponding latent appearances, which may arise from view-dependent effects, non-equivariant VAE encoding, and resampling errors. The residual consistency objective therefore complements depth supervision by regularizing cross-view visual prediction errors. Ground-truth geometry is used only to construct training correspondences and is not required as an additional input during joint generation at inference.

\subsection{Inference Details}
\label{app:impl:3}
At inference, we use the joint prediction mode to generate intermediate visual observations and camera motion from sparse history, starting observation, and goal image, without a predefined camera trajectory. We initialize the visual and camera-ray latents with independent Gaussian noise and jointly update them using the flow velocities predicted by the shared DiT. Both modalities follow the same sampling schedule, while the input observations remain fixed as conditioning information throughout generation. We use the joint prediction mode embedding and retain the fixed text conditioning used during training.

After sampling, we decode the generated visual latents into RGB frames using the frozen Wan2.1 VAE~\citep{wan2025wan}. For camera motion, we separate the predicted camera-ray latents into direction and moment components, decode them with the same VAE, and invert the normalization applied during encoding. We then recover camera poses from the resulting Pl\"ucker raymaps, obtaining a sequence of relative rotations and translations with respect to the initial camera frame. This converts the generated spatial ray representations into explicit camera trajectories for visualization and evaluation, as illustrated in Fig.~\ref{fig:goal_aux} (b).

The auxiliary depth branch also predicts scene disparity from the generated representations. Together with the generated RGB observations and recovered camera trajectory, the predicted geometry enables reconstruction of the traversal in 3D. Fig.~\ref{fig:3d_lifting} in the main paper visualizes the resulting reconstructions from different viewpoints, illustrating how the generated observations and camera motion can be represented in a common 3D coordinate system.

\section{Evaluation Details}
\label{app:eval}

\subsection{Experimental Setup}
\label{app:eval:1}
\paragrapht{Datasets.}
We evaluate our framework on two complementary benchmarks to assess geometric coherence and generalization to real-world navigation. For controlled evaluation, we use CARLA~\citep{dosovitskiy2017carla}, which provides accurate camera poses and depth annotations across diverse traversal scenarios. Our held-out validation set contains 120 sequences spanning five towns and 11 weather conditions, with 40 sequences per difficulty level. Difficulty is determined by the net heading change, with easy, medium, and hard corresponding to $30^\circ$--$50^\circ$, $55^\circ$--$75^\circ$, and $80^\circ$--$100^\circ$, respectively. We exclude stationary, excessively oscillatory, and discontinuous trajectories. For real-world evaluation, we use LookOut~\citep{pan2025lookout}, which provides egocentric walking videos with natural camera movements and scene dynamics. Unlike scene-centric multi-view datasets~\citep{ling2024dl3dv, yeshwanth2023scannet++, zhou2018stereo}, LookOut captures navigation-oriented traversals in real environments, where viewpoint changes, occlusions, and moving objects introduce additional challenges for coherent world–action generation. Moreover, LookOut is entirely excluded from training, enabling evaluation of generalization to unseen real-world environments.

\paragrapht{Evaluation Protocol.}
For each evaluation sequence, our model receives four preceding history frames, a starting observation, and a goal image. The four history frames are encoded into a single history latent, while the starting observation is provided as a clean visual condition. We generate $77$ frames at $512\times512$ resolution and 16 fps, with the goal image taken from frames $t_0+78$. Baselines generate 79 frames and use the frame at $t_0+78$ as the goal, with model-specific conditioning detailed in Sec.~\ref{app:eval:4}. No method receives ground-truth intermediate camera poses as generation inputs.

\subsection{Video-Action Coherence Metric}
\label{app:eval:2}
We evaluate video-action coherence by comparing the camera trajectory predicted by the model with the trajectory estimated by Depth Anything 3 (DA3)~\citep{lin2025depth} from the model-generated RGB frames. This comparison assesses whether the predicted camera motion agrees with the viewpoint changes depicted in the generated video, without requiring the traversal to follow the ground-truth trajectory. We represent each planar camera pose as $\hat{\mathbf{q}}_{t}^{m}=(\hat{x}_{t}^{m},\hat{y}_{t}^{m},\hat{\psi}_{t}^{m})$, where $(\hat{x}_{t}^{m},\hat{y}_{t}^{m})$ denotes the planar position and $\hat{\psi}_{t}^{m}$ denotes the heading angle. Here, $t$ denotes the frame index, and $m\in\{\mathrm{act},\mathrm{vid}\}$ distinguishes action-derived and video-derived poses. The corresponding trajectory is defined as $\hat{\mathcal{T}}^{m}=\{\hat{\mathbf{q}}_{t}^{m}\}_{t=0}^{N-1}$, where $N$ is the number of evaluated frames.

To obtain $\hat{\mathcal{T}}^{\mathrm{act}}$, we recover camera poses from the generated Pl\"ucker raymaps and integrate their relative egocentric motions from the initial camera pose. To obtain $\hat{\mathcal{T}}^{\mathrm{vid}}$, we apply DA3 to the generated RGB frames without providing the predicted camera trajectory. We convert both trajectories into planar positions and headings and align them to account for differences in coordinate frames and the scale ambiguity of monocular camera estimation.

We quantify their agreement using absolute rotation error (RotErr), translation error (TransErr), camera motion consistency (CamMC), and absolute trajectory error normalized by path length (ATE/Len). These metrics measure complementary aspects of rotational and translational agreement between the two trajectories. Lower values indicate stronger consistency between the predicted camera motion and the viewpoint changes inferred from the generated video.

\paragrapht{Validation against Simulator Poses.}
\begin{figure*}[t]       
    \centering    
    \includegraphics[width=\textwidth]{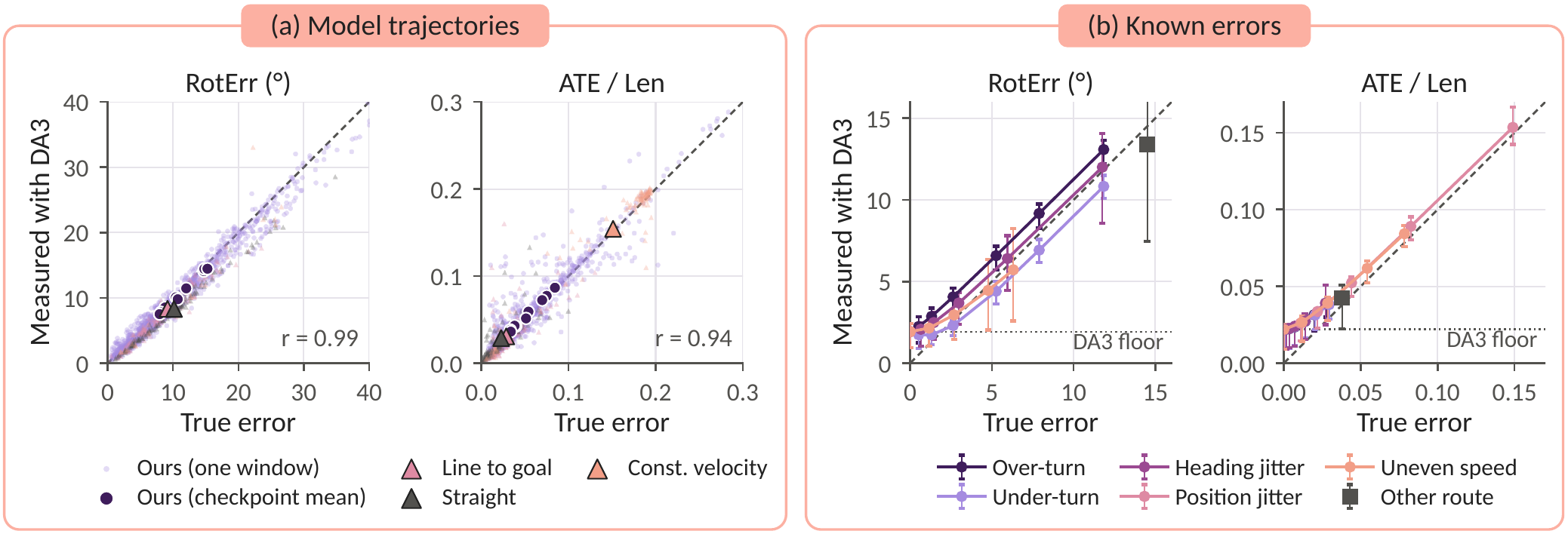}
    \vspace{-10pt}
\caption{
\textbf{Validation of DA3~\citep{lin2025depth}-based trajectory error measurements.} Both panels compare trajectory errors measured against simulator poses (horizontal axis) and DA3 poses recovered from the same video (vertical axis). (a) \ours predictions for individual windows (light circles), checkpoint means (dark circles), and heuristic trajectories (triangles). (b) Controlled trajectory errors. Markers show means over 120 windows, and bars span the 25th to 75th percentiles. Dashed diagonals indicate exact agreement. Dotted horizontal lines mark the mean DA3-based error at zero perturbation.}
    \vspace{-10pt}
    \label{supp:fig:da3_validation}   
\end{figure*}

Our video–action coherence metric compares a predicted camera trajectory with motion recovered from video by DA3. Since the true camera motion in a generated video is unknown, we validate this measurement on CARLA videos with known camera poses. For each candidate trajectory, Fig.~\ref{supp:fig:da3_validation} plots the error measured against simulator poses on the horizontal axis and the error measured against DA3 poses recovered from the same video on the vertical axis. Points on the diagonal indicate exact agreement between the two measurements.

\paragrapht{Agreement on Predicted Trajectories.} 
Fig.~\ref{supp:fig:da3_validation} (a) examines how closely trajectory errors measured using DA3 agree with those measured using simulator poses. We evaluate predictions from nine models and trajectories constructed using three motion heuristics on the same 120 CARLA windows. For the model predictions, the two measurements agree across individual windows, with $r=0.99$ for RotErr and $r=0.94$ for ATE/Len, and preserve the ordering of the nine checkpoints by mean error. The heuristics introduce motion patterns independently of \ours by interpolating between ground-truth endpoints, moving straight along the initial heading, or maintaining the velocity estimated from the first four frames. The two measurements also remain strongly correlated across these heuristic trajectories, with $r=0.998$ for RotErr and $r=0.972$ for ATE/Len.

\paragrapht{Sensitivity to Controlled Trajectory Errors.} 
Fig.~\ref{supp:fig:da3_validation} (b) examines whether the coherence metric detects a growing mismatch between a camera trajectory and the motion depicted in a fixed video. For each synthetic video, we start from its ground-truth trajectory and progressively vary a single aspect of motion, such as the amount of turning, the magnitude of heading or position jitter, or the variation in speed. Holding the video fixed allows us to isolate how the measured error responds to each type of mismatch. Within each perturbation type, DA3-based errors generally increase with the discrepancies measured against simulator poses. The zero-perturbation condition provides a reference for interpreting small errors by showing how much discrepancy pose recovery alone introduces when the trajectory and video agree exactly.

Based on the results in Fig.~\ref{supp:fig:da3_validation} (a) and (b), we use trajectories recovered by DA3 from generated videos as the reference for evaluating video–action coherence.

\subsection{Evaluation Metric Details}
\label{app:eval:3}

\paragrapht{Video Quality.}
We evaluate the perceptual quality and temporal realism of generated videos using Fr'echet Video Distance (FVD)~\citep{unterthiner2018towards}, reporting FVD$_{16}$ using 16 frames uniformly sampled from each video and FVD$_{\mathrm{all}}$ using full-length sequences. Both metrics measure distributional similarity between generated and ground-truth videos, with lower scores indicating better video quality.

\paragrapht{Goal Success Rate.}
We evaluate goal-reaching performance using camera trajectories estimated from generated videos by DA3. The estimated trajectories are aligned to ground-truth camera poses before evaluating the terminal position and heading. A traversal is considered successful if its final positional error, normalized by the ground-truth path length, is below $0.1$ and its heading error is below $10^\circ$. The target pose corresponds to the final evaluated frame, while the reference path length is computed from 20 uniformly sampled ground-truth poses. We report the proportion of successful traversals as Goal Success Rate (Goal SR).

\paragrapht{Camera Trajectory Evaluation.}
We evaluate camera trajectories from three complementary perspectives. \textit{Action Faithfulness} compares the model-predicted camera trajectory against ground truth, measuring the accuracy of generated actions. \textit{Video Motion Accuracy} compares the trajectory estimated by Depth Anything 3~\citep{lin2025depth} from generated RGB frames against ground truth, assessing whether the generated video depicts the intended camera motion. \textit{Video-Action Coherence} instead compares these two predicted trajectories directly, measuring their mutual agreement without requiring either to follow the ground-truth path, as detailed in Sec.~\ref{app:eval:2}. Across these comparisons, we use absolute translation error (TransErr), camera motion consistency (CamMC), and absolute trajectory error normalized by path length (ATE/Len). TransErr measures mean positional discrepancy, CamMC measures the average difference between corresponding camera pose matrices, and ATE/Len normalizes the root-mean-square positional error by the reference trajectory length. We additionally report absolute rotation error (RotErr) for Video-Action Coherence to quantify orientation agreement. Lower values indicate better trajectory agreement.

\paragrapht{3D Consistency.}
We evaluate cross-view geometric consistency using MEt3R~\citep{asim2025met3r}, which measures whether generated observations preserve consistent scene structure across viewpoints. We compute MEt3R between consecutive generated frames with a temporal stride of one, yielding 76 frame pairs for each 77-frame sequence. Following the standard configuration, frames are resized to $256\times256$, and the metric uses MASt3R~\citep{leroy2024grounding}-based geometry and DINO~\citep{caron2021emerging} features with FeatUp~\citep{fu2024featup}. Scores are averaged across frame pairs and evaluation sequences. We additionally report PSNR, SSIM~\citep{wang2004image}, and LPIPS~\citep{zhang2018unreasonable} as complementary reference-based measures of visual fidelity along the generated traversal. Each generated frame is compared with its temporally corresponding ground-truth observation, and scores are averaged over frames and sequences. Unlike MEt3R, these metrics assess correspondence to reference appearances rather than directly measuring cross-view geometric consistency.

\paragrapht{Depth Estimation.}
We evaluate the auxiliary depth predictions against DA3-estimated depth. To account for scale and shift ambiguity, we apply a single affine alignment to the predicted disparity over each temporal window. We report absolute relative error (AbsRel)~\citep{eigen2014depth} and threshold accuracies $\delta_{1}$ and $\delta_{1.5}$, corresponding to depth-ratio thresholds of $1.25$ and $1.5$, respectively. Lower AbsRel and higher threshold accuracies indicate better agreement with the reference depth.

\subsection{Baseline Implementation Details}
\label{app:eval:4}

\paragrapht{Common Evaluation Protocol.}
We evaluate all baselines~\citep{wan2025wan,jiang2025vace,wang2026vggt,zhou2025stable,chen2026vggt,bar2025navigation, chen2025deepverse,team2026advancing,bagchi2026walk,aetherteam2025aethergeometricawareunifiedworld} on 79-frame traversal windows at 16 fps, using the first observation and goal image as the primary conditioning inputs. For methods requiring additional history, the preceding three observations are provided only to the NoMaD~\citep{sridhar2024nomad} planner. No baseline is given intermediate ground-truth camera trajectories, actions, or depth maps. We use publicly released checkpoints and follow their native inference configurations, adapting the conditioning inputs and output lengths to our benchmark. Models generating 80 or 81 frames are resampled to 79 frames using nearest-frame indexing, while models operating at a lower temporal rate are aligned to the evaluation timeline by holding their generated frames. For methods requiring non-square inputs, we apply the corresponding crop to the ground-truth frames when computing image-based metrics.

\paragrapht{Video-Only Generation.}
We evaluate three first-and-last-frame-conditioned video generation models, Wan2.1-FLF2V~\citep{wan2025wan}, Wan2.1-VACE~\citep{jiang2025vace}, and Wan2.2-Fun-InP~\citep{wan2025wan}. All three models generate 81 frames at $512\times512$ resolution using 50 denoising steps. For Wan2.1-FLF2V, we provide the initial and goal observations through the model's first- and last-frame conditioning interface, using classifier-free guidance (CFG) of 5.5 and a flow shift of 16.0. For Wan2.1-VACE, we adopt its frame-extension formulation, placing the initial and goal frames at the two endpoints of a control video while masking the intermediate frames for generation. We use CFG 5.0, a sigma shift of 5.0, and a VACE conditioning scale of 1.0. For Wan2.2-Fun-InP, we provide the two observations as the input and end images, respectively, and use its high-noise and low-noise diffusion experts with CFG 5.0 and a sigma shift of 5.0. All three methods use the same domain-specific text prompts and generate RGB videos without predicting camera trajectories.

\paragrapht{Pose-then-Generate.}
We evaluate VGGT-$\Omega$~\citep{wang2026vggt} combined with VGGT-Diff~\citep{chen2026vggt} and Stable Virtual Camera (SEVA)~\citep{zhou2025stable}. Since these generators require target camera trajectories rather than goal images alone, we first estimate the relative poses of the initial and goal observations using the released VGGT-$\Omega$ 1B model. We then construct a trajectory by linearly interpolating camera positions and applying spherical linear interpolation (SLERP) to camera rotations. This procedure uses only the estimated endpoint poses, without accessing intermediate ground-truth trajectories. Both generators internally normalize camera translations, making video generation independent of the arbitrary scale of the VGGT-$\Omega$ pose estimates.

For VGGT-Diff, we use the released trajectory-generation checkpoint at $832\times480$ resolution. As the model expects six source views, we repeat the initial and goal images three times each and provide 80 interpolated target poses. We generate all frames jointly using 50 sampling steps without additional CFG and resample the output to 79 frames. For SEVA, we use the image-to-trajectory-video mode, providing the two endpoint images and 79 interpolated target poses at $832\times512$ resolution. We follow its two-pass generation procedure, first producing intermediate anchor views and then filling the remaining frames, using 50 sampling steps per forward pass and CFG scales of 3.0 and 2.0, respectively.

\paragrapht{Plan-then-Generate.}
We evaluate four action- or camera-conditioned generators using a shared goal-conditioned trajectory predicted by NoMaD~\citep{sridhar2024nomad}. Since these generators do not directly accept a goal image, NoMaD provides the intermediate motion plan, which is subsequently converted into each generator's action representation. Specifically, NoMaD receives four consecutive observation frames and the goal image, resized to $96\times96$, and predicts eight two-dimensional waypoints. We draw eight candidate trajectories and select the first sample. The predicted relative displacements are accumulated into a waypoint path, which is resampled at approximately constant speed. Camera headings are obtained from the path tangent. The resulting trajectory is shared across all four generators, ensuring that their motion conditioning originates from the same goal-conditioned plan.

For NWM~\citep{bar2025navigation}, we use the Ego4D-trained CDiT-XL checkpoint with EMA weights. The planned trajectory is converted into 20 relative 3-DoF actions comprising forward displacement, lateral displacement, and yaw change. Starting from four repeated copies of the initial observation, NWM generates frames autoregressively at $224\times224$ resolution. For DeepVerse~\citep{chen2025deepverse}, we discretize the same trajectory into ten action tokens, each encoding translation direction and steering over an eight-frame interval. We use its discrete-action inference mode at $512\times384$ resolution with five sampling steps and retain the first 79 frames of the generated sequence. For EgoWM~\citep{bagchi2026walk}, we convert the planned trajectory into 20 relative 3-DoF actions and generate frames autoregressively using three eight-frame chunks. We use the released SVD-xt navigation checkpoint at $512\times512$ resolution with 25 sampling steps and CFG 2.0. The 21 native frames produced by NWM and EgoWM are aligned to the 79-frame evaluation window using nearest-frame holding.

For LingBot-World~\citep{team2026advancing}, we use the camera-conditioned base model and convert the NoMaD trajectory into 81 camera poses with corresponding intrinsics. We generate the entire sequence in a single pass at $832\times480$ resolution, guidance scale 5.0, and shift 3.0, followed by resampling to 79 frames. Unlike NWM, DeepVerse, and EgoWM, which receive discrete or low-dimensional motion actions, LingBot-World is conditioned on an explicit camera trajectory. For all four plan-then-generate baselines, the reported action trajectory is the shared NoMaD-derived plan rather than a trajectory recovered from the generated video. Consequently, their action-faithfulness metrics are effectively identical,
differing only through each model's resampling of the shared plan onto its own frame grid, while their video-motion accuracy and video-action coherence differ.

\paragrapht{Joint World-Action Generation.}
We compare against Aether~\citep{aetherteam2025aethergeometricawareunifiedworld} in its goal-conditioned planning mode, which jointly predicts RGB frames, disparity, and camera ray maps. We use the released CogVideoX-5B~\citep{yang2025cogvideox}-based model at its native $480\times720$ resolution, with 50 sampling steps, guidance scale 3.0, and dynamic CFG. Since Aether generates 41 frames per inference call, we use two consecutive chunks spanning frames 1-41 and 41-79 of the evaluation window. The first chunk is conditioned on the initial observation and the ground-truth boundary frame as an intermediate sub-goal. The second chunk uses the final generated frame of the first
chunk and the original goal image. This intermediate sub-goal is required by Aether's fixed output length and constitutes an exception to the common two-endpoint conditioning protocol. We resample each chunk to its corresponding temporal span using nearest-frame indexing and remove the duplicated boundary frame to obtain 79 frames. For each chunk, we recover the action trajectory from the camera raymaps that Aether jointly generates with the RGB frames in goal-conditioned visual planning mode. We align the two chunk trajectories and combine them into a single trajectory for evaluation. To measure video–action coherence, we compare this trajectory with camera motion independently estimated by DA3 from the generated RGB sequence. For depth evaluation, we use the disparity that Aether generates jointly with the RGB frames in goal-conditioned visual planning mode, so that its predicted geometry and camera trajectory come from the same forward pass.

% After generation, we apply Aether's four-step reconstruction procedure to estimate disparity and camera ray maps from the generated RGB frames. We recover camera poses from the predicted ray maps, align consecutive chunks, and combine their outputs into a 79-frame traversal.
\section{Dataset Construction}
\label{app:data}

\subsection{Traversal Dataset Collection}
\label{app:data:1}
\begin{figure*}[t]       
    \centering    
    \includegraphics[width=\textwidth]{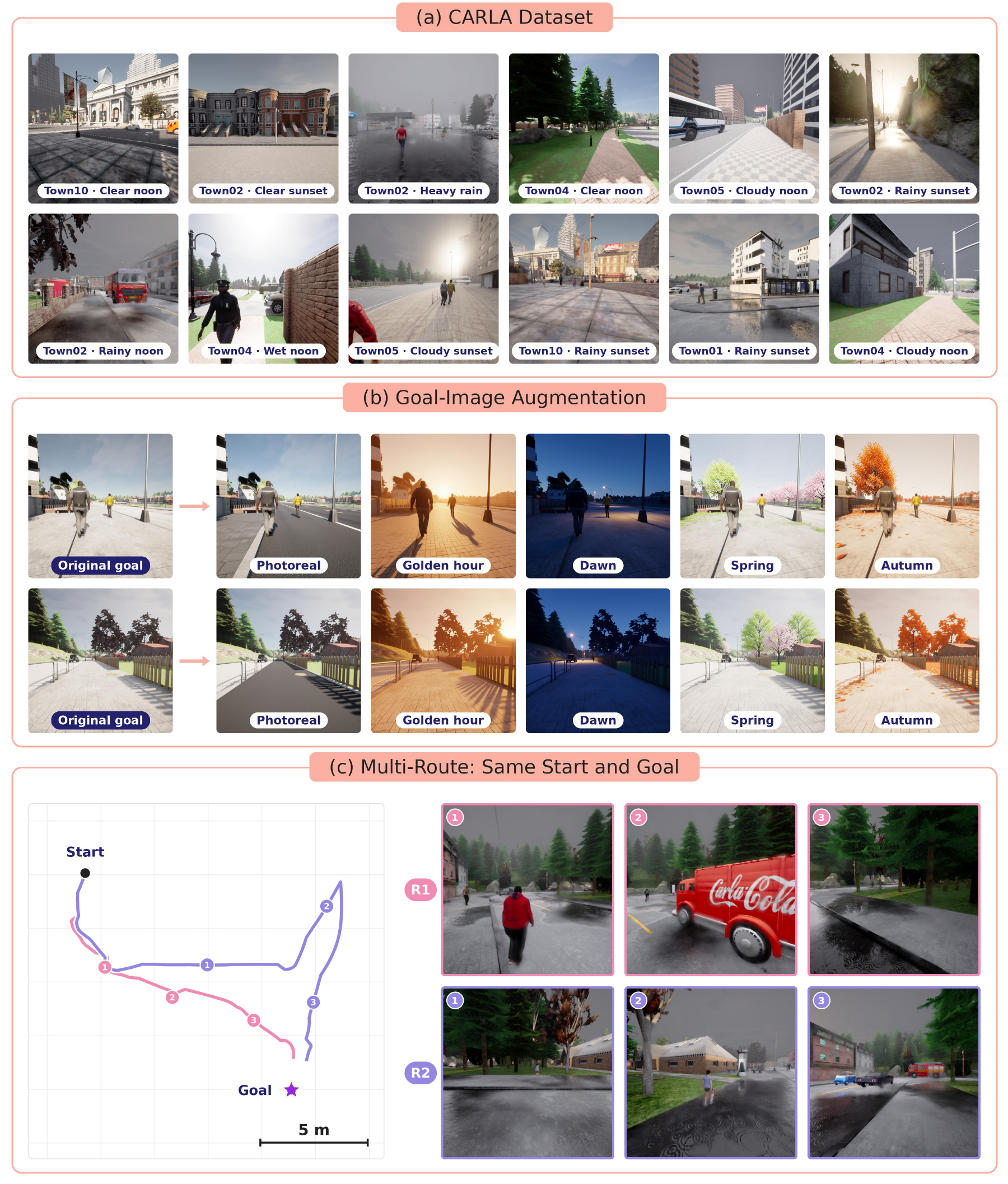}
    \vspace{-10pt}
\caption{
\textbf{Overview of dataset construction and augmentation.} (a) Examples of synthetic egocentric observations collected in CARLA across diverse environments and weather conditions. (b) Goal-image appearance augmentation, showing appearance-edited variants of the same goal while preserving its location and viewpoint. (c) Multi-route examples illustrating two distinct trajectories connecting the same start and goal, together with sampled observations along each route. These designs provide controlled geometric supervision, diverse goal appearances, and multiple plausible traversals for goal-conditioned world–action generation. (Best viewed when zoomed in.)
}
    \vspace{-10pt}
    \label{supp:fig:dataset_examples}   
\end{figure*}

\paragrapht{Synthetic Data Construction.}
Learning geometrically coherent world–action generation requires accurately aligned RGB observations, depth maps, and camera poses, as errors in geometric annotations can introduce noise into the cross-view correspondences used for spatial grounding. Although existing real-world egocentric datasets capture diverse natural movements, they present several challenges for this purpose. Some contain substantial head movements that are difficult to disentangle from body locomotion~\citep{pan2025lookout,yehia2026egotraj}, while others rely on estimated depth~\citep{yehia2026egotraj,waghmare2025sanpo} or SLAM-based camera poses~\citep{wang2026learning}, potentially introducing uncertainty into geometric supervision. Moreover, exploration-oriented recordings may include irregular movements that do not consistently reflect goal-directed traversal~\citep{shah2021rapid}. These limitations make it challenging to obtain both reliable geometric correspondences and controlled traversal behaviors within a unified dataset. We therefore construct a CARLA-based dataset that provides precise geometric annotations while allowing explicit control over goal-directed camera motion.

We simulate pedestrian agents navigating toward image-specified goals across five towns and twelve weather conditions, as illustrated in Fig.~\ref{supp:fig:dataset_examples} (a). To retain natural egocentric motion while ensuring accurate supervision, we model head and body movements separately, incorporating purposeful gaze behaviors such as looking both ways at crossings. We also emphasize turning trajectories to capture substantial viewpoint changes and newly visible scene regions. Each sequence provides synchronized RGB, metric depth, camera and body poses, and goal-relative annotations. This allows us to retain diverse camera movements while maintaining accurate visual and geometric correspondences for spatial grounding.

The resulting dataset comprises approximately 17.1K trajectories and 4.78M frames across three complementary subsets. \textit{Goal navigation} provides goal-directed traversals with diverse turning behaviors. To expose the model to appearance variations without changing the underlying geometry, \textit{appearance variation} renders identical trajectories under different weather conditions while preserving camera motion. We further augment goal images using pose-matched cross-weather observations and appearance-edited variants, as illustrated in Fig.~\ref{supp:fig:dataset_examples} (b), to encourage goal-directed predictions that are robust to appearance changes. Further details are provided in Appendix~\ref{app:data:2}. Finally, \textit{multi-route} provides different valid trajectories between the same start–goal pair, as shown in Fig.~\ref{supp:fig:dataset_examples} (c), allowing the model to learn multiple plausible ways of reaching a given goal. These subsets provide controlled variations in camera motion and visual appearance while preserving the geometric supervision required for coherent world–action generation.

\paragrapht{Real-World Training Data.}
While synthetic data provides accurate geometric supervision, relying exclusively on simulated environments may limit generalization to real-world appearances and scene structures. We therefore supplement training with selected real-world sequences from DL3DV-10K~\citep{ling2024dl3dv} to reduce dependence on synthetic visual distributions. Since many DL3DV sequences involve orbit-like camera movements intended for multi-view scene capture, which differ from progressive goal-directed traversal, we filter for sequences exhibiting traversal-like motion. This allows us to incorporate real-world visual diversity while retaining CARLA as the primary source of controlled geometric supervision.

\subsection{Goal Appearance Augmentation}
\label{app:data:2}
The same spatial goal may appear substantially different across observations captured under varying illumination, weather, or seasonal conditions. Such appearance variations can make goal-directed traversal challenging when the starting observation and goal image are captured under different environmental conditions. To encourage the model to reason about their spatial relationship rather than relying primarily on appearance similarity, we augment goal images while preserving the corresponding goal poses. We employ two complementary strategies based on cross-weather rendering and generative image editing.

\paragrapht{Cross-Weather Goal Augmentation.}
We render CARLA~\citep{dosovitskiy2017carla} traversals under ten weather presets, combining five weather conditions with noon and sunset settings. To obtain different appearances of the same traversal, we use weather-independent random seeds for route generation and synchronize simulator randomness across weather conditions. For each start-goal pair, we render four routes under a reference weather condition and additionally render one route under two alternative conditions. We retain cross-weather variants only when their camera poses and frame indices match exactly, ensuring that the same goal location is observed under different appearances. We further filter variants based on appearance differences and image brightness, obtaining 587 sequences with one or two valid cross-weather counterparts.

\begin{table*}[t]
\centering
\caption{\textbf{Editing prompts for goal appearance augmentation.}
Each prompt consists of a variant-specific instruction followed by
a shared geometry-preserving suffix. Golden hour, dawn, and photoreal
use the standard suffix, while spring and autumn use the seasonal suffix.
All prompts are reproduced verbatim from our implementation.}
\label{supp:tab:goal_appearance_prompts}

\footnotesize
\setlength{\tabcolsep}{5pt}
\renewcommand{\arraystretch}{1.15}

\begin{tabular}{@{}p{0.17\textwidth}p{0.78\textwidth}@{}}
\toprule
\textbf{Variant} & \textbf{Editing Prompt} \\
\midrule

Golden hour &
Relight this scene as golden hour: a low warm sun raking in
from one side, long soft shadows cast by the objects already
present, amber highlights on every surface facing the sun,
a warm hazy sky near the horizon. \\

\addlinespace[3pt]
Dawn &
Relight this scene as the blue hour just before sunrise:
a deep even blue sky with no sun disc anywhere, everything
lit by soft cold skylight, the street lamps already present
still switched on with warm pools beneath them, weak diffuse
shadows, visible low-light sensor noise. \\

\addlinespace[3pt]
Photoreal &
Re-render this exact scene with photorealistic materials and
lighting: asphalt, concrete, paint and glass that read as
real surfaces rather than clean flat shading, natural sky
and sunlight, soft bounced light and proper contact shadows
where surfaces meet, and the faint grain and shallow depth
of field of a real camera. Keep every surface in the condition
it is already in: do not crack, stain, age or repaint anything,
and do not repaint any kerb or road marking. \\

\addlinespace[3pt]
Spring &
Reskin this scene as early spring: the trees and shrubs
already present in fresh pale-green new leaf with some blossom,
the grass bright and new, soft bright overcast light,
a cool clean atmosphere. \\

\addlinespace[3pt]
Autumn &
Reskin this scene as late autumn: the leaves on the trees
and shrubs already present turned orange, red and yellow
and thinning out, with a thin scatter of fallen leaves
lying flat on the grass and in the gutters, low warm light
and a pale washed-out sky. \\

\midrule
\multicolumn{2}{@{}l}{\textit{Shared prompt suffixes}} \\
\addlinespace[3pt]

Standard &
Keep the scene itself unchanged: the same camera viewpoint,
the same road and pavement layout, and the same buildings,
walls, fences, poles, street lamps, signs, road markings
and vegetation, all exactly where they already are.
Do not add, remove or move any of them, and do not place
anything new on the road or the pavement. Change only
surface appearance, materials, lighting and weather. \\

\addlinespace[3pt]
Seasonal &
Keep the scene itself unchanged: the same camera viewpoint,
the same road and pavement layout, and the same buildings,
walls, fences, poles, street lamps, signs and road markings,
all exactly where they already are. Every tree, shrub and
hedge that is already there also stays exactly where it is,
at the same size and the same number: do not plant new
ones and do not remove any. Only the colour and the density
of their leaves may change with the season. Add no new
object anywhere in the frame, and put nothing new on the
road or the pavement. \\

\bottomrule
\end{tabular}
\end{table*}

\paragrapht{Editing-based Goal Augmentation.}
To introduce appearance variations beyond predefined simulator conditions, we employ Qwen-Image-Edit-2509~\citep{wu2025qwen} with a four-step Lightning LoRA for prompt-guided goal image editing. We design five transformations covering different times of day (golden hour and dawn), photorealistic rendering, and seasonal changes (spring and autumn). We select time-of-day and seasonal variations because they can substantially alter the appearance of the same location while largely preserving its spatial layout. Specifically, time-of-day changes affect scene-wide illumination and shadows, while seasonal changes modify the color and density of vegetation. Photorealistic rendering further diversifies surface appearance beyond simulator-specific visual characteristics. Rather than requesting unrestricted scene transformation, we explicitly instruct the model to preserve the original viewpoint, road layout, and existing static objects while modifying their appearance. This is important because unconstrained editing may introduce new objects or alter traversable regions, invalidating the original goal pose and spatial supervision. For seasonal changes, we additionally restrict modifications to the foliage of existing vegetation to prevent changes in scene structure. We filter edited images using segmentation-guided geometric checks, appearance diversity, and visibility criteria, retaining 17,973 goal variants across 2,363 sequences. The complete editing prompts and geometry-preserving constraints are provided in Tab.~\ref{supp:tab:goal_appearance_prompts}.

\paragrapht{Training Augmentation.}
During training, we randomly replace goal images with their corresponding appearance variants while preserving the original goal poses and goal-relative supervision. A conditioning-mode embedding indicates whether the goal appearance has been modified. By associating different visual appearances with the same spatial target, these augmentations encourage goal-directed motion generation to remain robust to appearance variations.

\subsection{Dataset Statistics}
\label{app:data:3}
\begin{figure*}[t]       
    \centering    
    \includegraphics[width=\textwidth]{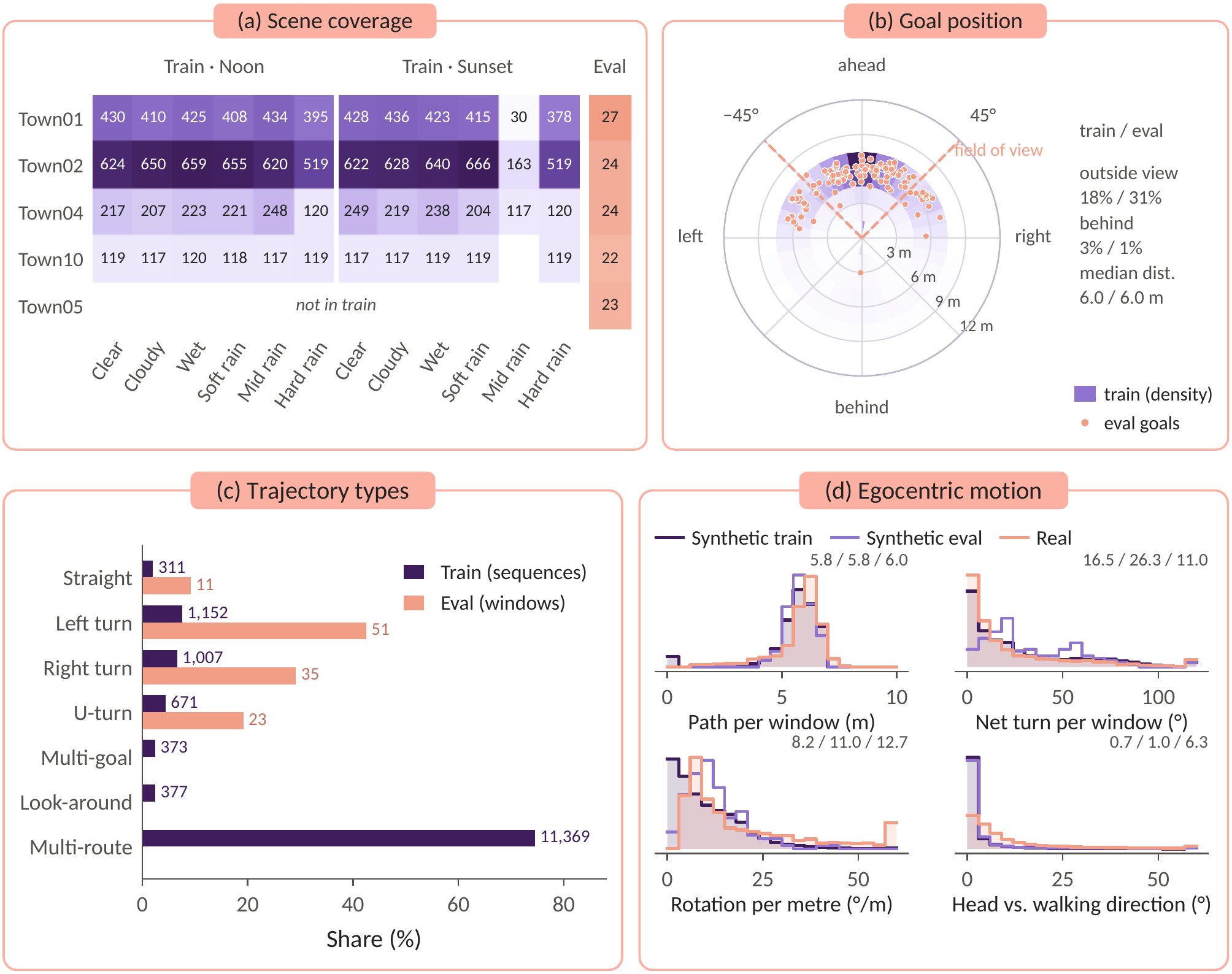}
    \vspace{-10pt}
\caption{
\textbf{Statistics of our egocentric traversal dataset.} (a) Scene coverage across CARLA~\citep{dosovitskiy2017carla} towns, weather conditions, and times of day, with Town05 held out from training. (b) Goal positions relative to the initial camera viewpoint. (c) Distribution of trajectory types in training and evaluation. (d) Comparison of traversal distance, turning magnitude, and egocentric camera motion across synthetic and real-world data.
}
    \vspace{-10pt}
    \label{supp:fig:dataset_statistics}   
\end{figure*}

Fig.~\ref{supp:fig:dataset_statistics} provides a detailed analysis of our dataset, examining scene diversity, goal configurations, and camera motion characteristics. Fig.~\ref{supp:fig:dataset_statistics} (a) illustrates the coverage of different towns, weather conditions, and times of day, with Town05 held out from training to evaluate generalization to unseen environments. Fig.~\ref{supp:fig:dataset_statistics} (b) shows that goal locations span diverse directions and distances, including targets outside the initial field of view. Such cases require the model to infer intermediate camera movements rather than simply moving toward a visible target. Fig.~\ref{supp:fig:dataset_statistics} (c) further highlights the diversity of traversal patterns, with the evaluation benchmark emphasizing turns that expose previously unseen scene regions. Finally, Fig.~\ref{supp:fig:dataset_statistics} (d) compares egocentric motion characteristics across synthetic training, synthetic evaluation, and real-world sequences. While traversal distances are comparable, the synthetic sequences exhibit smaller deviations between head orientation and walking direction, reflecting our controlled motion design. These statistics illustrate how our dataset combines diverse goal-directed traversals and challenging viewpoint changes with controlled camera motion, enabling reliable geometric supervision for world–action generation.
\section{Additional Results}
\label{app:results}

\subsection{Additional Qualitative Comparisons}
\label{app:results:1}
\begin{figure*}[t]       
    \centering    
    \includegraphics[width=\textwidth]{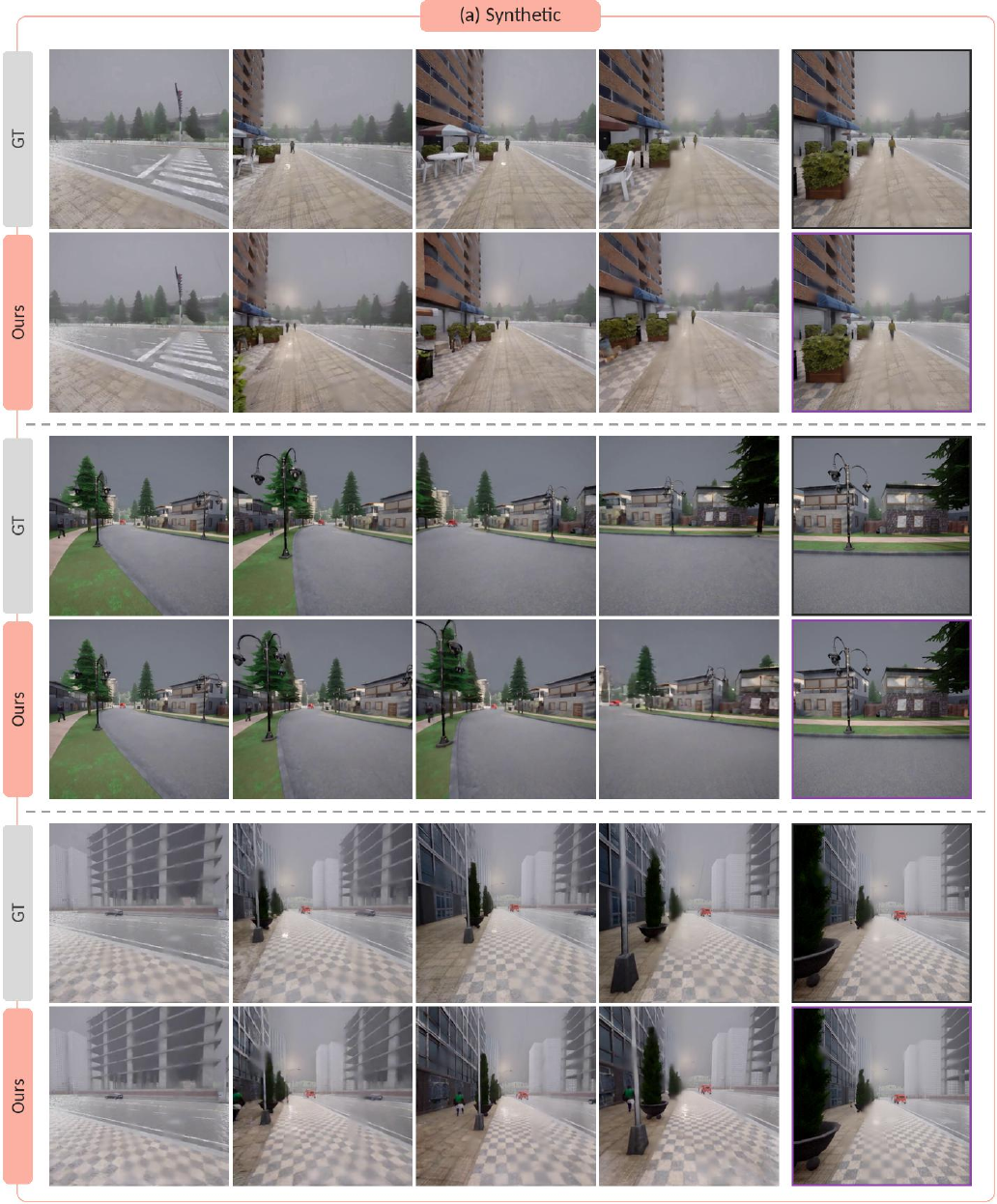}
    \vspace{-10pt}
\caption{
\textbf{Additional qualitative comparisons on synthetic traversals.} Ground-truth (GT) and generated (\ours) observations across diverse CARLA environments and camera movements. The rightmost frames (purple borders) indicate the goal viewpoints. (Best viewed when zoomed in.)
}
    \vspace{-10pt}
    \label{supp:fig:additional_qual_synthetic}   
\end{figure*}

\begin{figure*}[t]       
    \centering    
    \includegraphics[width=\textwidth]{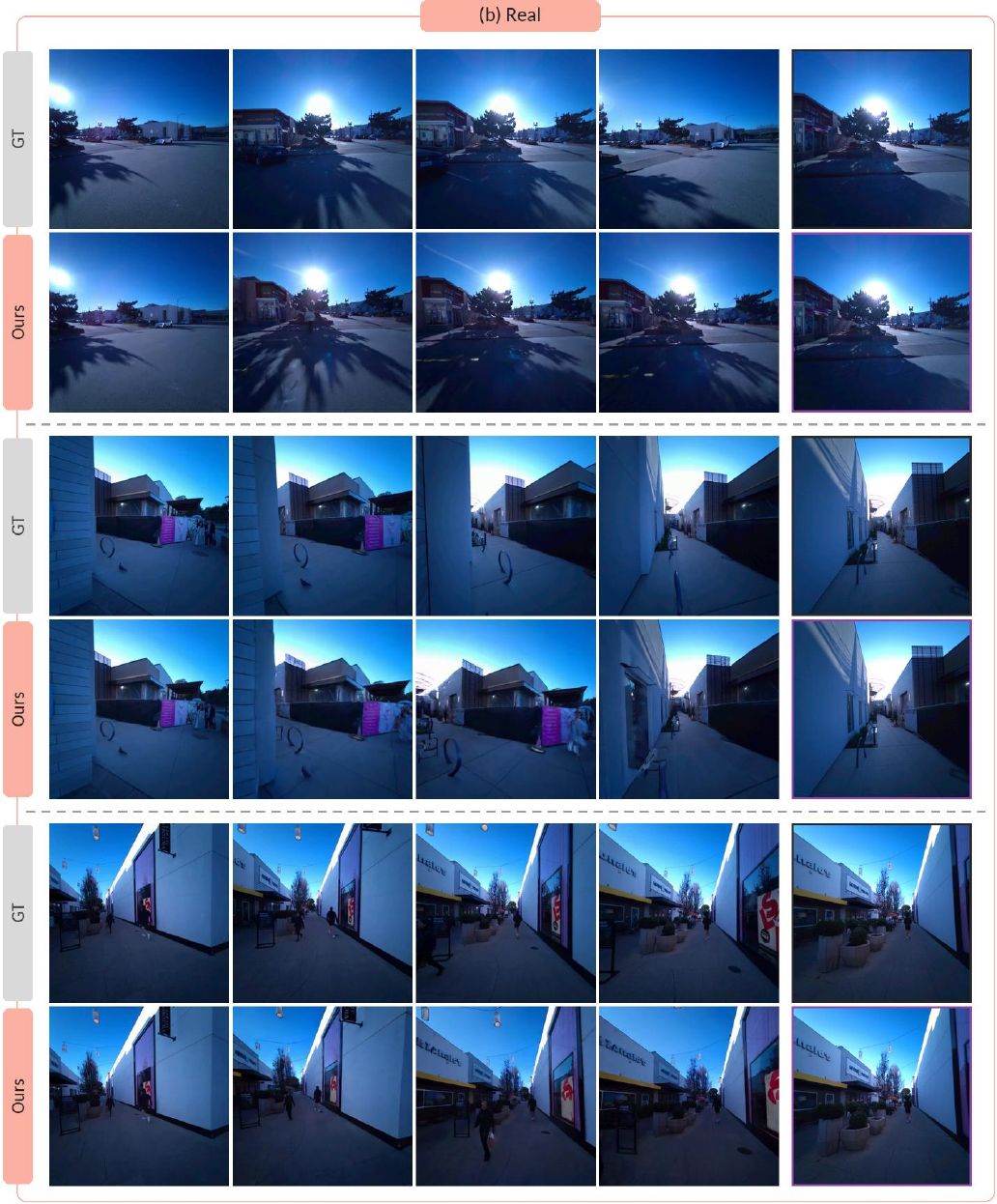}
    \vspace{-10pt}
\caption{
\textbf{Additional qualitative comparisons on unseen real-world traversals.} Ground-truth (GT) and generated (\ours) observations on LookOut~\citep{pan2025lookout}. The rightmost frames (purple borders) indicate the goal viewpoints. (Best viewed when zoomed in.)
}
    \vspace{-10pt}
    \label{supp:fig:additional_qual_real}   
\end{figure*}

To complement the quantitative results in the main paper, we provide additional qualitative comparisons across synthetic and unseen real-world environments. Fig.~\ref{supp:fig:additional_qual_synthetic} presents generated traversals in diverse CARLA scenes, including forward movements and turns that reveal previously unseen regions. Across different environments and weather conditions, \ours follows the overall viewpoint progression of the ground-truth sequences while preserving recognizable scene structures. These examples illustrate its ability to generate plausible intermediate observations under substantial changes in camera viewpoint.

We further examine whether these capabilities extend to unseen real-world environments using LookOut~\citep{pan2025lookout}. As shown in Fig.~\ref{supp:fig:additional_qual_real}, the generated traversals capture the overall spatial progression across outdoor scenes with varying illumination and scene layouts. Despite differences in local appearance from the ground truth, \ours maintains recognizable environmental structures and produces plausible viewpoint transitions. These additional examples provide qualitative evidence of traversal generation beyond the controlled synthetic environments used for geometric supervision.

\subsection{Additional Quantitative Comparisons}
\label{app:results:2}

\begin{table}[t]
\centering
\caption{\textbf{Additional trajectory and goal-reaching evaluation.}
Action ATE and Video ATE measure Action Faithfulness and Video Motion
Accuracy, respectively, by comparing the action trajectory and the
trajectory recovered by DA3 from the generated video against the
ground-truth trajectory. Results before and after the slash correspond to synthetic and unseen real-world benchmarks, respectively. $^{*}$ denotes Action ATE computed from a shared input trajectory.
The two pose-then-generate methods use the same trajectory interpolated between VGGT-$\Omega$~\citep{wang2026vggt} endpoint poses, and the four plan-then-generate methods use the same NoMaD~\citep{sridhar2024nomad} plan.
Action ATE is therefore identical within each group.}
\label{supp:tab:additional_metrics}
\vspace{-2mm}
\resizebox{\columnwidth}{!}{%
\begin{tabular}{lccc}
\toprule
Method
& Action ATE$\downarrow$
& Video ATE$\downarrow$
& Video Goal Pos.$\downarrow$ \\
\midrule
\rowcolor{gray!15}
\multicolumn{4}{l}{\textit{Video only}} \\
Wan2.1-FLF2V-14B
& -- & 0.679 / 0.328 & 0.255 / 0.183 \\
Wan2.1-VACE-14B
& -- & 0.651 / 0.351 & 0.460 / 0.247 \\
Wan2.2-Fun-A14B-InP
& -- & 0.459 / 0.289 & 0.235 / 0.187 \\
\midrule
\rowcolor{gray!15}
\multicolumn{4}{l}{\textit{Pose-then-generate}} \\
VGGT-$\Omega$ + SEVA
& 0.491$^{*}$ / 0.258$^{*}$
& 0.505 / \underline{0.252}
& 0.105 / \underline{0.122} \\
VGGT-$\Omega$ + VGGT-Diff
& 0.491$^{*}$ / {0.258}$^{*}$
& 0.513 / 0.256
& \textbf{0.061 / 0.121} \\
\midrule
\rowcolor{gray!15}
\multicolumn{4}{l}{\textit{Plan-then-generate}} \\
NWM
& 0.472$^{*}$ / 0.372$^{*}$
& 1.641 / 1.062
& 0.601 / 0.554 \\
DeepVerse
& {0.472}$^{*}$ / 0.372$^{*}$
& \underline{0.395} / 0.336
& 0.389 / 0.234 \\
LingBot-World
& 0.472$^{*}$ / 0.372$^{*}$
& 0.542 / 0.389
& 0.306 / 0.252 \\
EgoWM
& 0.472$^{*}$ / 0.372$^{*}$
& 0.703 / 0.407
& 0.404 / 0.279 \\
\midrule
\rowcolor{gray!15}
\multicolumn{4}{l}{\textit{Joint world-action generation}} \\
Aether
& 0.638 / 0.383
& 0.570 / 0.328
& 0.148 / 0.155 \\
\rowcolor{purple!8}
\textbf{\ours} (\textbf{Ours})
& \textbf{0.199 / 0.168}
& \textbf{0.280 / 0.191}
& \underline{0.094} / 0.127 \\
\bottomrule
\end{tabular}%
}
\vspace{-3mm}
\end{table}

\paragrapht{Additional Trajectory and Goal Accuracy.}
To complement the normalized trajectory errors reported in the main paper, Tab.~\ref{supp:tab:additional_metrics} evaluates absolute camera motion and goal-reaching accuracy. \ours achieves the lowest Action ATE and Video ATE across both synthetic and unseen real-world benchmarks, demonstrating improved agreement with ground-truth motion in both predicted trajectories and generated observations. For goal-position accuracy, \textit{pose-then-generate} methods~\citep{wang2026vggt,chen2026vggt,zhou2025stable} benefit from predefined trajectories connecting estimated start and goal poses, while \textit{plan-then-generate} approaches~\citep{sridhar2024nomad, bar2025navigation,chen2025deepverse, team2026advancing, bagchi2026walk} rely on externally planned paths. In contrast, \ours must infer the intermediate camera trajectory directly from sparse observations and the goal image. Despite this distinction, \ours achieves the second-lowest goal-position error on synthetic data and remains competitive on real-world scenes, outperforming Aether~\citep{aetherteam2025aethergeometricawareunifiedworld} on both benchmarks. These results suggest that \ours can generate goal-directed motion without relying on predefined trajectories while maintaining strong agreement between the generated observations and ground-truth camera motion.

\subsection{3D Reconstruction and Trajectory Visualizations}
\label{app:results:3}
\begin{figure*}[t]       
    \centering    
    \includegraphics[width=\textwidth]{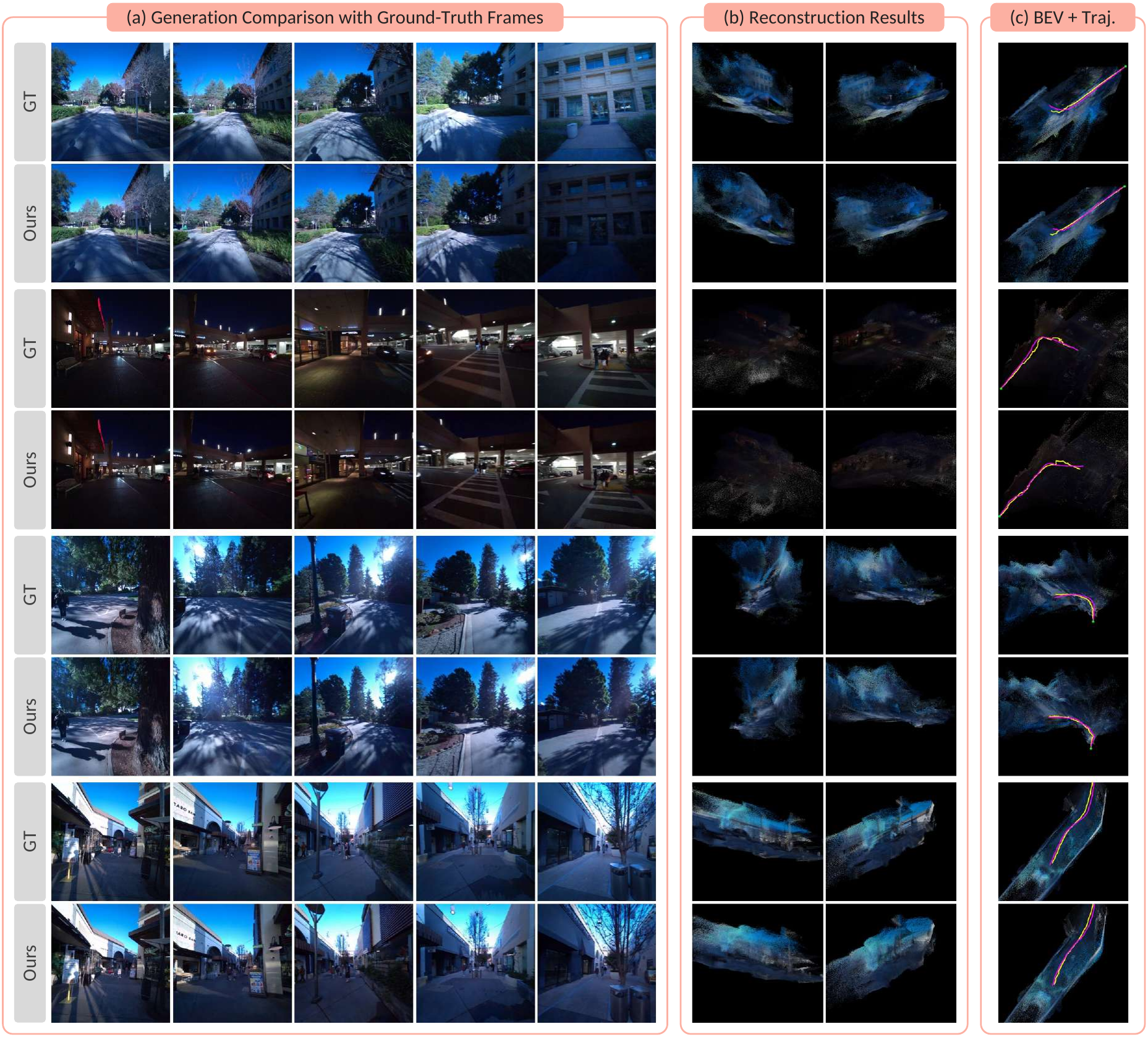}
    \vspace{-10pt}
\caption{
\textbf{Additional 3D lifting results on the unseen real-world dataset~\citep{pan2025lookout}.} (a) Comparison of generated frames with ground truth. (b) 3D reconstructions using depth maps and camera trajectories, visualized from two viewpoints ($90^\circ$ and $180^\circ$). For \ours, reconstruction uses the generated camera trajectory and depth. (c) Bird’s-eye views of DA3 reconstructions. \textcolor{yellow}{Yellow} indicates trajectories recovered from videos using DA3, while pink denotes ground-truth poses (GT) or predicted poses (\ours). \textcolor{magenta}{Pink} trajectories are aligned by rotation and scale while preserving the shared starting point (green). Closer overlap indicates stronger video–action coherence. 
}
    \vspace{-10pt}
    \label{supp:fig:3d_recon_results}   
\end{figure*}

While Fig.~\ref{fig:3d_lifting} in the main paper demonstrates 3D lifting on unseen real-world scenes, we provide additional examples in Fig.~\ref{supp:fig:3d_recon_results} to further examine the geometric coherence of \ours across diverse environments and camera movements. Beyond generating visually plausible observations, coherent traversal generation requires the predicted depth and camera motion to jointly explain the scene geometry depicted in the video. As shown, lifting our generated observations into 3D using the predicted depth and camera trajectories produces recognizable scene structures across different viewpoints. Moreover, the bird's-eye views reveal close agreement between the predicted camera trajectories and motion independently recovered from the generated videos using DA3. These additional examples further support the ability of \ours to generate mutually coherent visual observations, depth, and camera motion across diverse real-world traversals.

\subsection{Real-World Generalization}
\label{app:results:4}
\begin{figure*}[t]       
    \centering    
    \includegraphics[width=\textwidth]{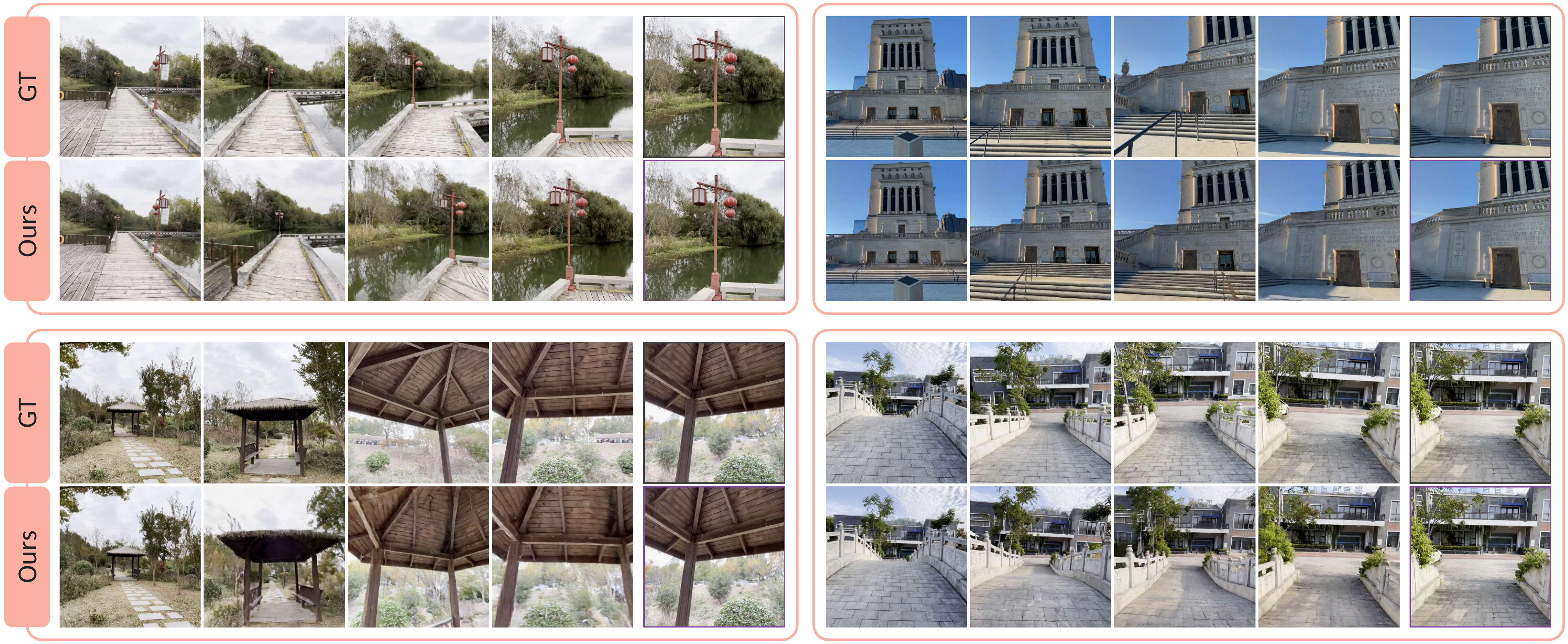}
    \vspace{-10pt}
\caption{
\textbf{Qualitative results on DL3DV-10K~\citep{ling2024dl3dv}.} Comparison of generated traversals with ground-truth observations on selected real-world sequences exhibiting traversal-like camera motion. The rightmost frames indicate the goal images. \ours produces plausible intermediate observations while maintaining recognizable scene structures and progressive viewpoint changes. (Best viewed when zoomed in.)
}
    \vspace{-10pt}
    \label{supp:fig:real_world_generalization}   
\end{figure*}

While we demonstrate real-world generalization on the LookOut benchmark~\citep{pan2025lookout} in the main paper, we further evaluate \ours on DL3DV-10K~\citep{ling2024dl3dv} to examine its applicability to a broader range of real-world environments. Unlike our goal-directed traversal setting, DL3DV primarily contains multi-view scene captures with broad viewpoint coverage, often involving camera movements around a scene rather than progressive traversal toward a destination. Since these motion patterns do not directly align with our task, we select sequences exhibiting traversal-like camera motion for additional qualitative evaluation. Using real-world observations from these sequences as sparse visual anchors, we examine whether \ours can generate plausible intermediate views in unseen environments. As shown in Fig.~\ref{supp:fig:real_world_generalization}, \ours generates progressive viewpoint changes while preserving recognizable scene structures across diverse environments, including walkways, architectural structures, and courtyards. These results provide further qualitative evidence of generalization across real-world scenes beyond those evaluated in the main paper.

\subsection{Zero-shot Navigation Results}
\label{app:results:5}
\begin{figure*}[t]       
    \centering    
    \includegraphics[width=\textwidth]{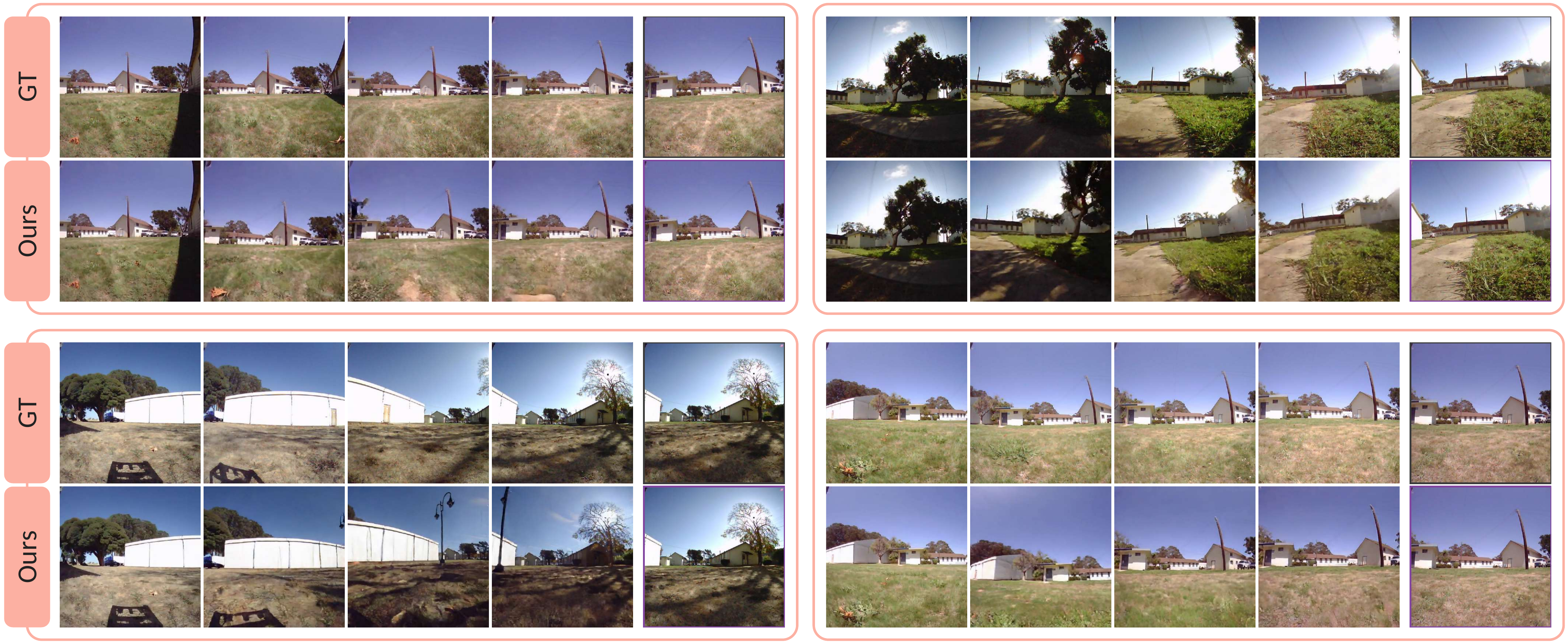}
    \vspace{-10pt}
\caption{
\textbf{Zero-shot traversal generation on the RECON navigation dataset~\citep{shah2021rapid}.} Qualitative comparison between ground-truth (GT) observations and generated traversals (\ours) across unseen real-world navigation scenes. Given sparse visual observations and a target goal image (purple border), \ours generates intermediate views without training or fine-tuning on RECON. The generated sequences exhibit similar visual progression toward the goals while preserving recognizable scene structures.}
    \vspace{-10pt}
    \label{supp:fig:navigation}   
\end{figure*}

Visual navigation is a natural downstream application of goal-conditioned traversal generation, as reaching a target requires reasoning about both the camera motion and the visual observations encountered along the way. To explore this connection, we conduct zero-shot inference on the real-world RECON navigation dataset~\citep{shah2021rapid}, without any dataset-specific training or fine-tuning. RECON contains robot trajectories collected through open-world exploration, often involving irregular movements that do not consistently correspond to progressive, goal-directed traversals. We therefore use selected navigation sequences for additional qualitative evaluation rather than incorporating the dataset into our training or primary benchmark. As shown in Fig.~\ref{supp:fig:navigation}, \ours generates plausible intermediate observations that broadly follow the visual progression of the reference sequences while preserving recognizable scene structures across diverse outdoor environments. Although this evaluation does not measure closed-loop navigation performance, it provides preliminary evidence that \ours can generalize to unseen robot navigation scenarios and potentially support goal-conditioned visual foresight.

\subsection{Appearance-Robust Results}
\label{app:results:6}
\begin{figure*}[t]       
    \centering    
    \includegraphics[width=\textwidth]{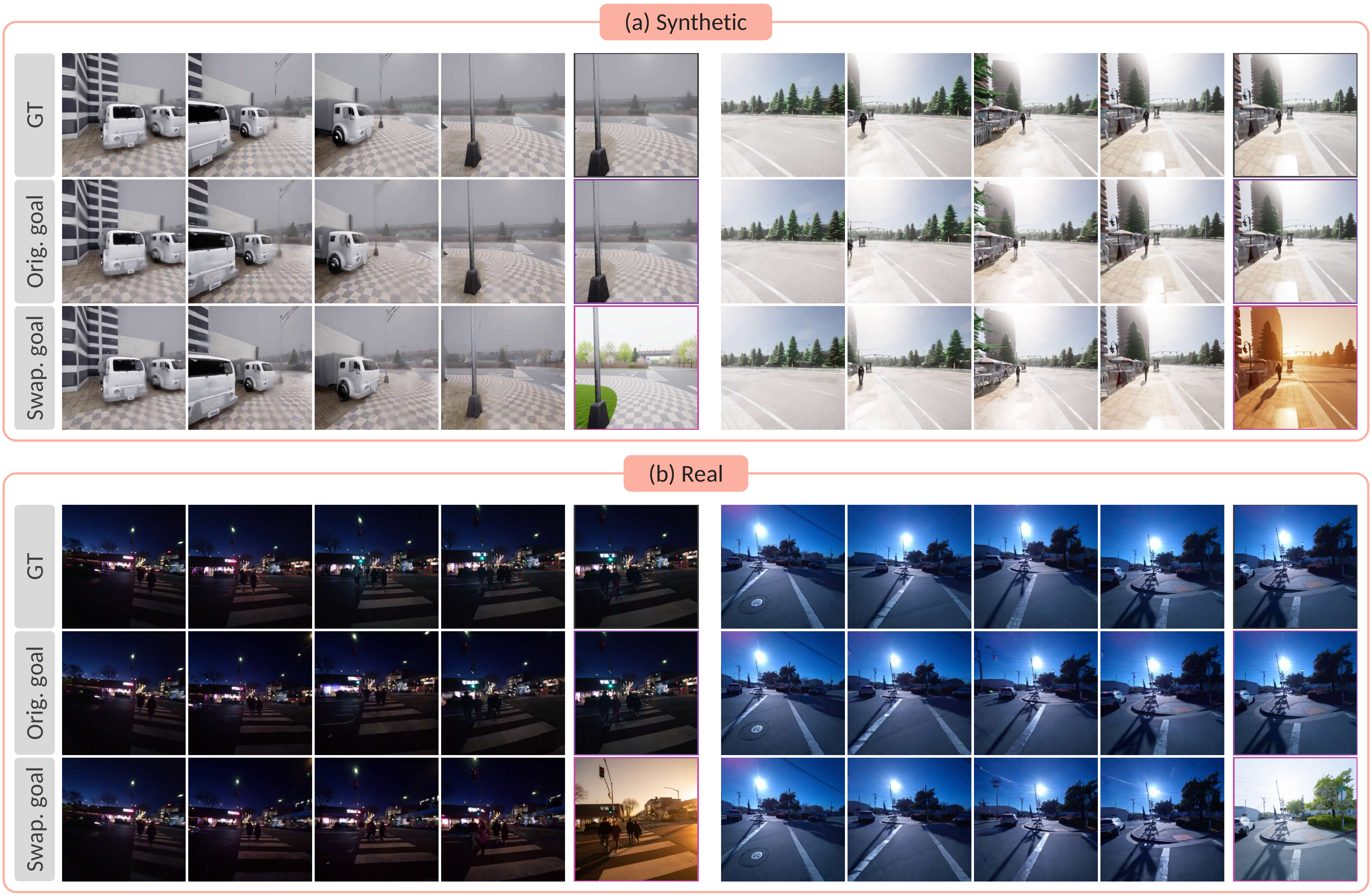}
    \vspace{-10pt}
\caption{
\textbf{Qualitative results under goal appearance variations.} Comparison of generated traversals conditioned on original and appearance-modified goal images. The rightmost image in each sequence shows the goal, with \textcolor{DarkOrchid}{purple} and \textcolor{magenta}{pink} borders indicating the original goal (matching ground truth) and the appearance-swapped goal, respectively. Both goals correspond to the same location and viewpoint despite their different appearances. \ours maintains similar spatial progression under both conditions. (Best viewed when zoomed in.)
}
    \vspace{-10pt}
    \label{supp:fig:goalswap}   
\end{figure*}

\paragrapht{Evaluation Setup.}
To evaluate robustness to goal appearance variations, we replace the original goal image with an appearance-modified counterpart while preserving its spatial location and camera pose. Following the augmentation strategies described in Appendix~\ref{app:data:2}, these variants introduce changes in weather, illumination, or visual appearance without altering the underlying goal geometry. By keeping the starting observations and target location fixed, we examine whether the model can maintain goal-directed traversal generation despite differences in goal appearance.

\paragrapht{Qualitative Analysis.}
Since the goal is specified by an image, appearance variations may introduce misleading visual cues even when the target location remains unchanged. We therefore examine whether \ours maintains consistent spatial progression when conditioned on different appearances of the same goal. As shown in Fig.~\ref{supp:fig:goalswap}, the generated traversals exhibit similar viewpoint changes under both original and appearance-modified goals, despite substantial differences in their visual appearance. These observations suggest that \ours can preserve goal-directed spatial progression under appearance variations, rather than relying primarily on visual similarity to the goal image.

\subsection{Camera-Controlled Generation}
\label{app:results:7}

\begin{table*}[t]
\centering
\caption{\textbf{Camera-controlled generation.}
Results before and after the slash (/) correspond to the
CARLA~\citep{dosovitskiy2017carla}
validation benchmark (synthetic) and the unseen real-world
benchmark~\citep{pan2025lookout},
respectively. We compare Aether~\citep{aetherteam2025aethergeometricawareunifiedworld} and \ours under ground-truth camera
trajectory conditioning to evaluate their ability to generate
visual observations consistent with prescribed camera motion.
Since the conditioning trajectory matches the ground truth,
Video Motion Accuracy and Video--Action Coherence are equivalent
under the same evaluation protocol, so only the former is reported.}
\label{supp:tab:gt_camera_control}

\small
\setlength{\tabcolsep}{4pt}
\renewcommand{\arraystretch}{1.15}

\resizebox{\textwidth}{!}{%
\begin{tabular}{@{}l*{12}{c}@{}}
\toprule
& \multicolumn{2}{c}{Video Quality}
& Goal
& \multicolumn{3}{c}{Video Motion Accuracy}
& \multicolumn{3}{c}{Depth Estimation}
& \multicolumn{3}{c}{3D Consistency} \\
\cmidrule(lr){2-3}
\cmidrule(lr){4-4}
\cmidrule(lr){5-7}
\cmidrule(lr){8-10}
\cmidrule(l){11-13}

Method
& FVD$_{16}\downarrow$
& FVD$_{\text{all}}\downarrow$
& SR$\uparrow$
& RotErr$\downarrow$
& ATE/Len$\downarrow$
& CAMMC$\downarrow$
& AbsRel$\downarrow$
& $\delta_1\uparrow$
& $\delta_{1.5}\uparrow$
& MEt3R$\downarrow$
& PSNR$\uparrow$
& LPIPS$\downarrow$ \\
\midrule

Aether
& 325.87 / 432.38 & 570.86 / 693.74
& 0.647 / 0.450
& 3.361 / 3.929 & 0.037 / 0.041 & 0.099 / 0.116
& 0.556 / 0.651 & 0.647 / 0.623 & 0.774 / 0.770
& {0.054} / \textbf{0.059} & 13.846 / 12.614 & 0.495 / 0.555 \\

\rowcolor{purple!8}
\textbf{WAMderer (Ours)}
& \textbf{172.17} / \textbf{291.69} & \textbf{157.66} / \textbf{334.84}
& \textbf{0.867} / \textbf{0.783}
& \textbf{2.262} / \textbf{3.811} & \textbf{0.032} / \textbf{0.034} & \textbf{0.059} / \textbf{0.097}
& \textbf{0.159} / \textbf{0.182} & \textbf{0.820} / \textbf{0.711} & \textbf{0.911} / \textbf{0.858}
& \textbf{0.052} / 0.064 & \textbf{18.913} / \textbf{13.904} & \textbf{0.257} / \textbf{0.499} \\

\bottomrule
\end{tabular}%
}
\end{table*}

\begin{figure*}[t]       
    \centering    
    \includegraphics[width=\textwidth]{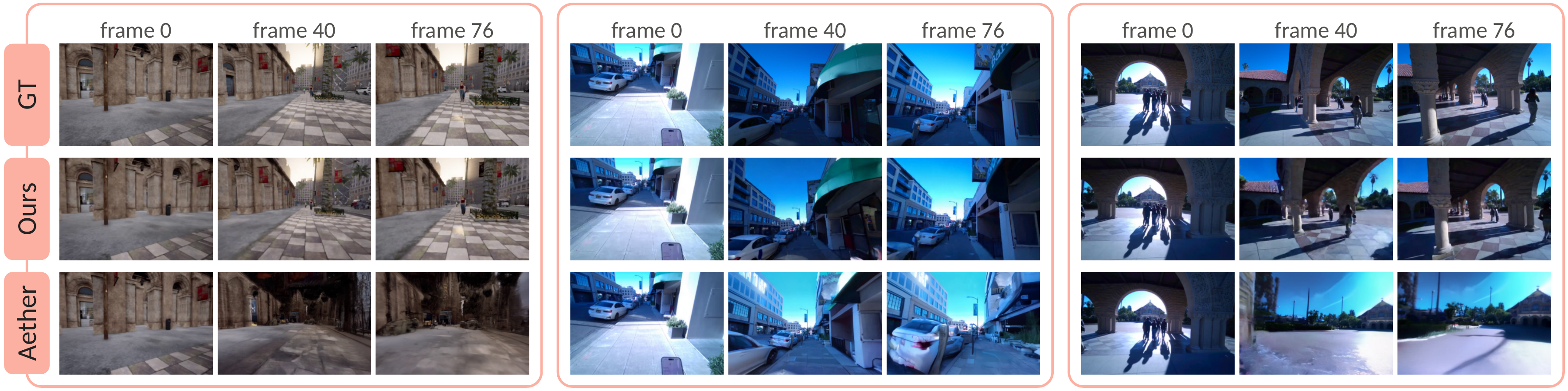}
    \vspace{-10pt}
\caption{
\textbf{Qualitative comparison under ground-truth camera control.} Given identical ground-truth camera trajectories, \ours better preserves scene structure and visual appearance than Aether~\citep{aetherteam2025aethergeometricawareunifiedworld}, demonstrating its effectiveness in camera-controlled generation. (Best viewed when zoomed in.)
}
    \vspace{-10pt}
    \label{supp:fig:camcontrol_comparison}   
\end{figure*}

\paragrapht{Quantitative Comparison.}
To further examine the versatility of our framework, we compare \ours with Aether~\citep{aetherteam2025aethergeometricawareunifiedworld}, an existing joint world–action model that also supports camera-controlled generation. By conditioning both models on identical ground-truth camera trajectories, we remove differences in predicted camera motion and evaluate how effectively each model generates visual observations consistent with the prescribed viewpoints. Since camera trajectories are provided rather than predicted, \textit{Action Faithfulness} is not evaluated. Moreover, \textit{Video–Action Coherence} becomes equivalent to \textit{Video Motion Accuracy} when the conditioning trajectory matches ground truth, so we report only the latter. As shown in Tab.~\ref{supp:tab:gt_camera_control}, \ours achieves better video quality, goal success, and depth estimation across synthetic and unseen real-world benchmarks. It also achieves generally lower Video Motion Accuracy errors, indicating that its generated observations more faithfully reflect the prescribed camera movements. Furthermore, \ours improves PSNR and LPIPS while achieving comparable MEt3R scores. Importantly, these results demonstrate that \ours supports both joint world–action generation and camera-controlled video generation within a single framework. By switching between jointly predicting camera-ray latents and conditioning on predefined ones, the same model accommodates both generation modes while maintaining strong performance under explicit camera control.

\paragrapht{Qualitative Comparison.}
Fig.~\ref{supp:fig:camcontrol_comparison} further examines how both models visually realize the same ground-truth camera trajectories. Although accurate camera motion is provided to both models, Aether exhibits noticeable scene distortions and appearance drift across intermediate viewpoints, particularly in the narrow street and arcade scenes. In contrast, \ours better preserves recognizable scene structures and their appearance throughout the prescribed traversal. These observations illustrate the ability of \ours to generate visually coherent observations under explicit camera control, complementing its joint world–action generation capability.

\section{Additional Analyses}
\label{app:analysis}

\subsection{Spatially-Aligned Action Representations}
\label{app:analysis:1}

\begin{table*}[t]
\centering
\caption{\textbf{Effect of world--action representations and spatial alignment.}
We compare compact action tokens, channel-wise fusion, separate modality tokens,
and shared 3D RoPE under identical training objectives to evaluate
the effects of action representation, token separation, and spatial alignment.}
\label{supp:tab:spatial_rep_ablation}

\small
\setlength{\tabcolsep}{4pt}
\renewcommand{\arraystretch}{1.15}

\resizebox{\textwidth}{!}{%
\begin{tabular}{@{}c|lccc*{16}{c}@{}}
\toprule
& & & & &
\multicolumn{2}{c}{Video Quality}
& Goal
& \multicolumn{3}{c}{Action Faithfulness}
& \multicolumn{3}{c}{Video Motion Accuracy}
& \multicolumn{3}{c}{Video--Action Coherence}
& \multicolumn{3}{c}{3D Consistency}
& Cost \\
\cmidrule(lr){6-7}
\cmidrule(lr){8-8}
\cmidrule(lr){9-11}
\cmidrule(lr){12-14}
\cmidrule(lr){15-17}
\cmidrule(lr){18-20}
\cmidrule(l){21-21}

& Variant
& Raymap
& Separate Tokens
& 3D RoPE
& FVD$_{16}\downarrow$
& FVD$_{\text{all}}\downarrow$
& SR$\uparrow$
& RotErr$\downarrow$
& ATE/Len$\downarrow$
& CAMMC$\downarrow$
& RotErr$\downarrow$
& ATE/Len$\downarrow$
& CAMMC$\downarrow$
& RotErr$\downarrow$
& ATE/Len$\downarrow$
& CAMMC$\downarrow$
& MEt3R$\downarrow$
& PSNR$\uparrow$
& LPIPS$\downarrow$
& TFLOPs$\downarrow$ \\
\midrule

(I)
& Compact 3-DoF
& $\times$ & $\times$ & --
& {329.74} & 384.11
& \underline{0.47}
& {11.593} & {0.053} & {0.432}
& 11.445 & 0.072 & 0.503
& \underline{3.742} & \underline{0.029} & 0.108
& 0.096 & {15.129} & 0.495
& \textbf{201.4} \\

(II)
& Channel-wise Fusion
& \checkmark & $\times$ & Single
& 482.38 & 473.94 & 0.36
& 14.433 & 0.073 & 0.562
& {11.867} & {0.073} & {0.568}
& {4.237} & 0.041 & \underline{0.126}
& 0.093 & 15.053 & 0.505
& \underline{201.7} \\

(III)
& Separate RGB/Ray
& \checkmark & \checkmark & Independent
& \underline{296.89} & \underline{291.47}
& \underline{0.47}
& \underline{10.532} & \underline{0.047} & \underline{0.383}
& \underline{10.270} & \underline{0.068} & \underline{0.466}
& 4.433 & 0.038 & 0.124
& \underline{0.063} & \underline{15.424} & \underline{0.459}
& 279.6 \\

\rowcolor{purple!8}
\textbf{(IV)}
& \textbf{Separate RGB/Ray}
& \checkmark & \checkmark & Shared
& \textbf{289.62} & \textbf{253.62}
& \textbf{0.54}
& \textbf{10.325} & \textbf{0.038} & \textbf{0.346}
& \textbf{9.075} & \textbf{0.049} & \textbf{0.368}
& \textbf{2.827} & \textbf{0.026} & \textbf{0.076}
& \textbf{0.061} & \textbf{15.744} & \textbf{0.457}
& 279.6 \\

\bottomrule
\end{tabular}%
}
\end{table*}

\paragrapht{Implementation Details.}
To complement the ablation study in the main paper, we investigate four world–action representations under identical training objectives to examine the effects of spatial representation, modality fusion, and positional encoding. (I) uses compact 3-DoF action tokens as a baseline without dense spatial correspondence between visual and action representations. (II) adopts channel-wise fusion, a widely used strategy for incorporating camera information into camera-controllable video models and joint world models such as Aether~\citep{aetherteam2025aethergeometricawareunifiedworld}. Specifically, it concatenates RGB and camera-ray features along the channel dimension with single-grid 3D RoPE to examine whether directly coupling spatially corresponding features facilitates coherent joint generation. (III) instead represents RGB and camera rays as separate tokens with independent 3D RoPE to investigate the benefits of preserving modality-specific representations over direct feature fusion. Finally, (IV) retains separate modality tokens but adopts shared 3D RoPE to examine whether a common spatial positional encoding can improve their coordination without sacrificing visual generation quality.

\paragrapht{Quantitative Analysis.}
As shown in Tab.~\ref{supp:tab:spatial_rep_ablation}, replacing compact 3-DoF action tokens (I) with channel-wise RGB-ray fusion (II) degrades video quality, action faithfulness, and video-action coherence. Although dense raymaps provide spatially aligned geometric information, directly mixing RGB and ray features may interfere with learning their distinct visual and geometric representations. Separating RGB and ray tokens (III) alleviates this potential interference, substantially improving visual quality, with lower FVD and LPIPS and higher PSNR. It also improves goal-directed motion generation, as reflected by higher goal success and more accurate camera trajectories and visual motion compared with (II). However, despite these improvements, video-action coherence remains worse than the compact action baseline (I). This suggests that learning more accurate visual and geometric representations separately does not necessarily ensure their agreement, particularly when their positional encodings lack a shared spatial reference. Shared 3D RoPE (IV) addresses this limitation by assigning consistent spatial coordinates to RGB and ray tokens while preserving their modality-specific representations. This facilitates interactions between corresponding visual and geometric features, improving both individual prediction accuracy and video--action coherence. Compared with independent 3D RoPE (III), it reduces coherence RotErr by 36.2\% and CAMMC by 38.7\% at identical computational cost. Moreover, (IV) outperforms the compact action baseline (I) across all reported quality and accuracy metrics, with computational cost increasing from 201.4 to 279.6 TFLOPs. These findings suggest that both modality separation and shared spatial encoding are important for coherent world--action generation.

\subsection{Goal-Aware Supervision and Appearance Robustness}
\label{app:analysis:2}

\begin{table*}[t]
\centering
\caption{\textbf{Effect of goal-aware supervision.}
We compare goal-relative direction and distance supervision,
individually and jointly, under identical training settings
to evaluate their contributions to goal-directed motion
and video--action coherence.}
\label{supp:tab:goal_aux_ablation}

\small
\setlength{\tabcolsep}{4pt}
\renewcommand{\arraystretch}{1.15}

\resizebox{\textwidth}{!}{%
\begin{tabular}{@{}c|lcc*{15}{c}@{}}
\toprule
& & & &
\multicolumn{2}{c}{Video Quality}
& Goal
& \multicolumn{3}{c}{Action Faithfulness}
& \multicolumn{3}{c}{Video Motion Accuracy}
& \multicolumn{3}{c}{Video--Action Coherence}
& \multicolumn{3}{c}{3D Consistency} \\
\cmidrule(lr){5-6}
\cmidrule(lr){7-7}
\cmidrule(lr){8-10}
\cmidrule(lr){11-13}
\cmidrule(lr){14-16}
\cmidrule(l){17-19}

& Variant
& Direction
& Distance
& FVD$_{16}\downarrow$
& FVD$_{\text{all}}\downarrow$
& SR$\uparrow$
& RotErr$\downarrow$
& ATE/Len$\downarrow$
& CAMMC$\downarrow$
& RotErr$\downarrow$
& ATE/Len$\downarrow$
& CAMMC$\downarrow$
& RotErr$\downarrow$
& ATE/Len$\downarrow$
& CAMMC$\downarrow$
& MEt3R$\downarrow$
& PSNR$\uparrow$
& LPIPS$\downarrow$ \\
\midrule

(I)
& Without Goal Aux.
& $\times$ & $\times$
& \underline{289.62} & 253.62 & 0.542
& 10.33 & \underline{0.038} & \underline{0.346}
& \underline{9.07} & \textbf{0.049} & \underline{0.368}
& \textbf{2.83} & \textbf{0.026} & \textbf{0.076}
& \textbf{0.061} & \underline{15.744} & 0.457 \\

(II)
& Direction Only
& \checkmark & $\times$
& 302.49 & 271.96 & \underline{0.575}
& 10.65 & 0.042 & 0.364
& 9.10 & 0.054 & 0.386
& 3.42 & \underline{0.028} & 0.091
& 0.069 & 15.491 & \underline{0.454} \\

(III)
& Distance Only
& $\times$ & \checkmark
& 329.57 & \underline{241.06} & 0.442
& \underline{10.22} & 0.046 & 0.378
& 10.18 & 0.051 & 0.402
& \underline{3.06} & 0.032 & \underline{0.083}
& \underline{0.063} & 15.183 & 0.475 \\

\rowcolor{purple!8}
\textbf{(IV)}
& \textbf{Direction + Distance}
& \checkmark & \checkmark
& \textbf{246.31} & \textbf{238.73} & \textbf{0.633}
& \textbf{8.73} & \textbf{0.037} & \textbf{0.309}
& \textbf{8.08} & \underline{0.051} & \textbf{0.360}
& 3.55 & 0.029 & 0.096
& 0.067 & \textbf{16.590} & \textbf{0.416} \\

\bottomrule
\end{tabular}%
}
\end{table*}

\paragrapht{Effect of Goal-Aware Supervision.}
Our goal-aware supervision predicts the relative direction and remaining distance to the goal, providing complementary spatial guidance for camera motion. Tab.~\ref{supp:tab:goal_aux_ablation} examines their individual and combined contributions. Direction-only supervision improves goal success but degrades action faithfulness, suggesting that knowing where the goal lies without estimating the remaining distance provides insufficient guidance for accurate motion. Conversely, distance-only supervision fails to improve goal success, as proximity to the goal alone does not specify the direction of movement. Combining both provides a more complete representation of goal-relative spatial relationships, improving goal success and action faithfulness. However, video–action coherence deteriorates despite these gains, since goal-aware supervision guides camera-ray representations without explicitly constraining the corresponding visual changes. This motivates complementary geometric supervision to encourage agreement between predicted camera motion and generated observations.

\paragrapht{Robustness to Goal Appearance.}
Since the target is specified visually, differences in weather, illumination, or scene appearance may affect motion prediction even when the goal location remains unchanged. To examine whether the model relies on spatial goal information rather than appearance similarity alone, we compare traversals conditioned on the original goal image and appearance-modified counterparts with identical camera poses and target locations. As shown in Fig.~\ref{supp:fig:goalswap}, \ours maintains similar viewpoint progression toward the same goal despite substantial changes in its visual appearance. These observations suggest that goal-conditioned motion remains relatively stable under appearance variations, consistent with the intended effect of our pose-preserving goal augmentation strategies described in Appendix~\ref{app:data:2}.

\subsection{Geometry-Guided Residual Consistency}
\label{app:analysis:3}
\begin{figure*}[t]       
    \centering    
    \includegraphics[width=\textwidth]{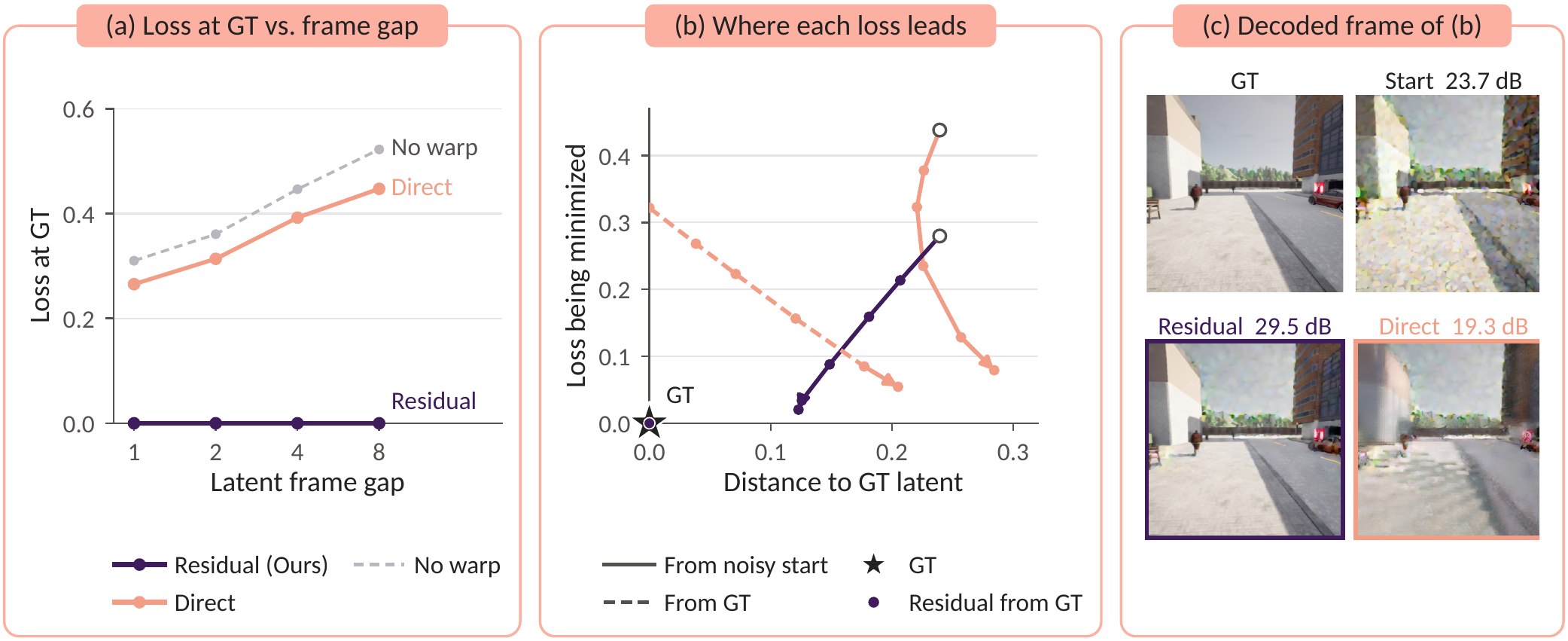}
    \vspace{-10pt}
\caption{
\textbf{Analysis of direct and residual-aware latent consistency.} (a) Consistency losses evaluated on ground-truth (GT) latents across temporal gaps. Direct matching retains nonzero discrepancies, whereas residual consistency yields zero loss at GT by construction. (b) Diagnostic optimization of each objective, initialized either from GT or perturbed latents. Direct matching can move latents away from GT even while reducing its loss, whereas residual consistency moves perturbed latents toward GT. (c) Decoded results showing that residual consistency better preserves visual reconstruction while direct matching introduces substantial distortions.
}
    \vspace{-10pt}
    \label{supp:fig:warping_comparison_opt}   
\end{figure*}

\begin{figure*}[t]       
    \centering    
    \includegraphics[width=\textwidth]{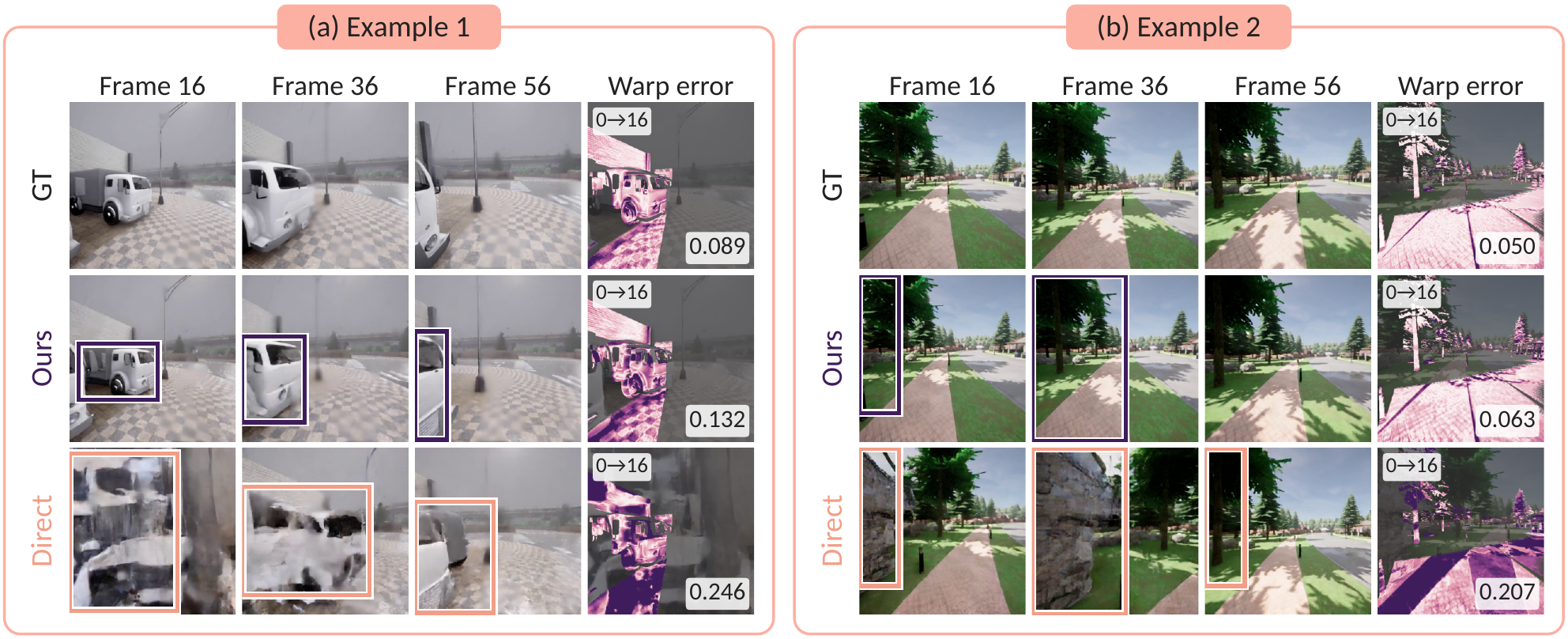}
    \vspace{-10pt}
\caption{
\textbf{Qualitative comparison of direct and residual-aware latent consistency.} Two examples comparing ground-truth (GT) observations with models trained using direct latent matching and our residual-aware formulation. Intermediate frames and corresponding geometric warping errors are shown, with highlighted regions indicating notable differences in generated content. Compared with direct matching, our residual-aware model better preserves scene structure and viewpoint progression while exhibiting lower warping errors in both examples.
}
    \vspace{-10pt}
    \label{supp:fig:warping_error_comparison}   
\end{figure*}

\begin{table*}[t]
\centering
\caption{\textbf{Effect of geometry-guided residual consistency.}
Comparison of direct latent matching and residual-based
consistency under identical geometric correspondences
and training settings. All values are rounded to three decimal places, while rankings are determined using unrounded values.}
\label{supp:tab:residual_consistency}

\small
\setlength{\tabcolsep}{4pt}
\renewcommand{\arraystretch}{1.15}

\resizebox{\textwidth}{!}{%
\begin{tabular}{@{}l*{15}{c}@{}}
\toprule
& \multicolumn{3}{c}{Depth Estimation}
& \multicolumn{3}{c}{Video--Action Coherence}
& \multicolumn{3}{c}{Action Faithfulness}
& \multicolumn{3}{c}{Video Motion Accuracy}
& \multicolumn{3}{c}{3D Consistency} \\
\cmidrule(lr){2-4}
\cmidrule(lr){5-7}
\cmidrule(lr){8-10}
\cmidrule(lr){11-13}
\cmidrule(l){14-16}

Variant
& AbsRel$\downarrow$
& $\delta_1\uparrow$
& $\delta_{1.5}\uparrow$
& RotErr$\downarrow$
& ATE/Len$\downarrow$
& CAMMC$\downarrow$
& RotErr$\downarrow$
& ATE/Len$\downarrow$
& CAMMC$\downarrow$
& RotErr$\downarrow$
& ATE/Len$\downarrow$
& CAMMC$\downarrow$
& MEt3R$\downarrow$
& PSNR$\uparrow$
& LPIPS$\downarrow$ \\
\midrule

Without Consistency
& \underline{0.191} & \underline{0.801} & \underline{0.899}
& \underline{2.87} & \underline{0.024} & \underline{0.075}
& \underline{8.09} & \underline{0.032} & \underline{0.279}
& \underline{7.58} & \underline{0.047} & \textbf{0.320}
& \underline{0.052} & \underline{16.59} & \underline{0.416} \\

Direct Latent Matching
& 0.341 & 0.746 & 0.867
& 10.65 & 0.041 &  0.267
& 16.09 & 0.066 & 0.559
& 12.63 & {0.084} & 0.578
& 0.090 & 15.34 & 0.474 \\

\rowcolor{purple!8}
Residual Matching (\textbf{Ours})
& \textbf{0.175} & \textbf{0.802} & \textbf{0.903}
& \textbf{1.86} & \textbf{0.022} & \textbf{0.052}
& \textbf{7.89} & \textbf{0.032} & \textbf{0.278}
& \textbf{7.50} & \textbf{0.044} & \underline{0.331}
& \textbf{0.047} & \textbf{16.65} & \textbf{0.401} \\

\bottomrule
\end{tabular}%
}
\end{table*}

\paragrapht{Why Residual Consistency?}
Although ground-truth depth and camera poses provide accurate cross-view correspondences, geometrically corresponding visual latents are not necessarily identical after warping. This discrepancy arises because the pretrained video VAE does not explicitly enforce geometric warp equivariance, potentially causing direct latent matching to penalize correct visual predictions. To investigate this limitation, Fig.~\ref{supp:fig:warping_comparison_opt} (a) evaluates consistency losses on ground-truth latents across different temporal gaps. Direct matching produces nonzero discrepancies that increase with temporal separation, whereas residual consistency yields zero loss at the ground truth by construction. We further examine whether this mismatch leads to conflicting optimization behavior by minimizing each objective directly in latent space. As shown in Fig.~\ref{supp:fig:warping_comparison_opt} (b), optimizing direct consistency moves latents away from the ground truth even when initialized at the correct representation. When starting from perturbed latents, residual consistency instead moves the predictions closer to the ground truth, while direct matching can reduce its own loss without recovering accurate visual representations. The corresponding decoded frames in Fig.~\ref{supp:fig:warping_comparison_opt} (c) confirm this distinction, with residual consistency better preserving the reference appearance. These findings suggest that directly enforcing latent agreement can conflict with accurate visual reconstruction, motivating our residual-aware formulation to regularize cross-view prediction errors rather than inherent differences between ground-truth latents.

\paragrapht{Effect on Generation.}
To examine whether the objective mismatch identified above affects learned generation, we compare models trained without consistency regularization, with direct latent matching, and with our residual-aware formulation under identical geometric correspondences and training settings. As shown in Tab.~\ref{supp:tab:residual_consistency}, direct matching degrades video–action coherence and 3D consistency even compared with the model without consistency regularization. This behavior is consistent with our earlier analysis, as directly minimizing latent discrepancies can encourage changes to otherwise accurate visual predictions to satisfy an imperfect latent correspondence. In contrast, residual-aware consistency avoids penalizing the intrinsic mismatch between ground-truth latents, allowing geometric regularization to focus on inconsistencies in visual prediction errors. This distinction is further illustrated in Fig.~\ref{supp:fig:warping_error_comparison}. While direct matching generates substantially different scene content and viewpoint progression, our residual-aware model better preserves the reference scene layouts, including road boundaries, buildings, and surrounding objects. The lower warping errors in both examples provide complementary evidence of improved geometric consistency. These results suggest that the effectiveness of geometric regularization depends not only on accurate correspondences but also on whether the objective preserves the fidelity of visual predictions, supporting our choice of residual-aware consistency.

\subsection{Camera-Ray VAE Reconstruction Fidelity}
\label{app:analysis:4}
\begin{figure*}[t]       
    \centering    
    \includegraphics[width=\textwidth]{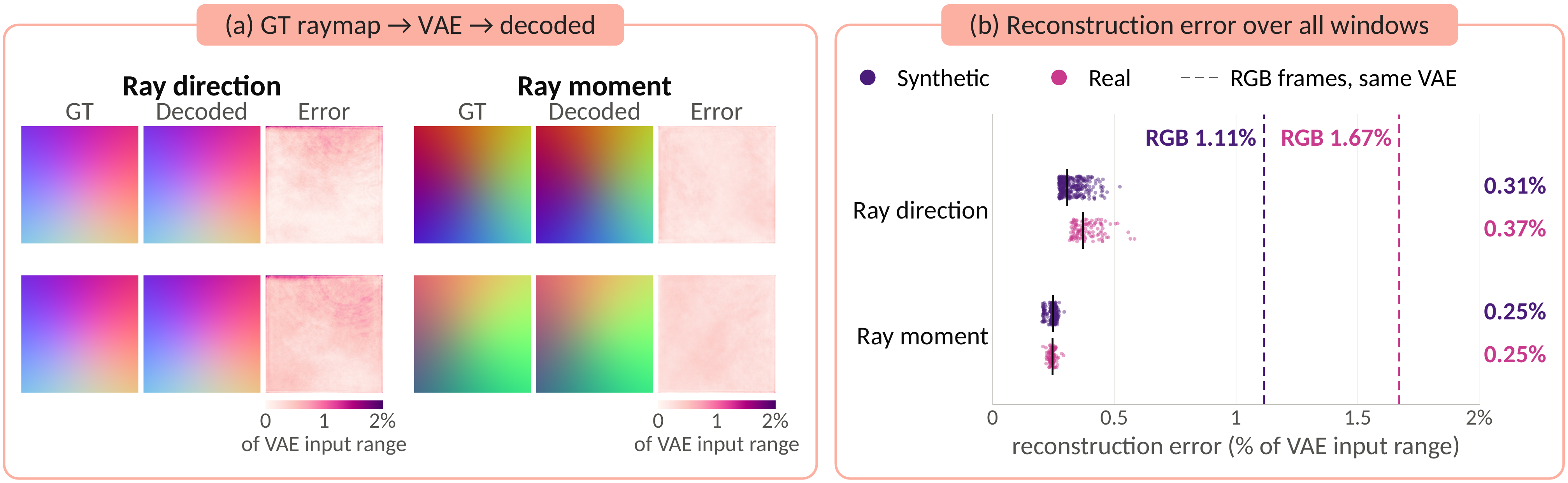}
    \vspace{-10pt}
\caption{
\textbf{Camera-ray VAE reconstruction fidelity.} (a) Ground-truth ray direction and moment maps, their reconstructions using the pretrained video VAE~\citep{wan2025wan}, and corresponding reconstruction errors. (b) Distributions of reconstruction errors across synthetic and real-world windows, compared with RGB frames reconstructed using the same VAE. All errors are normalized by the VAE input range. Camera-ray representations exhibit substantially lower reconstruction errors than RGB observations, with similarly low errors across synthetic and real-world data.
}
    \vspace{-10pt}
    \label{supp:fig:vae_recon_fidelity}   
\end{figure*}

\begin{figure*}[t]       
    \centering    
    \includegraphics[width=\textwidth]{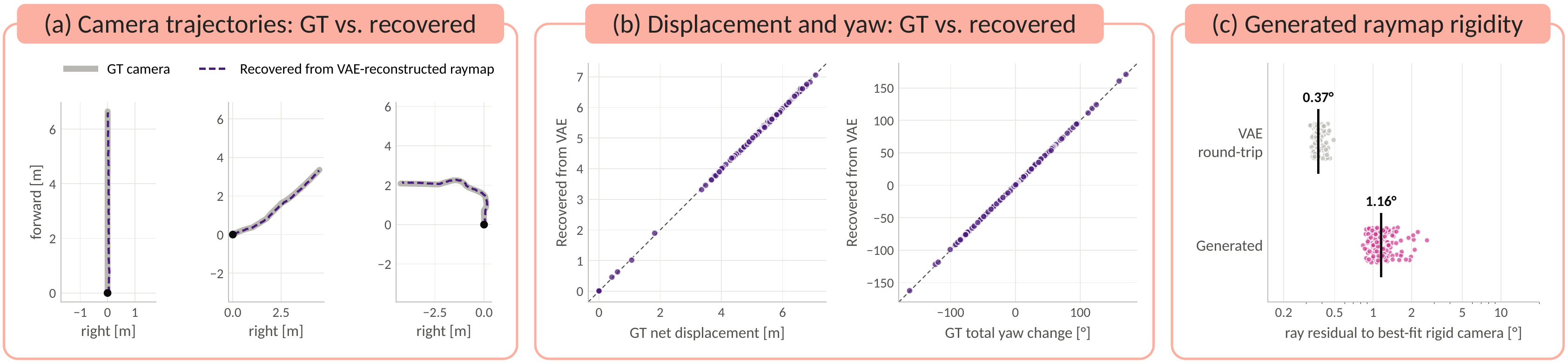}
    \vspace{-10pt}
\caption{
\textbf{Camera trajectory recovery and geometric rigidity of camera-ray representations.} (a) Ground-truth camera trajectories and trajectories recovered from VAE-reconstructed raymaps on sequences. (b) Comparison of net displacement and total yaw change between ground-truth and recovered trajectories. (c) Angular residuals relative to the best-fitting rigid camera model for VAE-reconstructed ground-truth raymaps and generated raymaps. The close trajectory agreement and low angular residuals demonstrate that camera-ray representations preserve meaningful geometric structure through VAE reconstruction and generative prediction.
}
    \vspace{-10pt}
    \label{supp:fig:vae_fidelity}   
\end{figure*}

Our framework encodes camera-ray representations using a pretrained video VAE originally designed for RGB observations. Since camera trajectories are recovered from decoded raymaps, it is important to verify that VAE compression preserves the geometric information required for motion recovery. We first assess reconstruction fidelity independently of generative prediction. Fig.~\ref{supp:fig:vae_recon_fidelity} (a) compares ground-truth ray direction and moment maps with their VAE reconstructions, showing that the decoded raymaps closely preserve the original spatial patterns with minor reconstruction errors. To contextualize these errors, Fig.~\ref{supp:fig:vae_recon_fidelity} (b) compares their distributions against RGB reconstruction errors obtained using the same VAE and normalization. Notably, both ray components exhibit substantially lower reconstruction errors than RGB observations, with similarly low errors across synthetic and real-world sequences. This suggests that the pretrained video VAE can represent camera-ray geometry with limited information loss, despite being trained for visual appearance.

While low raymap reconstruction errors indicate that the VAE preserves individual ray values, they do not necessarily establish whether the resulting representations retain the geometric information needed to describe camera motion. We therefore examine whether camera trajectories can be faithfully recovered from VAE-reconstructed raymaps. Fig.~\ref{supp:fig:vae_fidelity} (a) shows that the recovered trajectories closely follow ground-truth camera paths across different motion patterns. Fig.~\ref{supp:fig:vae_fidelity} (b) further evaluates net displacement and total yaw change, demonstrating that the reconstructed raymaps preserve both translational and rotational information across varying motion magnitudes. Beyond reconstruction, we investigate whether raymaps generated by our model retain the geometric structure of a rigid camera. As shown in Fig.~\ref{supp:fig:vae_fidelity} (c), generated raymaps exhibit relatively small angular residuals relative to their best-fitting rigid camera models, despite additional deviations introduced during generation. These results suggest that the VAE preserves not only the appearance of raymap signals but also their utility for representing camera geometry, supporting our design of modeling camera motion through image-aligned representations using a pretrained video VAE.

\subsection{Understanding Multi-View Consistency Metrics}
\label{app:analysis:5}
\begin{figure*}[t]       
    \centering    
    \includegraphics[width=\textwidth]{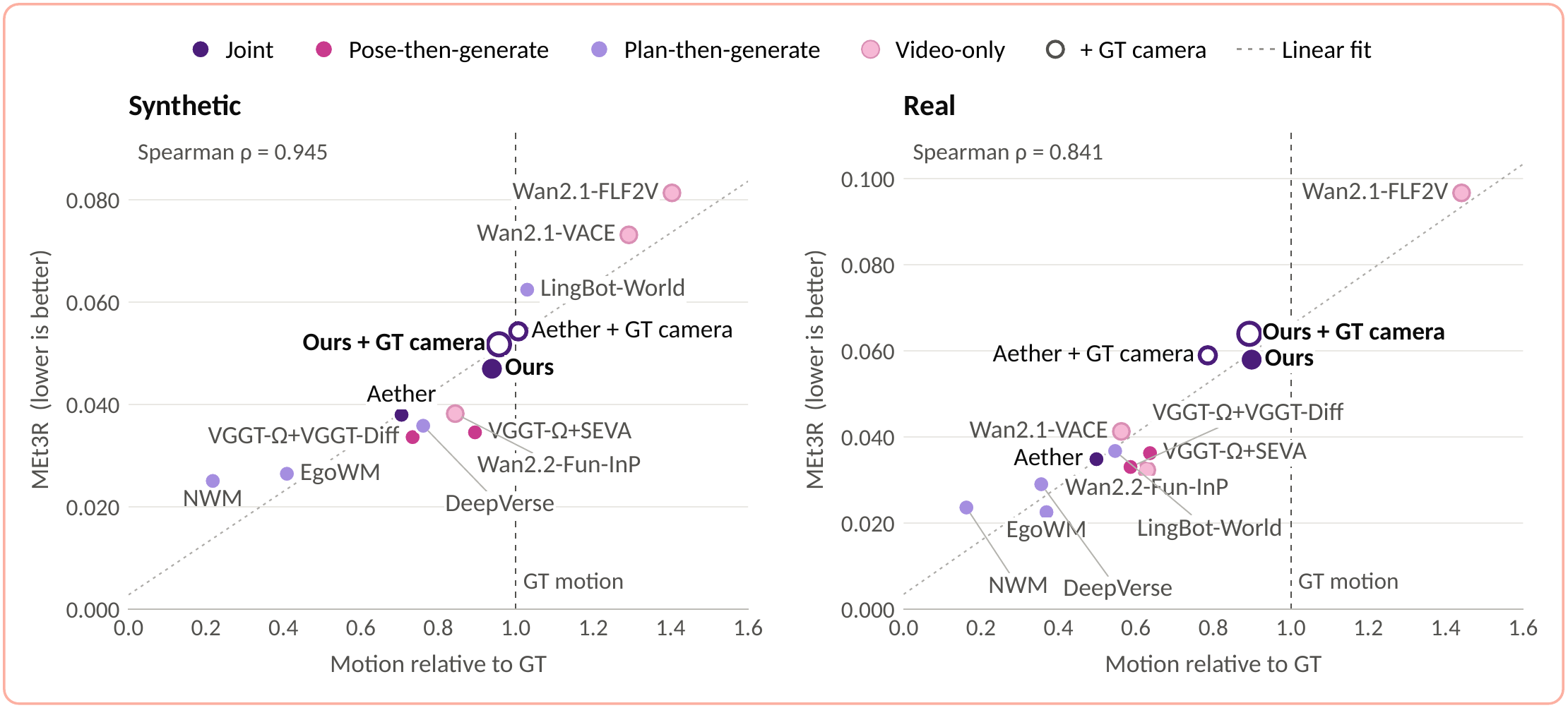}
    \vspace{-10pt}
\caption{
\textbf{Motion dependence of MEt3R~\citep{asim2025met3r}.} Relationship between generated camera motion magnitude relative to ground truth and MEt3R on synthetic and real-world benchmarks. Strong positive Spearman correlations (0.945 and 0.841, respectively) indicate that methods generating limited viewpoint changes tend to achieve lower MEt3R scores, despite producing substantially less camera motion than the reference traversals. This highlights the limitations of MEt3R as a standalone metric for evaluating traversal generation.
}
    \vspace{-10pt}
    \label{supp:fig:motion_met3r}   
\end{figure*}

\begin{figure*}[t]       
    \centering    
    \includegraphics[width=\textwidth]{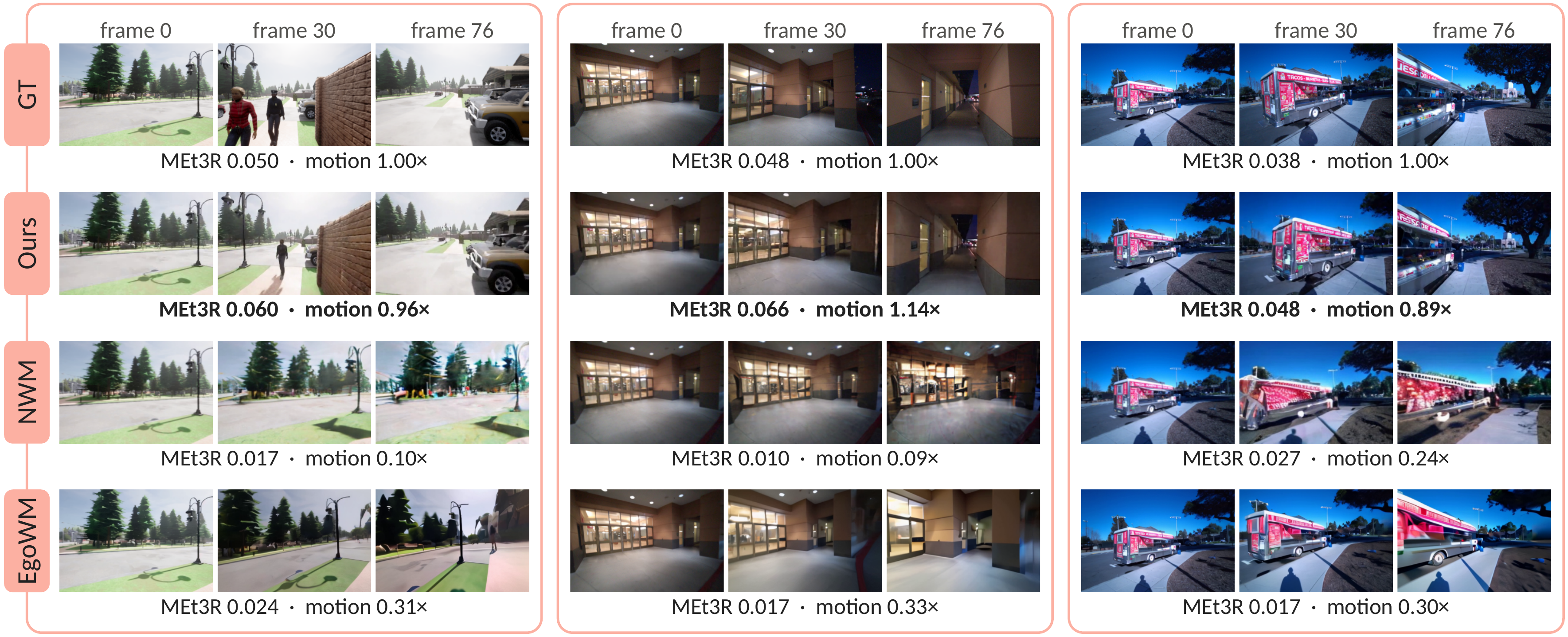}
    \vspace{-10pt}
\caption{
\textbf{Qualitative comparison of MEt3R~\citep{asim2025met3r} and camera motion.} Representative frames from synthetic and real-world traversals, comparing ground truth, \ours, NWM~\citep{bar2025navigation}, and EgoWM~\citep{bagchi2026walk}. The bottom annotations report the MEt3R score (lower is better) and camera motion magnitude normalized by ground truth (1.0×). While \ours generates viewpoint changes closer in magnitude to the reference, NWM and EgoWM exhibit substantially reduced camera motion despite achieving lower MEt3R scores. These examples illustrate that low MEt3R scores do not necessarily reflect faithful traversal generation.
}
    \vspace{-10pt}
    \label{supp:fig:met3r_examples}   
\end{figure*}

\paragrapht{Motion Dependence of MEt3R.}
As shown in Tab. \textcolor{cvprblue}{1} in the main paper, several baselines, particularly NWM~\citep{bar2025navigation} and EgoWM~\citep{bagchi2026walk}, achieve lower MEt3R scores than even ground-truth videos despite substantially worse Video Motion Accuracy. MEt3R evaluates multi-view consistency by comparing geometrically reprojected visual features within overlapping image regions, without assessing whether generated camera motion matches the ground-truth trajectory. Consequently, limited viewpoint changes may yield favorable scores, as similar observations are easier to match without requiring substantial spatial progression. To investigate this limitation, Fig.~\ref{supp:fig:motion_met3r} examines MEt3R against generated camera motion magnitude normalized by ground truth. We observe strong positive Spearman correlations of 0.945 and 0.841 across methods on synthetic and real-world benchmarks~\citep{pan2025lookout}, respectively. In particular, NWM and EgoWM exhibit substantially less motion than ground truth while achieving low MEt3R scores. Notably, providing Aether with ground-truth camera control brings its motion magnitude closer to the reference, yet increases its MEt3R score compared with joint generation. These observations suggest that lower MEt3R does not necessarily indicate more faithful traversal generation, as limited viewpoint changes may favorably influence the metric. We therefore complement MEt3R with Video Motion Accuracy and Video–Action Coherence to assess both motion fidelity to ground truth and agreement between generated visual observations and predicted camera trajectories.

\paragrapht{Qualitative Analysis of Motion-Dependent MEt3R.}
To further understand why some methods achieve unusually low MEt3R scores, Fig.~\ref{supp:fig:met3r_examples} presents qualitative comparisons focusing on NWM~\citep{bar2025navigation} and EgoWM~\citep{bagchi2026walk}, which report some of the lowest MEt3R~\citep{asim2025met3r} scores in Tab. \textcolor{cvprblue}{1} in the main paper, even outperforming ground-truth videos. Despite these favorable scores, both methods exhibit substantially limited viewpoint changes compared with the reference traversals. For instance, NWM generates only 0.10 and 0.09 times the ground-truth motion magnitude in the synthetic and real-world mall scenes, respectively, yet achieves lower MEt3R scores than even the ground-truth videos. In contrast, \ours produces viewpoint changes closer in magnitude to ground truth, although its MEt3R scores are higher. These examples illustrate that lower MEt3R scores can coincide with insufficient spatial progression, reinforcing the need to evaluate geometric consistency alongside camera motion fidelity.

\section{Limitations and Future Work}
\label{app:limitations}
Our framework focuses on fixed-length, goal-conditioned traversals with goal images sampled shortly beyond the prediction horizon, leaving more distant goals and alternative goal specifications unexplored. Rather than targeting open-ended video generation, our formulation models bounded traversals between visual observations. Extending this approach to longer routes through hierarchical subgoal planning and successive local traversals is a promising direction, although maintaining visual and geometric consistency across segments remains challenging. Additionally, our geometry-guided consistency objective relies on depth and camera poses during training, which limits its direct applicability to videos without geometric annotations. Future work could explore more robust pseudo-geometric supervision and self-supervised objectives to reduce this dependency and extend training to unconstrained real-world data.

\newpage
\clearpage
% {
%     \small
%     \bibliographystyle{ieeenat_fullname}
%     \bibliography{main}
% }
\end{document}